\documentclass{article}
\newif\ifarxiv
\arxivtrue

\usepackage[main, final]{neurips_2026}

\usepackage[pagebackref=true,colorlinks,citecolor=brown]{hyperref}

\usepackage[utf8]{inputenc} 
\usepackage[T1]{fontenc}    
\usepackage{hyperref}       
\usepackage{url}            
\usepackage{booktabs}       
\usepackage{amsfonts}       
\usepackage{nicefrac}       
\usepackage{microtype}      
\usepackage{xcolor}         

\usepackage{amsmath}
\usepackage{amssymb}
\usepackage{mathtools}
\usepackage{amsthm}

\usepackage{booktabs} 
\usepackage{tabularx} 

\usepackage{graphicx}
\usepackage{subcaption}

\usepackage{algorithm}
\usepackage{algpseudocode}

\usepackage{pgfplots}
\pgfplotsset{compat=1.18}

\usepackage[font=small]{caption}
\usepackage{wrapfig}

\usepackage{pifont}
\newcommand{\cmark}{\ding{51}}
\newcommand{\xmark}{\ding{55}}

\usepackage[capitalize,noabbrev]{cleveref}

\DeclareMathOperator*{\argmin}{arg\,min}

\usepackage[textsize=tiny]{todonotes}

\renewcommand{\paragraph}[1]{\vspace{.1em}\noindent\textbf{#1}}

\title{Generalizable Physics Simulation through Compositional Energy Minimization}

\author{%
  Alexandru Oarga \\
  University of Barcelona\\
  \And
  Yilun Du \\
  Harvard University \\
}

\begin{document}

\maketitle

\begin{abstract}
Learning the dynamics of interacting physical systems is a central challenge in machine learning for the physical sciences. 
Prevailing architectures such as Graph Neural Networks (GNNs) and feedforward models often fail to explicitly capture the compositional nature of physical laws. 
Instead of modeling the forces that govern a system, these networks learn to approximate aggregate state transitions. 
As a result, they lack a causal understanding of the underlying physical interactions, 
leading to poor generalization in out-of-distribution systems with varying numbers of entities or novel configurations. 
In this work, we introduce Compositional Potential Minimization (CPM), 
a framework that casts simulation as an energy minimization procedure over a composition of learned force potentials. 
Each force component is represented as a separate, interpretable energy landscape, and interaction dynamics emerge from their addition. 
Inference in CPM is framed as a global energy minimization problem over an arbitrary number of composed functions. 
Because CPM learns to disentangle separate forces during training, 
it enables seamless generalization at test time to larger-scale systems and unseen configurations through straightforward compositions of the learned energy components. 
Our experiments show that CPM significantly outperforms previous state-of-the-art GNN-based solutions in 2D, 3D, and particle-based simulations.
Project website can be found at: \url{https://alexoarga.github.io/compositional_physics_simulation/}
\begingroup
\renewcommand{\thefootnote}{}
\footnotetext{Corresponding author: \texttt{ydu@seas.harvard.edu}}%
\setcounter{footnote}{0}
\endgroup

\end{abstract}

\section{Introduction} \label{sec:introduction}

Physics simulation plays a crucial role across many scientific and 
engineering disciplines. 
Humans are naturally able to reason about physical systems 
 by understanding their underlying mechanisms and 
 identifying the individual components of a system,
 as well as the interactions between these components 
 \cite{battaglia2013simulation, smith2018different}.
 This understanding enables us to predict how these objects will behave in different conditions or novel 
 scenarios 
 \cite{sosa2025blending, wang2024probabilistic}.

Recently, multiple neural physics simulators have been proposed that 
have shown strong performance in modeling physical dynamics. 
However, most of these simulators are based on feedforward
neural networks, which tend to perform poorly when evaluated in out-of-distribution settings
\cite{li2026learning, mehta2026causalphysics}.
Instead of learning to disentangle individual components 
and their interactions, these models rely on suboptimal 
heuristics that approximate the training data
but fail to generalize beyond it, which results
in a lack of causal understanding of the physical simulation 
\cite{pares2025causal, lei2026hcp}.

In this work, we present Compositional Potential Minimization (CPM),
a new approach to learning physics simulators.
 Instead of learning a monolithic feedforward simulator, 
 we express physical interactions as the composition of multiple energy functions.
 We parametrize the forces acting on each object or particle
 using learned energy functions. 
Interaction forces---in particular, additive forces---are 
modeled using additive compositions of these energy functions.
In other words, in this formulation, the energy functions
learn physical potentials.
These learned energy functions are trained without explicit supervision of individual forces,
so the model learns to disentangle the forces of a system from next-state supervision alone.
As a consequence 
of this disentanglement, our approach can seamlessly
compose additional particles at test time, enabling 
zero-shot generalization to larger systems containing
more particles than those seen during training.

We evaluate our methods on 2D physics simulations, 3D physics environments, and particle-based simulations. Our results show that our approach 
outperforms well-known state-of-the-art Graph Neural Network (GNN)-based 
physics simulators in in-distribution settings. 
Moreover, our method significantly outperforms these baselines in 
out-of-distribution scenarios where the number of interaction components
exceeds that observed during training. 
This demonstrates the strong generalization capabilities of our approach, 
which arise from its ability to compose learned energy functions to scale to larger 
and more complex systems.

Our contributions are threefold. First, we propose CPM, a compositional framework that casts physics simulation as the minimization of a composed energy landscape, where potentials are combined additively to model interactions. Second, this compositional structure enables generalization to systems larger than those seen during training, with inference scaling to an arbitrary number of components without retraining. To improve sampling from complex composed landscapes, we propose refining sampling with iterative gradient descent. Finally, we empirically validate our method through a set of physical simulation tasks, outperforming foundational and state-of-the-art learnable physics simulators in generalization.

\begin{figure}
    \centering
    \includegraphics[width=1.0\textwidth]{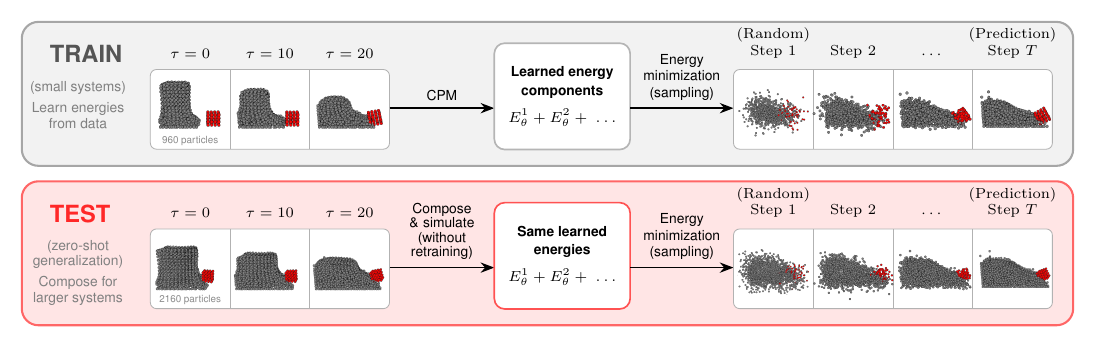}
    \vspace{-15pt}
    \caption{\textbf{Compositional Generalizable Physics Simulation.} 
    We express physical interactions as a composition of learned energy functions.
        During training, these energy components are learned from small systems.
        At test time, these learned energies are combined without retraining 
        to model larger systems than those seen during training.
        Minimizing the composed energy enables zero-shot simulation and prediction
        in larger systems with an arbitrary number of interacting components.}
    \vspace{-15pt}
\end{figure}

\section{Related Work} \label{sec:related_work}

\paragraph{Neural Physics Simulators.}
Neural physics simulators have emerged as a data-driven alternative to explicit numerical solvers,
learning physical dynamics directly from observations.
One major line of work builds on Graph Neural Networks (GNNs),
learning interactions between physical entities by
representing objects as nodes and interactions as edges over a graph \cite{battaglia2016interaction, sanchez2020learning, chang2016compositional}.
Dynamic modification of the graph structure allows modeling time-varying interactions between the modeled entities \cite{li2018learning, huang2021coupled}.
More recent extensions adapt these ideas to
unstructured meshes \cite{fortunato2022multiscale}
and hierarchical representations designed to capture
long-range dependencies \cite{bear2020learning, li2018learning}.
A complementary line of work imposes geometric symmetries, especially translation and rotation invariance, to improve generalization
\cite{wu2023equivariant, yuan2025non, satorras2021n}.
Despite strong in-distribution performance, these approaches model interactions as a monolithic feedforward process, 
effectively approximating state transitions rather than disentangling the underlying forces. This limits their ability to generalize to novel configurations \cite{knyazev2019understanding, yehudai2021local}.

\paragraph{Physics-Informed and Structured Dynamics Models.} 
A separate family of methods incorporates physical priors directly into the model architecture, instead of learning dynamics from data. Approaches such as Hamiltonian Neural Networks (HNNs) \cite{greydanus2019hamiltonian} and Lagrangian Neural Networks (LNNs) \cite{cranmer2020lagrangian}
incorporate energy conservation principles by construction. Neural ODEs \cite{chen2018neural, kidger2022neural} and symbolic regression approaches \cite{cranmer2020discovering, brum2026discovering} provide a principled framework for deriving the equations governing a system. While these methods offer strong inductive biases, they are typically designed for small closed systems with a fixed number of degrees of freedom. CPM extends this by enabling compositionality, allowing the global energy landscape to be constructed dynamically at test time.

\paragraph{Molecular Dynamics Simulations.}
In molecular dynamics, machine-learned interatomic potentials aim to
combine the accuracy of quantum-mechanical calculations with the speed of
classical empirical potentials~\cite{finnis2012concepts,behler2007generalized}.
A common design choice is to decompose the total energy into a sum of local
contributions~\cite{behler2007generalized,bartok2013representing,podryabinkin2017active},
often using descriptors of an atom's neighborhood that are invariant to
translation, rotation, and permutation~\cite{bartok2013representing,behler2011atom}.
Some methods instead predict forces directly rather than differentiating a
predicted energy~\cite{botu2015learning,caccin2015framework}.
Like these approaches, CPM relies on an additive, local decomposition of
interactions. However, CPM is not fitted to quantum-mechanical energies or
forces. Instead, it learns to disentangle the individual forces of a system
without explicit supervision.

\paragraph{Video Prediction.} Autoregressive video generation 
\cite{weissenborn2019scaling,ji2026videoar, arnab2021vivit}
and diffusion-based video generation \cite{ho2022video, blattmann2023stable},
trained on internet-scale data, have demonstrated 
remarkable capabilities in realistic visual dynamics.
Several works attempt to equip video generation models 
with physical dynamics reasoning \cite{cao2024teaching, akkerman2025interdyn, liu2024physics3d}.
Others try to leverage video priors for 3D simulation
\cite{huang2025dreamphysics, liu2025unleashing}. However, despite their fidelity, these large-scale video models have been shown to lack a grounded understanding of the underlying physics, and consequently fail to generalize reliably to out-of-distribution settings
\cite{kang2024far, bansal2024videophy}.

\paragraph{Energy-Based Models.} Our work is related
to Energy-Based Models (EBMs) \cite{du2019implicit, teh2003energy, lecun2006tutorial},
initially proposed to model probabilistic distributions 
\cite{song2021train, gustafsson2020energy, gao2020flow, lecun2007energy}.
In this work, rather than modeling a data distribution, we train energy functions to represent the individual force potentials governing a system. Physical simulation is then performed by minimizing the composed energy landscape, yielding an inference procedure that supports compositional generalization.

\begin{figure}
    \hspace{-5pt}
    \includegraphics[width=1.06\columnwidth]{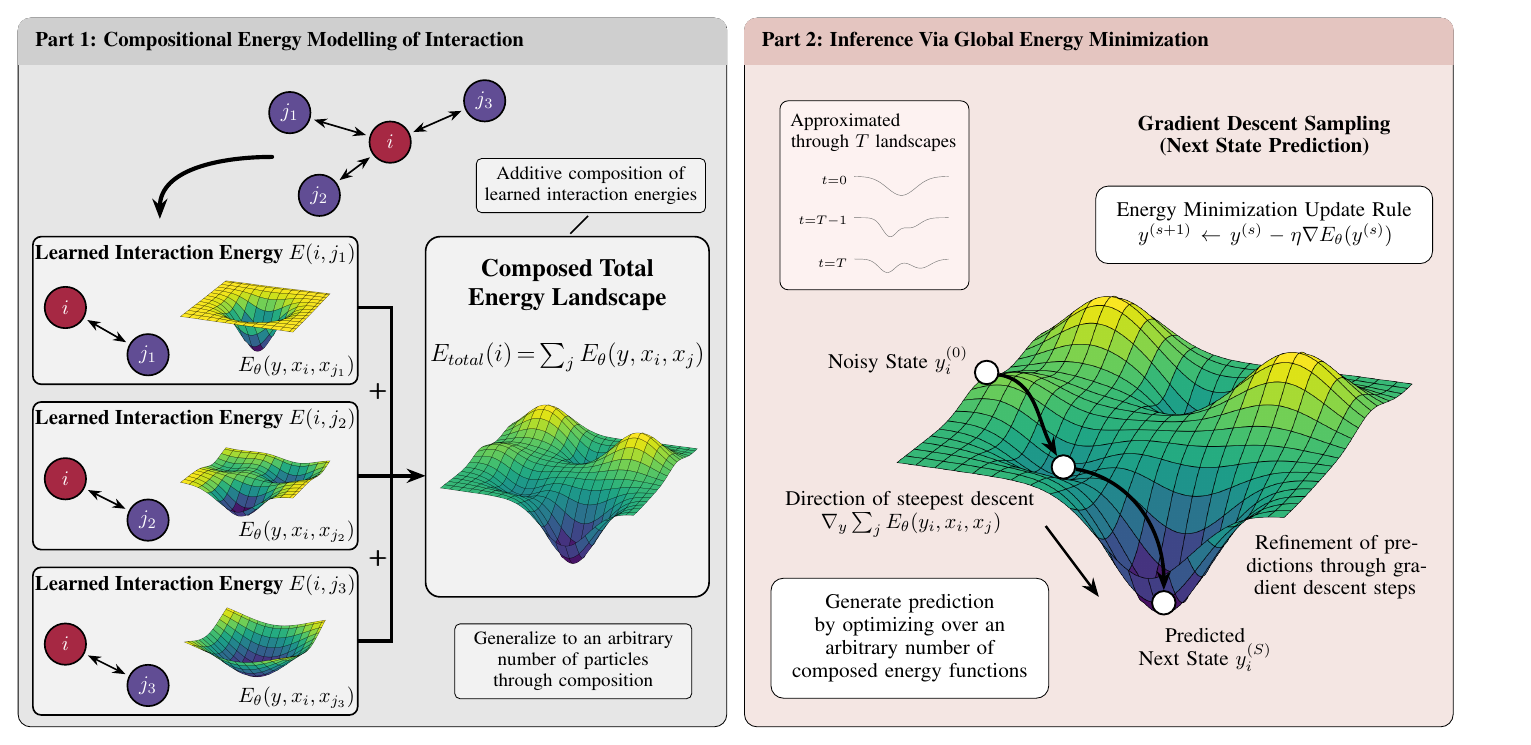}
\caption{\textbf{Compositional Potential Minimization (CPM).}
(Left) CPM models interactions acting on object $i$ 
by learning a pairwise potential $E_{\theta}(y, x_i, x_j)$ 
for each object. The total potential 
$\sum_{j} E_{\theta}(y, x_i, x_j)$ 
is obtained via additive composition of these pairwise potentials, 
forming a single composed energy landscape. 
This compositional structure allows CPM to generalize
to systems with an arbitrary number of interacting components.
(Right) Inference in CPM is cast as minimization of the composed 
potential. Starting from a noisy state, 
we follow the gradient $\nabla_{y} E_{\theta}(y)$ 
via iterative gradient descent steps, 
progressively refining the prediction until convergence to the next state.}
\vspace{-15pt}
\end{figure}


\section{Method} \label{sec:method}

\subsection{Composition of Physical Potentials} 

Let $D = \{(X, Y)\}$ be a training dataset representing physical simulations, 
where $X = \{x_1, \dots, x_N \} \in \mathbb{R}^{N\times d}$ represents the current states of $N$
objects and $Y = \{y_1, \dots, y_N \} \in \mathbb{R}^{N\times d}$ denotes their states
at the next timestep, having $x_i, y_i \in \mathbb{R}^d$.
For each object $i$, we define $\mathcal{Z}_i = \{j : j \neq i, j \text{ interacts with } i \}$ as the set 
of interacting objects.

Rather than learning a transition function for the entire scene, we model the physics of object $i$ via a learned pairwise potential $E_{\theta} : \mathbb{R}^d \times \mathbb{R}^d \times \mathbb{R}^d \to \mathbb{R}$, parametrized as an EBM.
Given the set of interacting objects $\mathcal{Z}_i$ for object $i$, the total potential acting on object $i$ is then defined through additive composition of these pairwise contributions:
\begin{equation} \label{eq:energy_system_pairwise}
    E_{total}(y) = \sum_{j \in \mathcal{Z}_i} E_{\theta}(y, x_i, x_j)
\end{equation}
This formulation treats interactions as independent forces that can be combined, providing the basis 
of our compositional approach.
Since every interaction is parametrized by the same potential function $E_{\theta}$, any number
of object interactions can be modeled while remaining permutation invariant.

\subsection{Physics Prediction as Energy Minimization}

In the CPM framework, the future state $\hat{y}_i$ is not directly regressed, but instead discovered by solving for the state that minimizes the joint energy:
\begin{equation} \label{eq:argmin_composition}
    \hat{y}_i = \argmin_{y_i} \sum_{j \in \mathcal{Z}_i} E_{\theta}(y_i, x_i, x_j)
\end{equation}
We can solve this optimization problem via iterative gradient descent:
\begin{equation} \label{eq:energy_minimization_update}
    y_i^{(k+1)} = y_i^{(k)} - \eta \sum_{j \in \mathcal{Z}_i} \nabla_{y} E_{\theta}(y_i^{(k)}, x_i, x_j)
\end{equation}
where $y_i^{(k)}$ is the state of object $i$ at the $k$-th iteration, $y_i^{(0)}$ is the initial state drawn from a noise distribution, and $\eta$ is the step size.
That is, the next state is obtained by jointly optimizing
the individual contribution of each interacting neighbor $j$ of object $i$.

\subsection{Learning Compositional Potentials}  

To train the potential function $E_{\theta}$, we cast learning as compositional energy minimization over a sequence of $T$ noise levels. Concretely, we train a sequence of $T$ energy-based models $E_{\theta}(\cdot, t)$, optimized using the energy-based denoising diffusion training objective of \cite{du2023reduce}. At each timestep $t$, we train the gradient of $E_{\theta}(\cdot, t)$ to point toward a clean target state $y_i$. That is, the composed landscape is trained to denoise a corrupted input $y_i^*$. Formally, given a ground-truth label $y_i$
and a Gaussian-corrupted state $y_i^{*} = \sqrt{1 - \sigma_t^{2}}\, y_i + \sigma_t\,\epsilon$, where $\epsilon \sim \mathcal{N}(0, I)$, we define the diffusion training objective as:
\begin{equation} \label{eq:diffusion_objective}
    \mathcal{L}_{\text{MSE}}(\theta) = \mathbb{E}_{y_i, \epsilon \sim \mathcal{N}(0, I)} \left[ \left\| \epsilon - \sigma_t \sum_{j \in \mathcal{Z}_i} \nabla_{y_i} E_{\theta}(y_i^*, x_i, x_j, t) \right\|^2 \right]
\end{equation}
with $E_{\theta}(y_i^{*}, x_i, x_j, t)$ being an explicitly defined scalar function\footnote{
Empirically, in this work we use the same function as in the original paper~\cite{du2023reduce}, that is, 
$E_{\theta}(x_t, t) = \|s_{\theta}(x_t, t)\|^2$, where $s_{\theta}(x_t, t)$
is a vector-output neural network. For simplicity, we omit the dependency on $t$ from the energy notation when clear from context.}, and $\sigma_t$ a fixed noise schedule.

This formulation allows us to supervise the gradient of the energy function
at each optimization step $t$, instead of having to backpropagate
through a sequence of $T$ steps.
Consequently, we learn an energy gradient that maps a noisy state
to the target distribution, and thus perform inference by following the energy gradient.
To generate outputs, we can use,
for example, the update rule given in \eqref{eq:energy_minimization_update}.

  \begin{figure*}
    \centering
    \def\labelwidth{0.08\textwidth}
    \def\imagewidth{0.13\textwidth}
  
    \begin{tabular}{@{}p{\labelwidth}@{}}
      \centering\small 
      \end{tabular}
      \hspace{1em}
      \begin{subfigure}[b]{0.4\textwidth}
          \centering
          \scriptsize \textbf{In-distribution}
      \end{subfigure}
      \hspace{2em}
      \begin{subfigure}[b]{0.4\textwidth}
          \centering
          \scriptsize \textbf{Out-of-distribution}
      \end{subfigure}
      \\[1ex] 
  
    \begin{tabular}{@{}p{\labelwidth}@{}}
        \centering\scriptsize\textbf{Ground\\Truth} \vspace{5em}
    \end{tabular}
    \hspace{1em}
    \begin{subfigure}[b]{\imagewidth}
        \centering
        \tiny $\tau{=}20$
        \includegraphics[width=1.0\columnwidth]{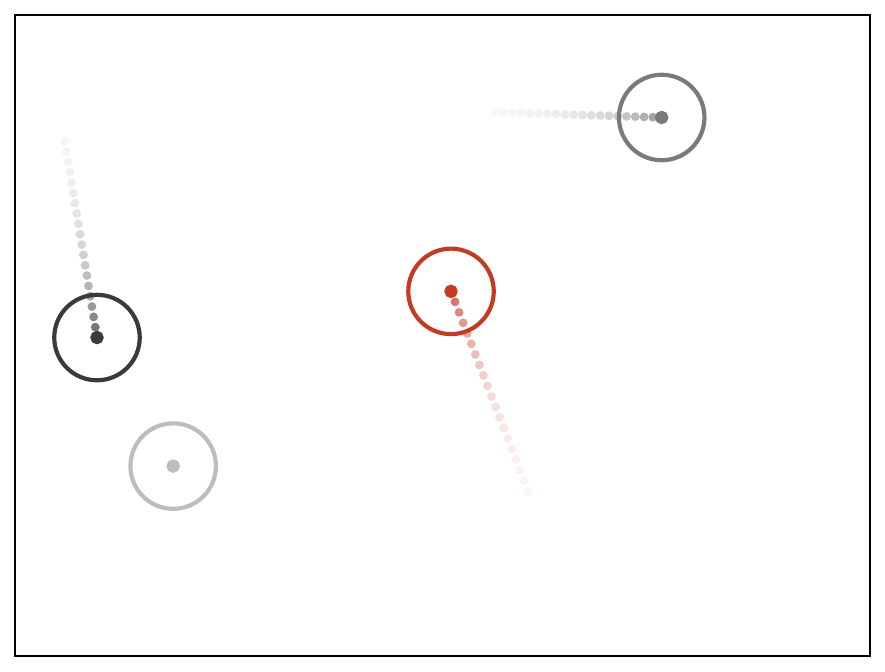}
    \end{subfigure}
    \begin{subfigure}[b]{\imagewidth}
        \centering
        \tiny $\tau{=}40$
        \includegraphics[width=1.0\columnwidth]{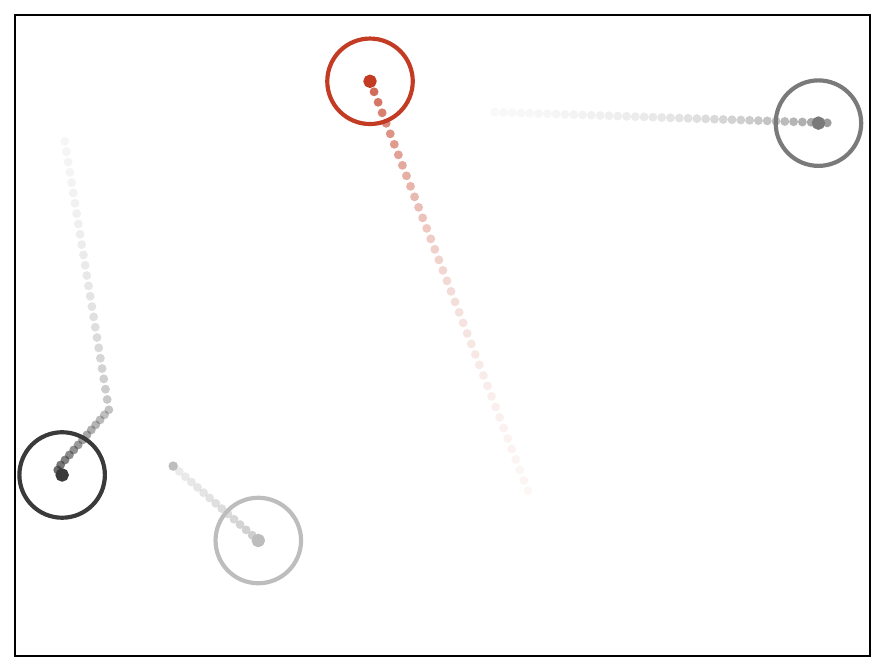}
    \end{subfigure}
    \begin{subfigure}[b]{\imagewidth}
        \centering
        \tiny $\tau{=}60$
        \includegraphics[width=1.0\columnwidth]{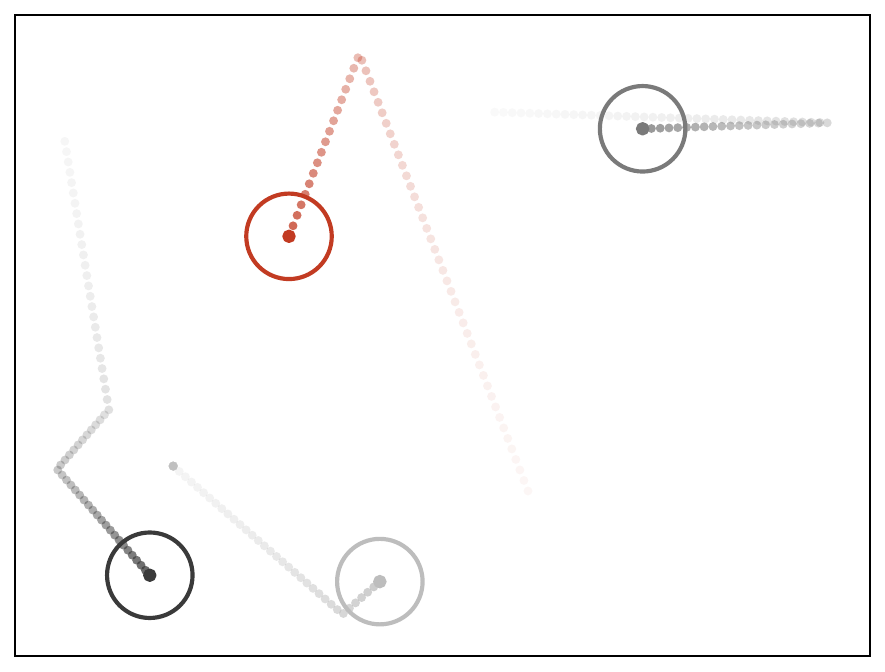}
    \end{subfigure}
    \hspace{2em}
    \begin{subfigure}[b]{\imagewidth}
        \centering
        \tiny $\tau{=}20$
        \includegraphics[width=1.0\columnwidth]{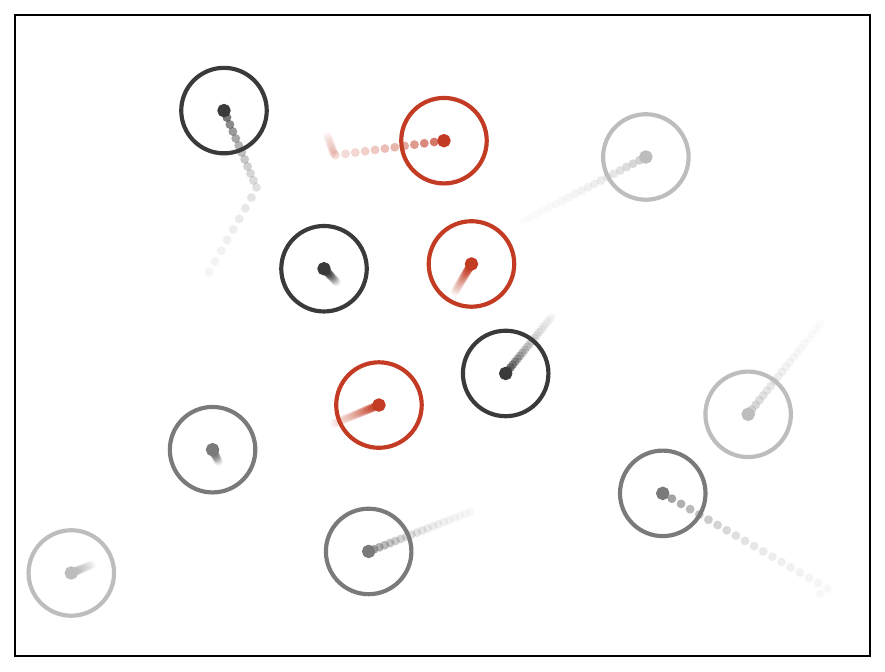}
    \end{subfigure}
    \begin{subfigure}[b]{\imagewidth}
        \centering
        \tiny $\tau{=}40$
        \includegraphics[width=1.0\columnwidth]{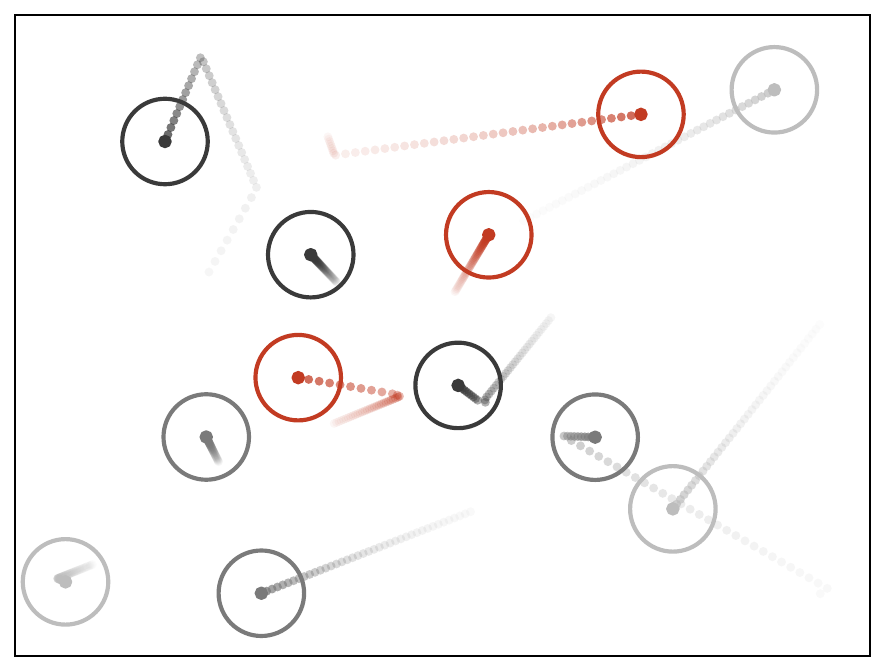}
    \end{subfigure}
    \begin{subfigure}[b]{\imagewidth}
        \centering
        \tiny $\tau{=}60$
        \includegraphics[width=1.0\columnwidth]{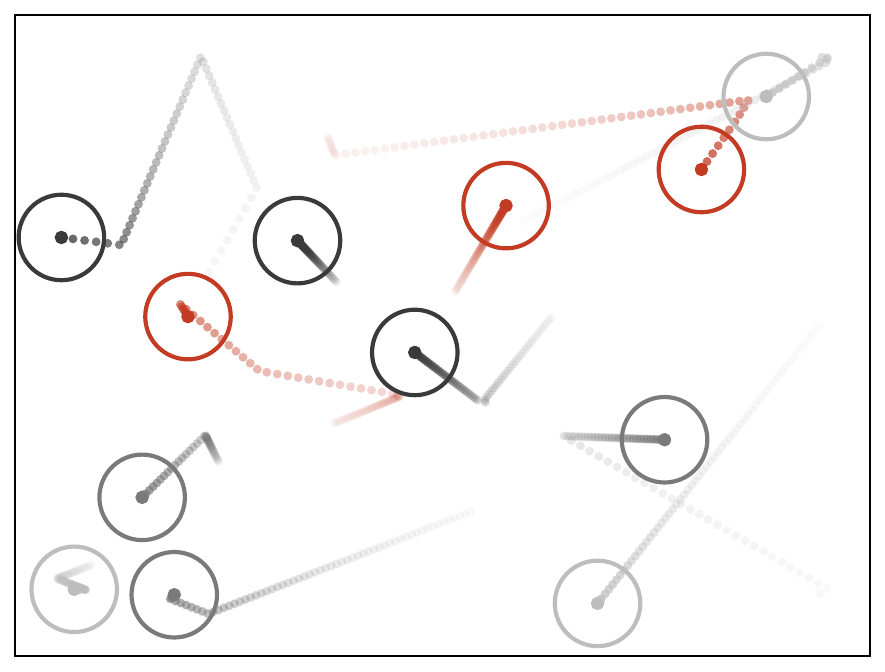}
    \end{subfigure}
    \vspace{-20pt}

    \begin{tabular}{@{}p{\labelwidth}@{}}
        \centering\scriptsize\textbf{NPE} \vspace{5em}
    \end{tabular}
    \hspace{1em}
    \begin{subfigure}[b]{\imagewidth}
        \centering
        \includegraphics[width=1.0\columnwidth]{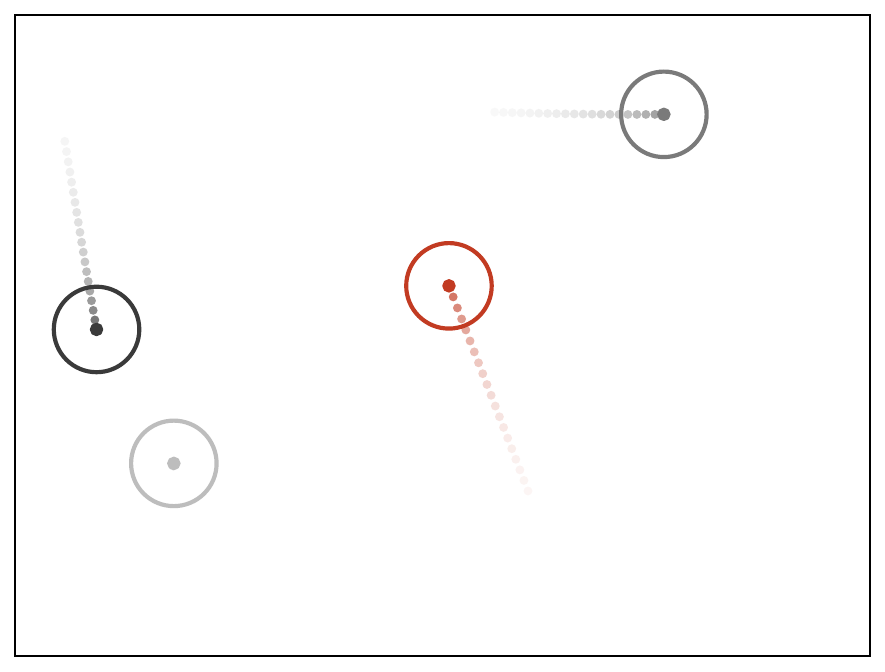}
    \end{subfigure}
    \begin{subfigure}[b]{\imagewidth}
        \centering
        \includegraphics[width=1.0\columnwidth]{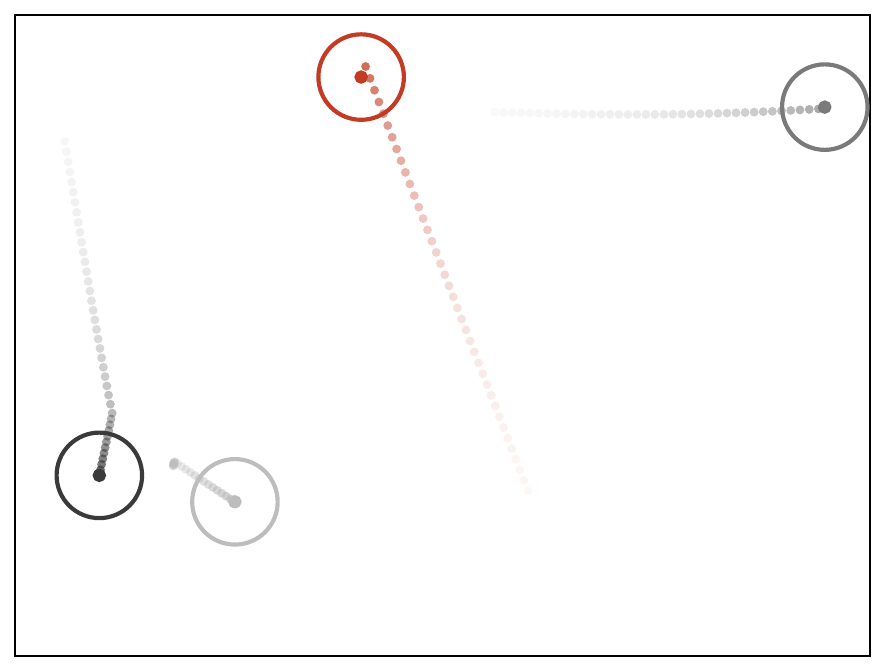}
    \end{subfigure}
    \begin{subfigure}[b]{\imagewidth}
        \centering
        \includegraphics[width=1.0\columnwidth]{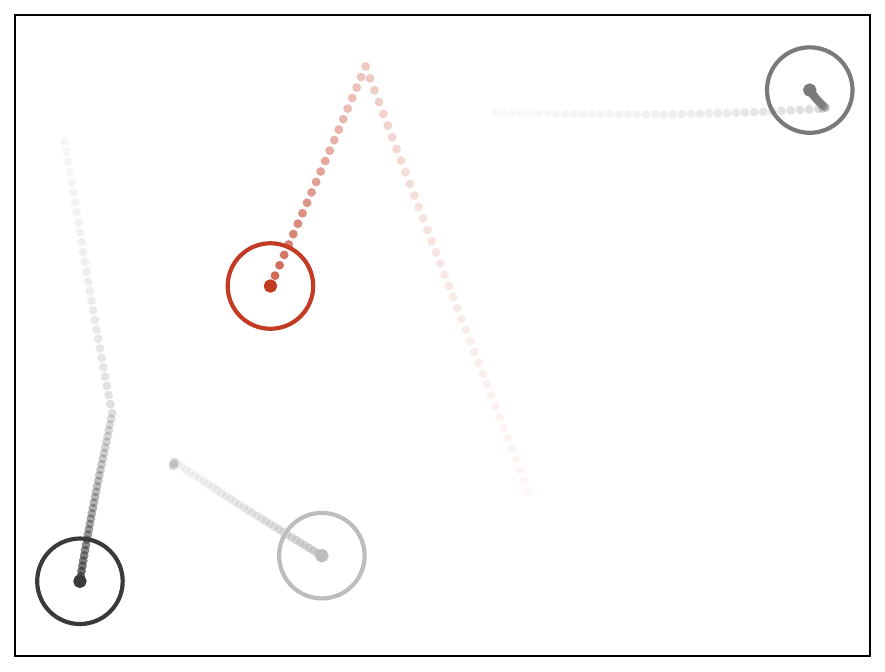}
    \end{subfigure}
    \hspace{2em}
    \begin{subfigure}[b]{\imagewidth}
        \centering
        \includegraphics[width=1.0\columnwidth]{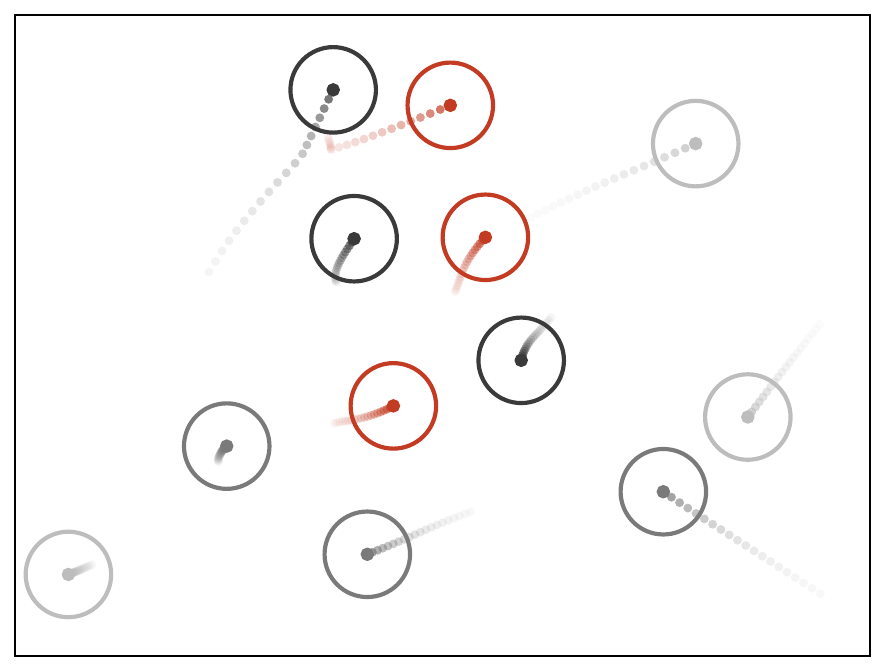}
    \end{subfigure}
    \begin{subfigure}[b]{\imagewidth}
        \centering
        \includegraphics[width=1.0\columnwidth]{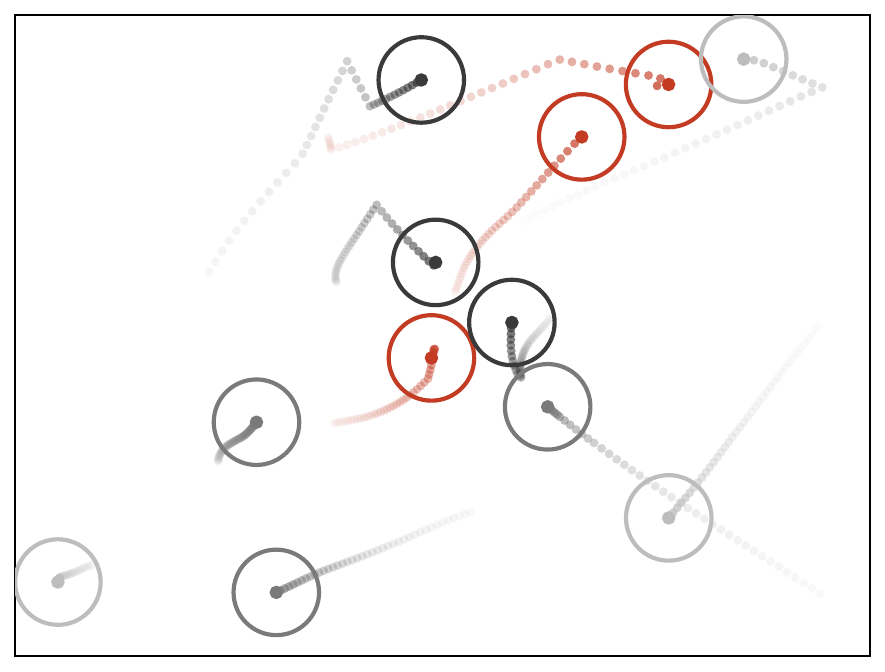}
    \end{subfigure}
    \begin{subfigure}[b]{\imagewidth}
        \centering
        \includegraphics[width=1.0\columnwidth]{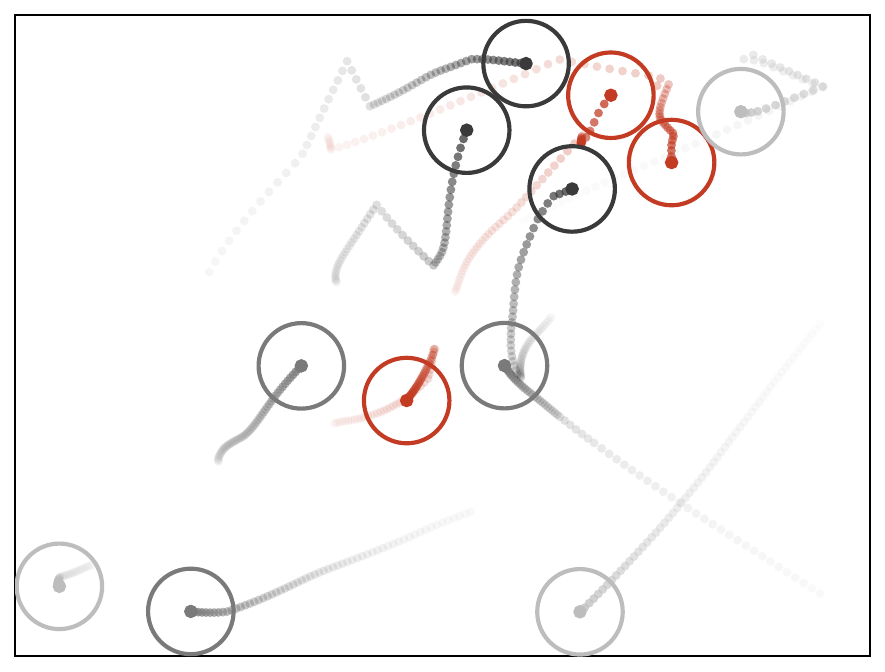}
    \end{subfigure}
    \vspace{-16pt}
    
    \begin{tabular}{@{}p{\labelwidth}@{}}
        \centering\scriptsize\textbf{GNS} \vspace{5em}
    \end{tabular}
    \hspace{1em}
    \begin{subfigure}[b]{\imagewidth}
        \centering
        \includegraphics[width=1.0\columnwidth]{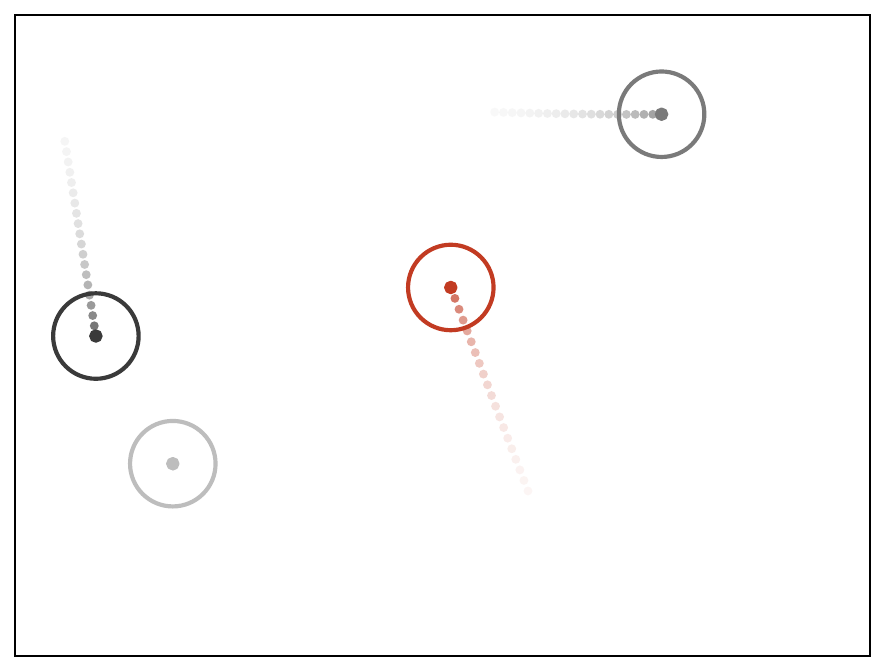}
    \end{subfigure}
    \begin{subfigure}[b]{\imagewidth}
        \centering
        \includegraphics[width=1.0\columnwidth]{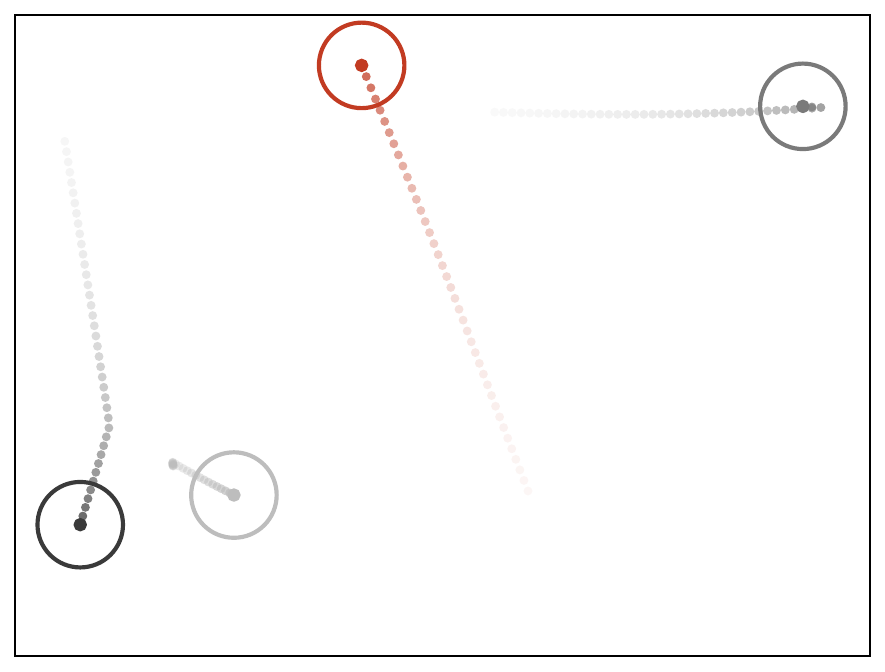}
    \end{subfigure}
    \begin{subfigure}[b]{\imagewidth}
        \centering
        \includegraphics[width=1.0\columnwidth]{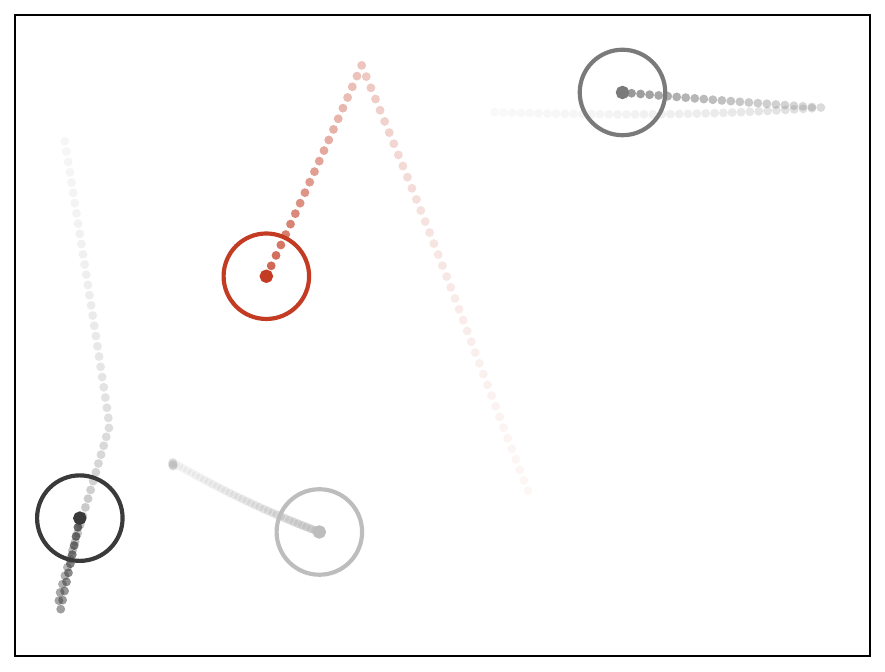}
    \end{subfigure}
    \hspace{2em}
    \begin{subfigure}[b]{\imagewidth}
        \centering
        \includegraphics[width=1.0\columnwidth]{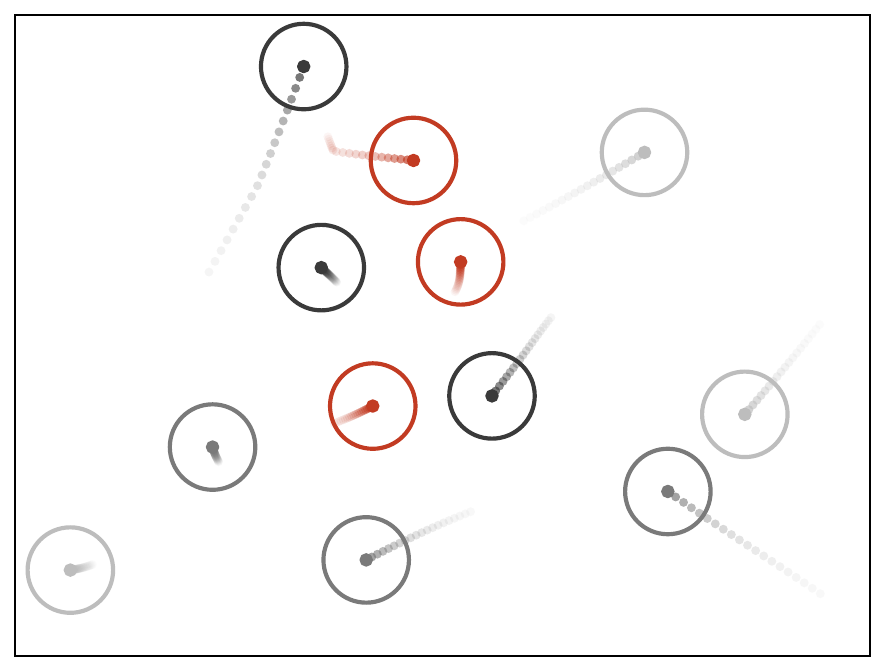}
    \end{subfigure}
    \begin{subfigure}[b]{\imagewidth}
        \centering
        \includegraphics[width=1.0\columnwidth]{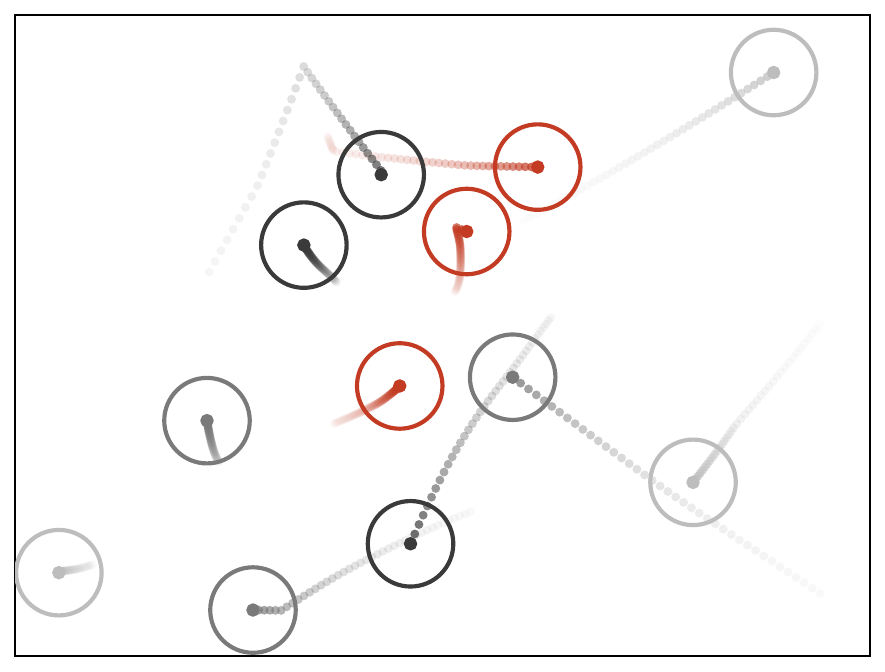}
    \end{subfigure}
    \begin{subfigure}[b]{\imagewidth}
        \centering
        \includegraphics[width=1.0\columnwidth]{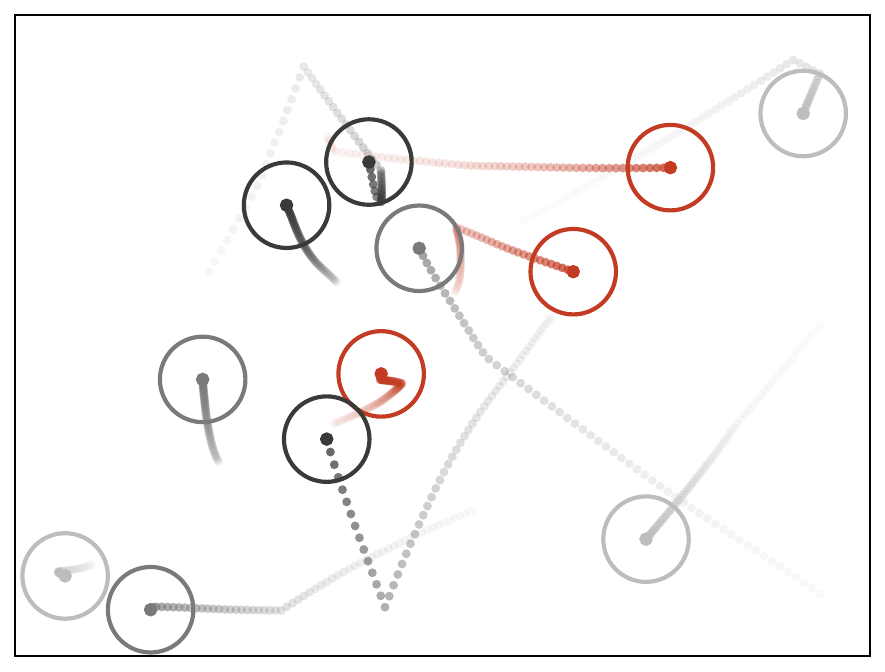}
    \end{subfigure}
    \vspace{-16pt}
    
    \begin{tabular}{@{}p{\labelwidth}@{}}
      \centering\scriptsize\textbf{CPM\\(Ours)} \vspace{5em}
    \end{tabular}
    \hspace{1em}
    \begin{subfigure}[b]{\imagewidth}
        \centering
        \includegraphics[width=1.0\columnwidth]{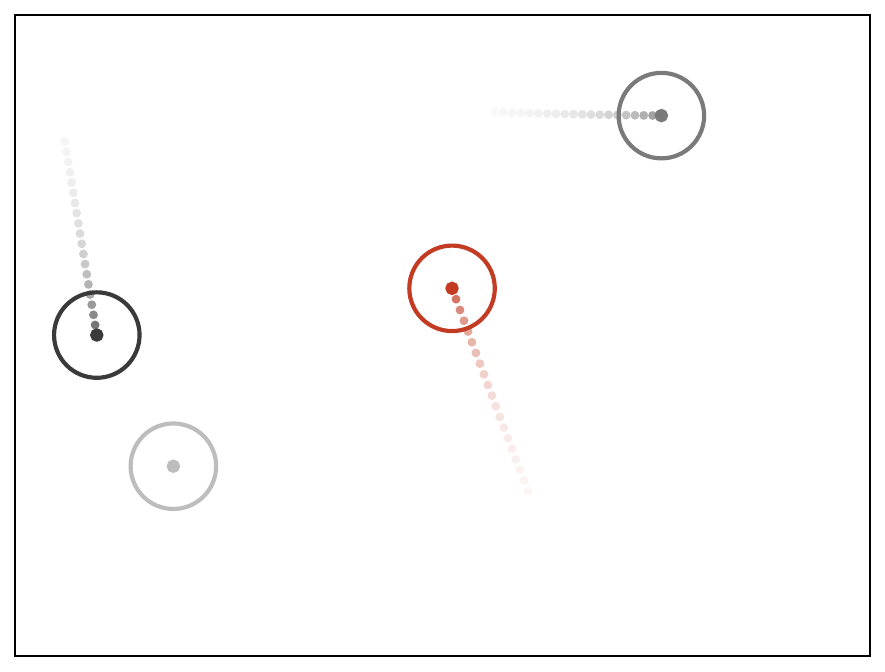}
    \end{subfigure}
    \begin{subfigure}[b]{\imagewidth}
        \centering
        \includegraphics[width=1.0\columnwidth]{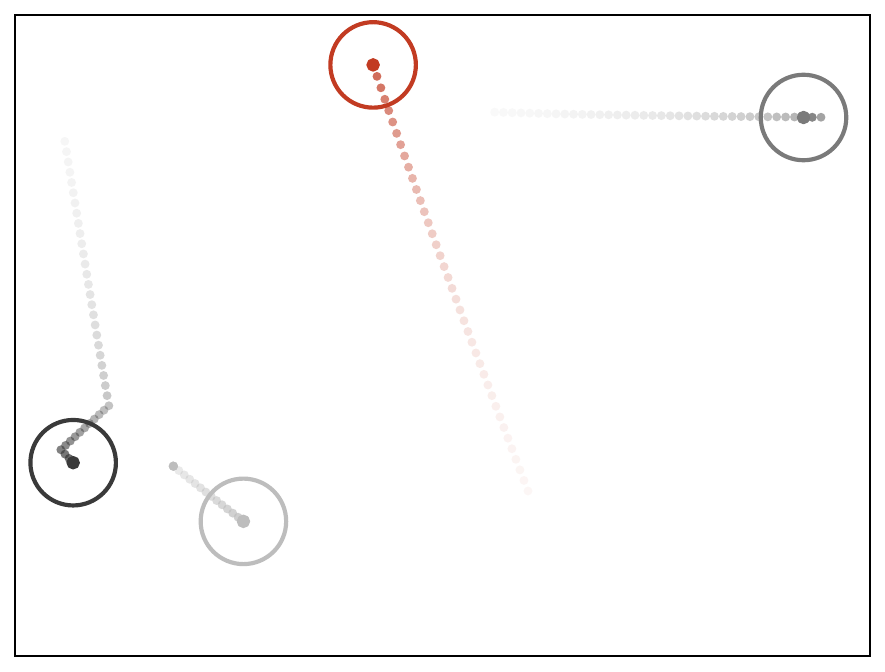}
    \end{subfigure}
    \begin{subfigure}[b]{\imagewidth}
        \centering
        \includegraphics[width=1.0\columnwidth]{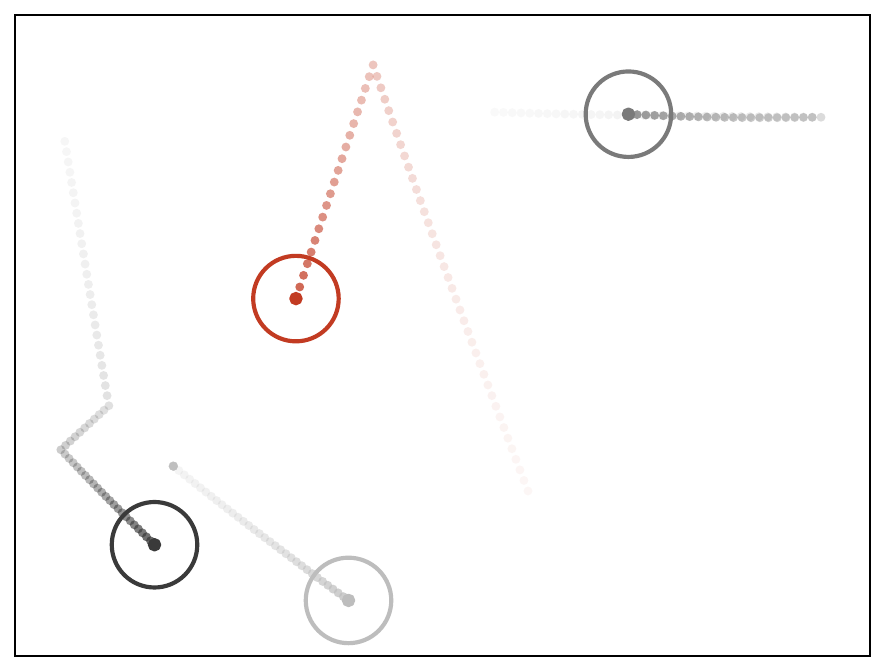}
    \end{subfigure}
    \hspace{2em}
    \begin{subfigure}[b]{\imagewidth}
        \centering
        \includegraphics[width=1.0\columnwidth]{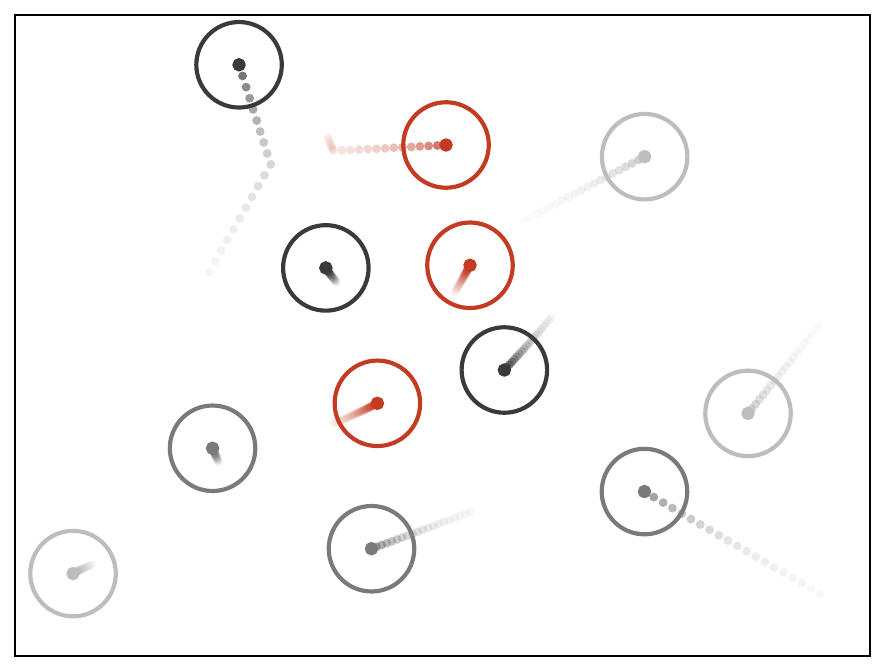}
    \end{subfigure}
    \begin{subfigure}[b]{\imagewidth}
        \centering
        \includegraphics[width=1.0\columnwidth]{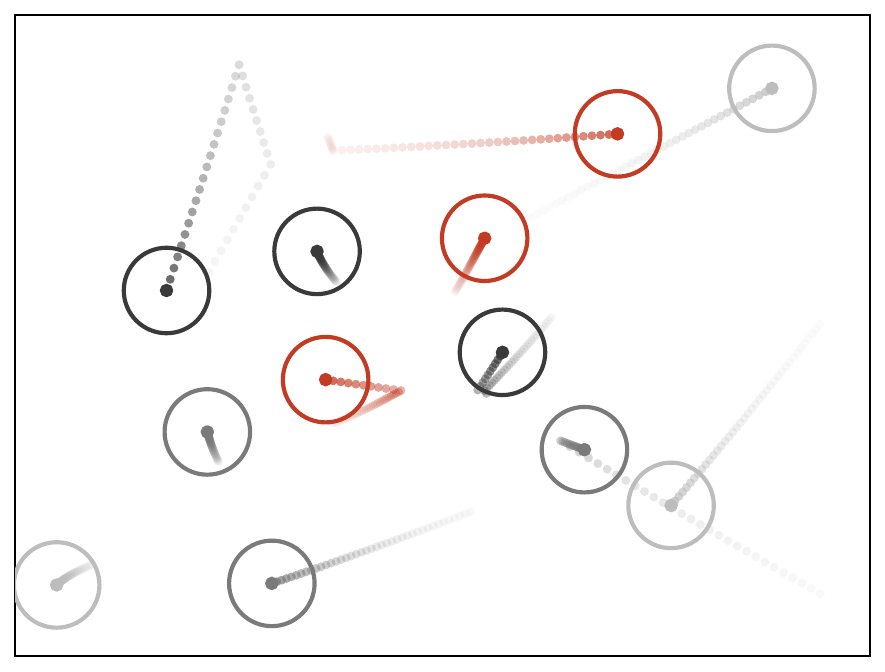}
    \end{subfigure}
    \begin{subfigure}[b]{\imagewidth}
        \centering
        \includegraphics[width=1.0\columnwidth]{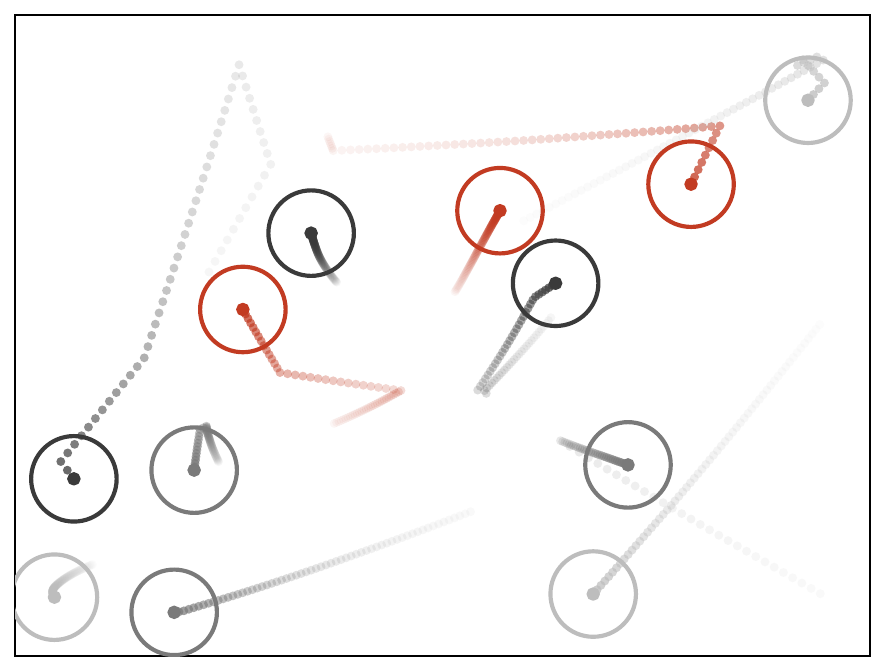}
    \end{subfigure}
    \vspace{-16pt}
    \caption{
        \textbf{Qualitative Results of 2D Simulation.} 
        We compare our method with the selected baselines in both in-distribution 
        and out-of-distribution settings at rollout timesteps 
        $\tau{=}20$, $\tau{=}40$, and $\tau{=}60$.
        Our method produces higher-quality predictions in both settings. 
    In-distribution, all methods produce physically consistent trajectories, 
with CPM achieving the closest agreement with the ground truth.
    NPE and GNS deteriorate 
    in the out-of-distribution setting.
    }
    \label{fig:qualitative_comparison_2d_sim}
    \vspace{-15pt}
  \end{figure*}

\subsection{Improving Sampling with Gradient Descent}

Under CPM, minimizing energy corresponds to generating a prediction
for the future state. Existing methods utilize MCMC sampling methods to sample from this landscape, starting from a noisy initialization (usually Gaussian noise), and following a transition distribution. A common approach for MCMC sampling of energy landscapes is Unadjusted Langevin Dynamics (ULA) \cite{du2019implicit, nijkamp2020anatomy}, formally defined as:
\begin{equation} \label{eq:energy_minimization_langevin}
    y_i^{(k+1)} = y_i^{(k)} - \eta \sum_{j \in \mathcal{Z}_i} \nabla_{y} E_{\theta}(y_i^{(k)}, x_i, x_j) + \sqrt{2\eta}\xi, \quad \xi \sim \mathcal{N}(0, 1)
\end{equation}
where $y_i^{(k)}$ is the state of object $i$ at the $k$-th iteration, 
and $\eta$ is the step size. This is fundamentally gradient descent with added noise to avoid local minima.

\begin{wrapfigure}{r}{0.52\columnwidth}
    \vspace{-24pt}
    \begin{minipage}{\linewidth}
    \begin{algorithm}[H]
    \small
    \caption{\small Inference with Gradient Descent Sampling}
    \label{alg:grad-descent}
    \textbf{Input:} $T$ optimization steps, $S$ gradient descent steps, $\xi \sim \mathcal{N}(0, I)$
    \begin{algorithmic}
    \State Initialize $y^{(T)} \sim \mathcal{N}(0, I)$
    \For{$t = T, \dots, 1$}
        \State $\tilde{y}^{(0)} \gets y^{(t)}$
        \For{$s = 1, \dots, S$}
            \State $\tilde{y}^{(s)} \gets \tilde{y}^{(s-1)} - \eta\,\nabla E_{\theta}(\tilde{y}^{(s-1)}, t)$
        \EndFor
        \State $y^{(t)} \gets \tilde{y}^{(S)}$
        \State $y^{(t-1)} \gets y^{(t)} - \sigma_t\,\nabla E_{\theta}(y^{(t)}, t) + \sigma_t\,\xi$
    \EndFor
    \State \textbf{return} $\mathbf{y}^{(0)}$
    \end{algorithmic}
    \end{algorithm}
    \end{minipage}
    \vspace{-12pt}
\end{wrapfigure}

However, as the number of interacting components increases, the composed energy landscape becomes more complex, making ULA sampling inefficient.  Since CPM has direct access to the energy gradient, we propose to augment the MCMC chain with $S$ inner gradient descent steps at each timestep $t$.
Before transitioning to the next energy landscape $E(\cdot, t{-}1)$, we first refine the current sample by running $S$ gradient descent steps on $E(\cdot, t)$. The converged sample is then used as the starting point for the next timestep. The full procedure is given in Algorithm~\ref{alg:grad-descent}.

\subsection{Generalizable Physical Interactions} 

A key property of CPM is its ability to generalize at test time to systems larger than those seen during training. In our setting, we represent interaction as the additive composition of the same potential function $E_{\theta}$.
As a direct consequence, scaling to an arbitrary number of components requires no retraining. In this setting, inference becomes:
\begin{equation}
\hat{y}_i = \argmin_{y} \sum_{j=1}^P E_{\theta}(y, x_i, x_j) 
\end{equation}
where $P$ is an arbitrary number of objects larger than $N$.

In CPM, each potential function $E_{\theta}$ is evaluated independently, and the global dynamics emerge from their sum. Consequently, zero-shot generalization emerges from jointly optimizing the individual potential functions. Minimizing the composed energy simultaneously accounts for all interactions, allowing the predicted next state to reflect the interaction with an arbitrary number of neighbors. 

\vspace{8pt}
\section{Experiments} \label{sec:experiments}

\subsection{2D Simulation}
\label{sec:2d_simulation}

\vspace{-8pt}

\begin{table*}
    \scriptsize
    \centering
    \begin{tabular}{l@{\hspace{0.5em}}cccc}
    \toprule
     & \multicolumn{2}{c}{\textbf{Similar Distribution}} & \multicolumn{2}{c}{\textbf{Larger Distribution}} \\
    \cmidrule[0.2pt](lr){2-3} \cmidrule[0.2pt](lr){4-5}
    \textbf{Model}
    & \textbf{MSE Position}
    & \textbf{MSE Velocity}
    & \textbf{MSE Position}
    & \textbf{MSE Velocity} \\
    \midrule
    NPE                                & 0.3739 $\pm$ 0.6333  & 1.1372 $\pm$ 1.4008 & 1.2163 $\pm$ 0.5887  & 3.2941 $\pm$ 1.3289 \\
    GNS                                & 0.3971 $\pm$ 0.6177  & 1.1374 $\pm$ 1.2619 & 0.9206 $\pm$ 0.4403  & 2.6434 $\pm$ 1.0584 \\
    CPM (Ours)                        & \textbf{0.1648 $\pm$ 0.3344} & \textbf{0.7537 $\pm$ 1.1207} & \textbf{0.6245 $\pm$ 0.3362} & \textbf{2.1156 $\pm$ 0.9692} \\
    \bottomrule
    \end{tabular}
    \caption{
      \textbf{2D Simulation Evaluation.} We compare our method against widely used neural physics simulators from the literature. We report mean$\,\pm\,$std position and velocity MSE for both in-distribution with 4 balls and out-of-distribution with 12–14 balls. Our method achieves a lower MSE in both settings. CPM results were sampled using $S{=}10$.
    }
    \label{tab:quantitative_2d_sim}
    \vspace{-4pt}
  \end{table*}
  
  \begin{figure}
    \centering
    \scriptsize
    \begin{subfigure}[b]{0.32\textwidth}
      \centering
      \begin{tikzpicture}[baseline]
  \begin{axis}[
    scale only axis,
    width=3.0cm,
    height=2.0cm,
    xlabel={Gradient Descent Steps ($S$)},
    ylabel={MSE Position},
    xmin=0.4, xmax=9.6,
    ymin=0.53, ymax=1.27,
    xtick={1,3,5,7,9},
    ytick={0.6, 0.8, 1.0, 1.2},
    yticklabel style={
      /pgf/number format/fixed,
      /pgf/number format/fixed zerofill,
      /pgf/number format/precision=1,
    },
    grid=major,
    grid style={dashed, gray!30, line width=0.35pt},
    axis x line*=bottom,
    axis y line*=left,
    axis line style={draw=black!80, line width=0.5pt},
    tick align=outside,
    tick style={draw=black!70, line width=0.4pt},
    major tick length=2pt,
    label style={font=\scriptsize},
    xlabel style={yshift=2pt},
    ylabel style={yshift=-2pt},
    tick label style={font=\scriptsize},
  ]
    \addplot[
      color={rgb,255:red,196;green,58;blue,49},
      line width=0.9pt,
      mark=square*,
      mark size=0.8pt,
      mark options={fill={rgb,255:red,196;green,58;blue,49}, draw={rgb,255:red,196;green,58;blue,49}, line width=0.2pt},
    ] coordinates {
      (1, 1.2000)
      (3, 0.8000)
      (5, 0.6785)
      (7, 0.6785)
      (9, 0.6245)
    };
  \end{axis}
\end{tikzpicture}%
    \end{subfigure}\hfill
    \begin{subfigure}[b]{0.32\textwidth}
      \centering
      \begin{tikzpicture}[baseline]
  \begin{axis}[
    scale only axis,
    width=3.0cm,
    height=2.0cm,
    xlabel={Gradient Descent Steps ($S$)},
    ylabel={MSE Velocity},
    xmin=0.4, xmax=9.6,
    ymin=1.65, ymax=5.35,
    xtick={1,3,5,7,9},
    ytick={2.0, 3.0, 4.0, 5.0},
    yticklabel style={
      /pgf/number format/fixed,
      /pgf/number format/fixed zerofill,
      /pgf/number format/precision=1,
    },
    grid=major,
    grid style={dashed, gray!30, line width=0.35pt},
    axis x line*=bottom,
    axis y line*=left,
    axis line style={draw=black!80, line width=0.5pt},
    tick align=outside,
    tick style={draw=black!70, line width=0.4pt},
    major tick length=2pt,
    label style={font=\scriptsize},
    xlabel style={yshift=2pt},
    ylabel style={yshift=-2pt},
    tick label style={font=\scriptsize},
  ]
    \addplot[
      color={rgb,255:red,196;green,58;blue,49},
      line width=0.9pt,
      mark=square*,
      mark size=0.8pt,
      mark options={fill={rgb,255:red,196;green,58;blue,49}, draw={rgb,255:red,196;green,58;blue,49}, line width=0.2pt},
    ] coordinates {
      (1, 5.2000)
      (3, 3.1000)
      (5, 2.7228)
      (7, 2.4528)
      (9, 2.1156)
    };
  \end{axis}
\end{tikzpicture}%
    \end{subfigure}\hfill
    \begin{subfigure}[b]{0.32\textwidth}
      \centering
      \begin{tikzpicture}[baseline]
  \begin{axis}[
    scale only axis,
    width=3.0cm,
    height=2.0cm,
    xlabel={Gradient Descent Steps ($S$)},
    ylabel={Average Energy},
    xmin=0.4, xmax=9.6,
    ymin=22.86, ymax=24.34,
    xtick={1,3,5,7,9},
    ytick={23.0, 23.4, 23.8, 24.2},
    yticklabel style={
      /pgf/number format/fixed,
      /pgf/number format/fixed zerofill,
      /pgf/number format/precision=1,
    },
    grid=major,
    grid style={dashed, gray!30, line width=0.35pt},
    axis x line*=bottom,
    axis y line*=left,
    axis line style={draw=black!80, line width=0.5pt},
    tick align=outside,
    tick style={draw=black!70, line width=0.4pt},
    major tick length=2pt,
    label style={font=\scriptsize},
    xlabel style={yshift=2pt},
    ylabel style={yshift=-2pt},
    tick label style={font=\scriptsize},
  ]
    \addplot[
      color={rgb,255:red,55;green,105;blue,155},
      line width=0.9pt,
      mark=square*,
      mark size=0.8pt,
      mark options={fill={rgb,255:red,55;green,105;blue,155}, draw={rgb,255:red,55;green,105;blue,155}, line width=0.2pt},
    ] coordinates {
      (1, 24.1368)
      (3, 23.4180)
      (5, 23.1367)
      (7, 23.0515)
      (9, 22.9756)
    };
  \end{axis}
\end{tikzpicture}%
    \end{subfigure}
    \caption{
      \textbf{Gradient Descent Steps Ablation.} Ablation study on the number of gradient descent steps performed per timestep in the 2D out-of-distribution setting.
      We report position MSE, velocity MSE, and average energy of the sampled solutions across simulation timesteps. Performance improves and energy decreases as the number of gradient descent steps increases.
    }
    \label{tab:ablation_2d_sim}
    \vspace{-12pt}
  \end{figure}
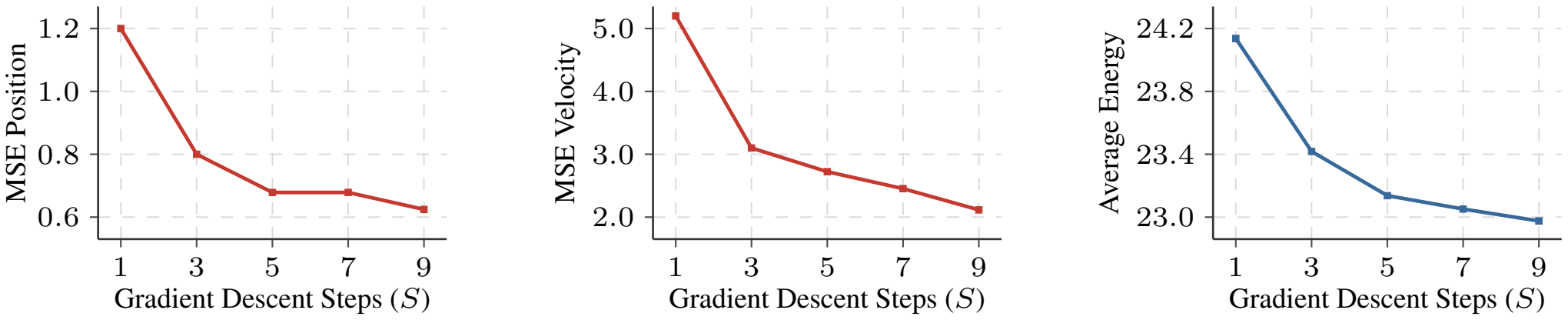

\phantom{.} 

\begin{wrapfigure}{r}{0.53\textwidth}
    \centering
    \vspace{-34pt}
    \begin{minipage}{0.17\textwidth}
        \centering
        \includegraphics[width=1.0\columnwidth]{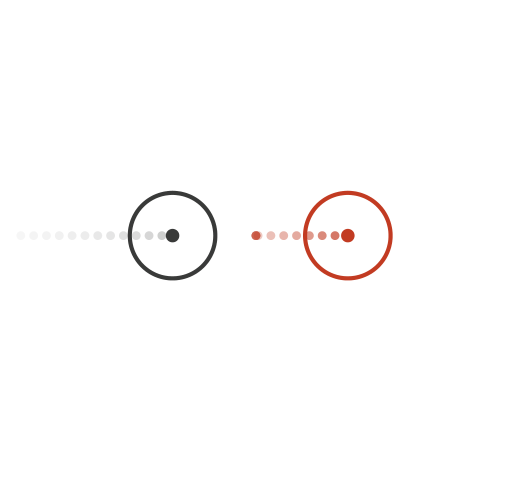}
        \includegraphics[width=1.0\columnwidth]{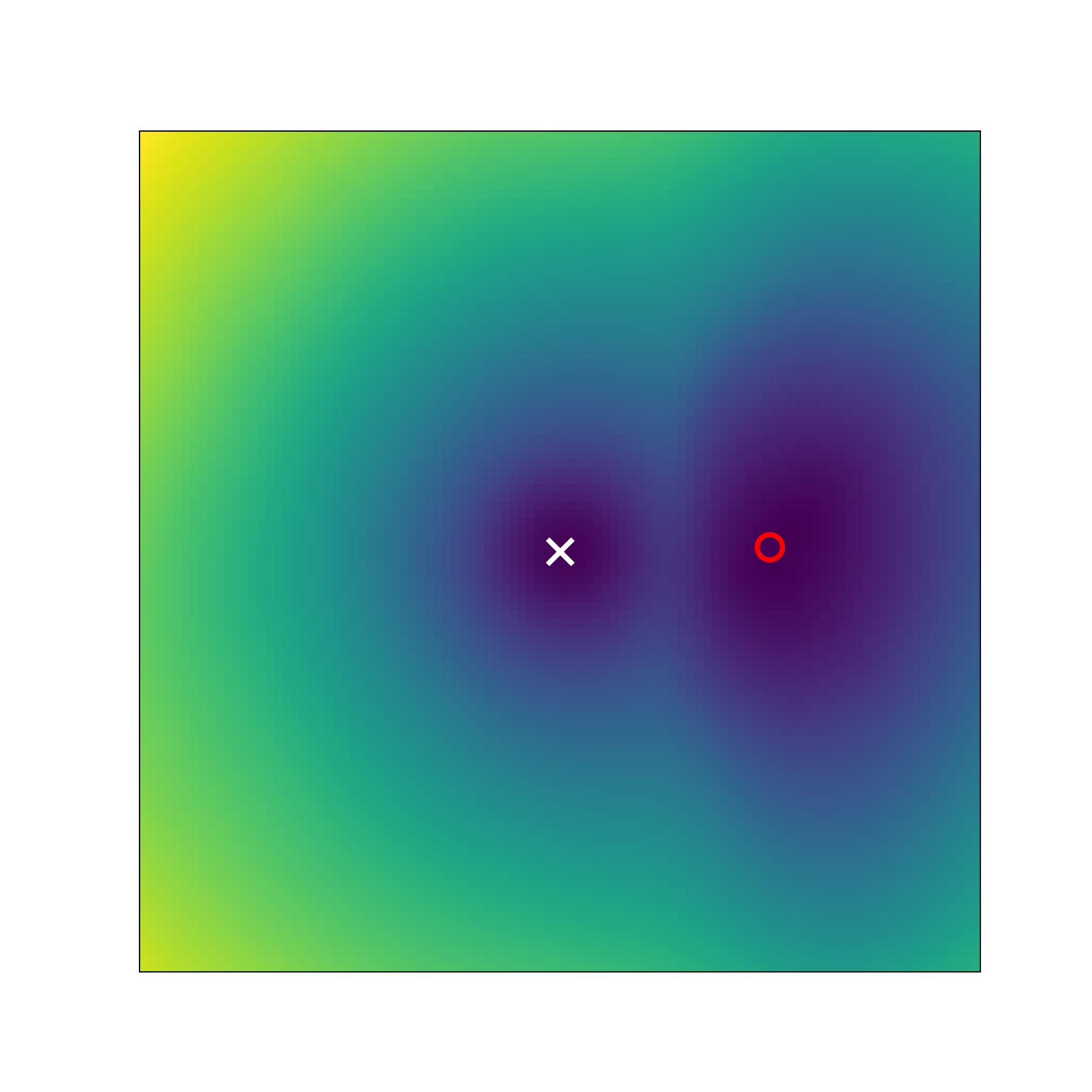}
        \par\vspace{-8pt}
        $E_{\theta}^1$
    \end{minipage}
    \begin{minipage}{0.17\textwidth}
        \centering
        \includegraphics[width=1.0\columnwidth]{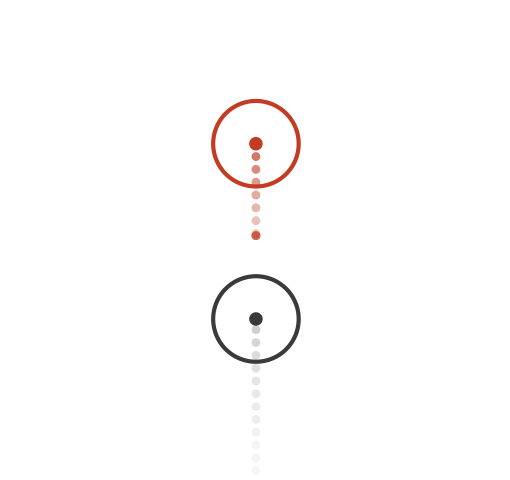}
        \includegraphics[width=1.0\columnwidth]{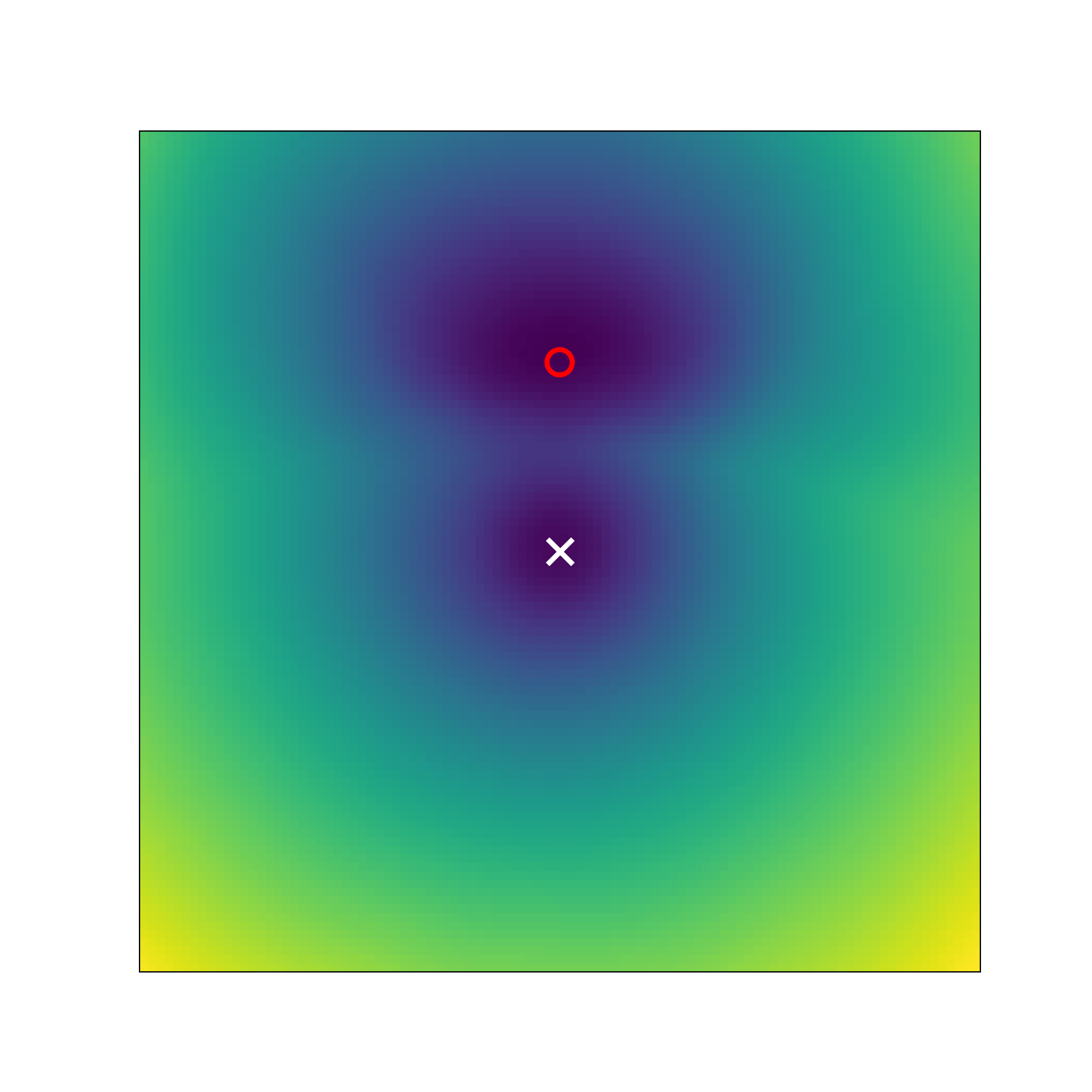}
        \par\vspace{-8pt}
        $E_{\theta}^2$
    \end{minipage}
    \begin{minipage}{0.17\textwidth}
        \centering
        \includegraphics[width=1.0\columnwidth]{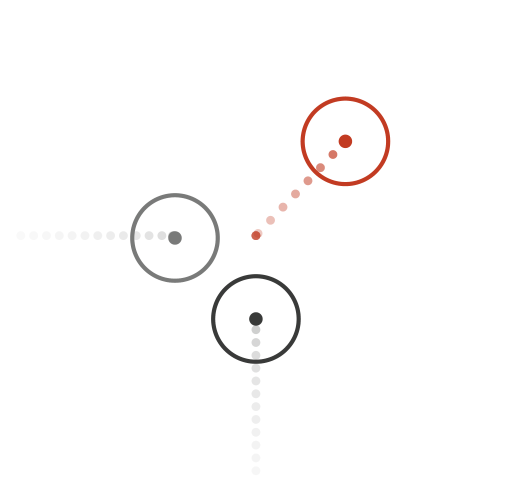}
        \includegraphics[width=1.0\columnwidth]{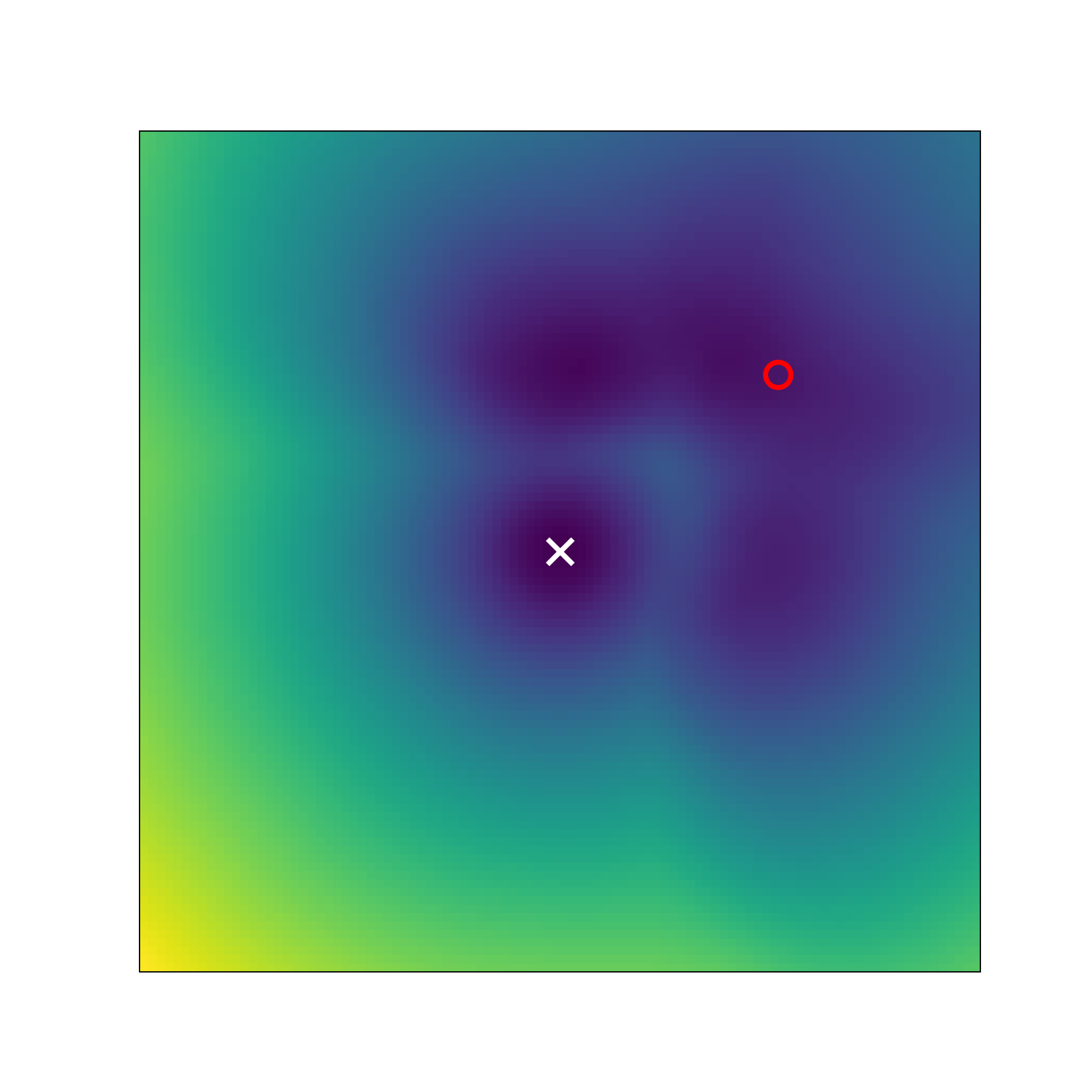}
        \par\vspace{-8pt}
        $E_{\theta}^1 + E_{\theta}^2$
    \end{minipage}
    \caption{
        \textbf{Potential Maps Visualization.} Each column depicts the potential $E_{\theta}$ of the red particle induced by the interaction with neighboring particles. (Left) Potential $E_{\theta}^1$ arising from the interaction of a single neighbor moving horizontally. (Center) Potential $E_{\theta}^2$ arising from the interaction of a single neighbor moving vertically.
        (Right) Composed potential $E_{\theta}^1 + E_{\theta}^2$ when both neighbors interact simultaneously with the red particle. 
        The minimum of the composed landscape corresponds to the predicted movement.
    }
    \label{fig:qualitative_2d_potentials}
    \vspace{-18pt}
\end{wrapfigure}

\vspace{-12pt}
\paragraph{Data.} We consider a world consisting of an arbitrary 
number of balls of uniform mass in a bounded space. 
We follow a setup similar to the one in \cite{chang2016compositional}. 
We randomly generate 30{,}000 trajectories, each with 60 timesteps,
and a number of balls $k{=}4$.  For the out-of-distribution setting, 
we generate 100 trajectories with $k \in [12, 14]$. 
All environments have a resolution of $600 \times 800$ pixels, 
and the velocities are randomly sampled in the range $[0, 60]$ pixels/second. 
In each trajectory, balls do not have global visibility. 
Instead, they can only observe other balls within a radius of 240 pixels. 

\paragraph{Baselines.} We compare 
our method with foundational and widely used physical GNN-based simulation engines. These include Neural Physics Engine (NPE) \cite{chang2016compositional} 
and  Graph Network-based Simulators (GNS) \cite{sanchez2020learning}. 

\paragraph{Quantitative Results.} In Table~\ref{tab:quantitative_2d_sim},
we report the MSE between the predicted and ground-truth position and velocity, 
averaged over 60-timestep rollouts, for both in-distribution and 
out-of-distribution settings.
In-distribution, CPM outperforms all baselines on both metrics, achieving a position MSE of 0.1648 compared with 0.3739 MSE for NPE and a velocity MSE of 0.7537 compared with 1.1372 MSE for NPE. This difference is more significant out-of-distribution, where our method reaches a position MSE of 0.6245 compared to 1.2163 MSE for NPE and 0.9206 MSE for GNS.

\paragraph{Qualitative Results.} In Figure \ref{fig:qualitative_comparison_2d_sim} 
we show trajectory predictions for all methods in an in-distribution setting 
(4 balls) and an out-of-distribution setting (12 balls).
While all methods produce consistent trajectories in-distribution, CPM achieves visibly higher accuracy in the simulation.
In the out-of-distribution setting, the baselines degrade substantially.
NPE trajectories collapse into unphysical curved paths, while 
GNS suffers from a loss of precision that compounds over the rollout.
As a direct consequence of the compositional nature of CPM, the simulation remains stable over an arbitrary number of interacting objects. In Figure \ref{fig:qualitative_2d_potentials} we provide an example of the composition of learned potentials in a 3-particle system.

\paragraph{Ablation Studies.} In Figure \ref{tab:ablation_2d_sim}, we ablate the effect of the number of gradient descent steps performed per timestep in the out-of-distribution setting. We report position MSE, velocity MSE, and mean energy of sampled solutions averaged over timesteps. Performance improves with more steps, converging after $S{=}7$ steps. Notably, lower energy correlates with better predictive accuracy, suggesting that the gradient descent successfully refines samples from the composed potential.

\subsection{2D Simulation with Higher-Order Interactions}
\label{sec:higher_order}

\paragraph{Data.} We generate 2D simulations in which balls interact through both elastic
collisions and smoothed particle hydrodynamics (SPH) forces.
Because density aggregates over neighboring particles, these forces are not pairwise-decomposable.
We therefore extend CPM with a higher-order potential that is composed additively with the pairwise potentials.
We follow the same experimental setup and baselines as in Section~\ref{sec:2d_simulation}.
Simulation, composition, and training details are in Appendix~\ref{appendix:higher_order_settings}.

\paragraph{Quantitative Results.}
In Appendix~\ref{appendix:higher_order_results},
we report the position and velocity MSE,
averaged over 60-timestep rollouts, for both in-distribution and out-of-distribution settings.
CPM achieves the lowest position MSE in both cases,
with 0.1093 in-distribution (compared to 0.2320 for GNS and 0.3202 for NPE)
and 1.4438 out-of-distribution (compared to 1.7376 for GNS and 1.8029 for NPE).

\begin{figure*}
    \centering
    \def\labelwidth{0.06\textwidth}
    \def\imagewidth{0.13\textwidth}
  
    \begin{tabular}{@{}p{\labelwidth}@{}}
      \centering\small 
      \end{tabular} 
      \hspace{1em}
      \begin{subfigure}[b]{0.4\textwidth}
          \centering
          \scriptsize \textbf{In-distribution}
      \end{subfigure}
      \hspace{2em}
      \begin{subfigure}[b]{0.4\textwidth}
          \centering
          \scriptsize \textbf{Out-of-distribution}
      \end{subfigure}
      \\[1ex] 
  
    \begin{tabular}{@{}p{\labelwidth}@{}}
        \centering\scriptsize\textbf{Ground\\Truth} \vspace{5em}
    \end{tabular}
    \hspace{1em}
    \begin{subfigure}[b]{\imagewidth}
        \centering
        \tiny $\tau{=}20$
        \includegraphics[width=1.0\columnwidth, trim=0 50 80 40, clip]{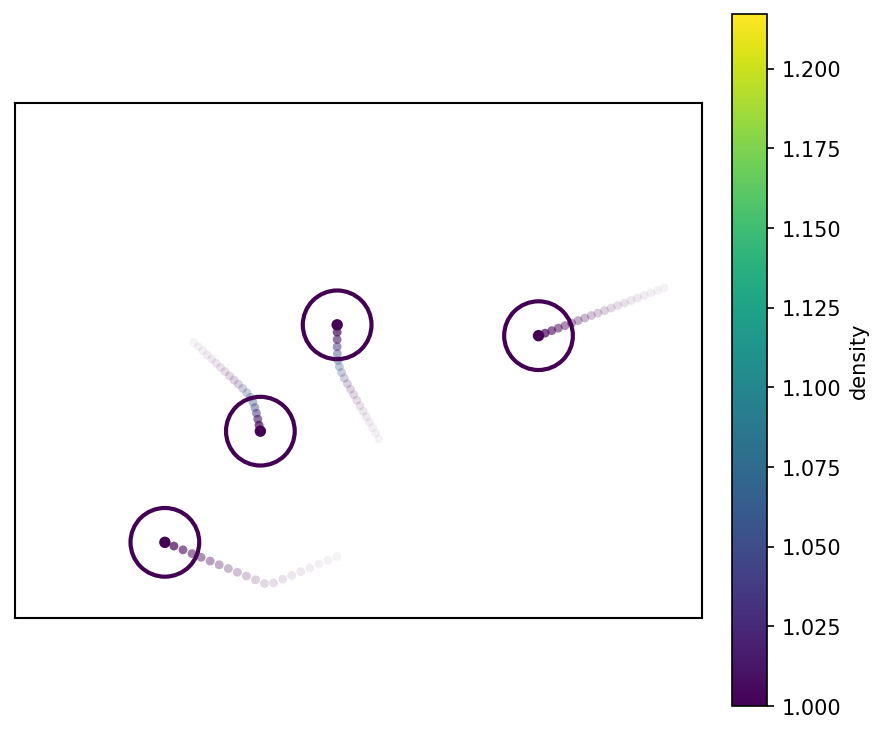}
    \end{subfigure}
    \begin{subfigure}[b]{\imagewidth}
        \centering
        \tiny $\tau{=}40$
        \includegraphics[width=1.0\columnwidth, trim=0 50 80 40, clip]{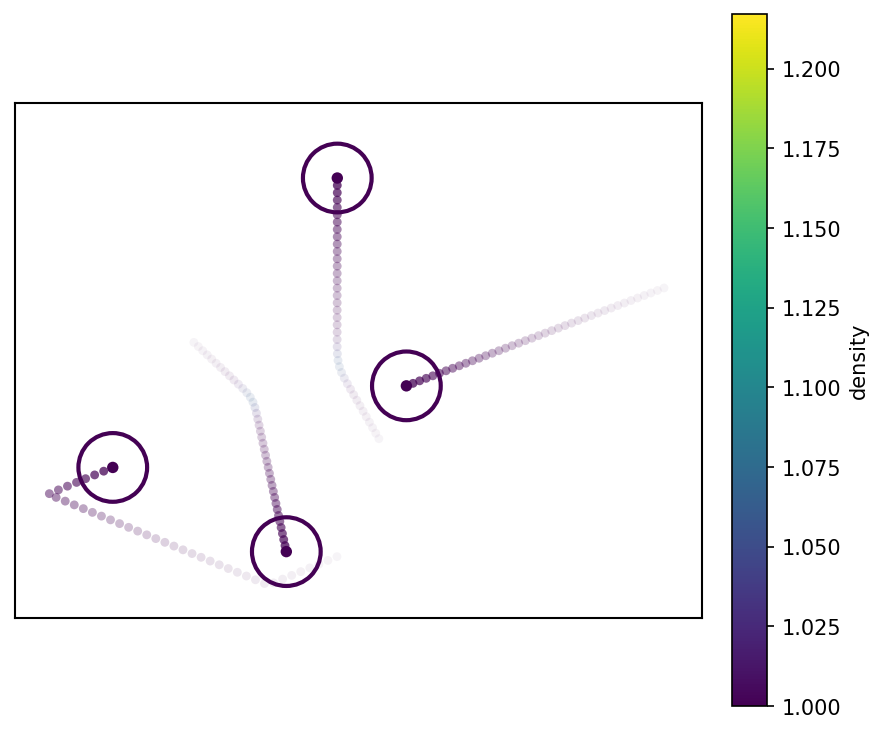}
    \end{subfigure}
    \begin{subfigure}[b]{\imagewidth}
        \centering
        \tiny $\tau{=}60$
        \includegraphics[width=1.0\columnwidth, trim=0 50 80 40, clip]{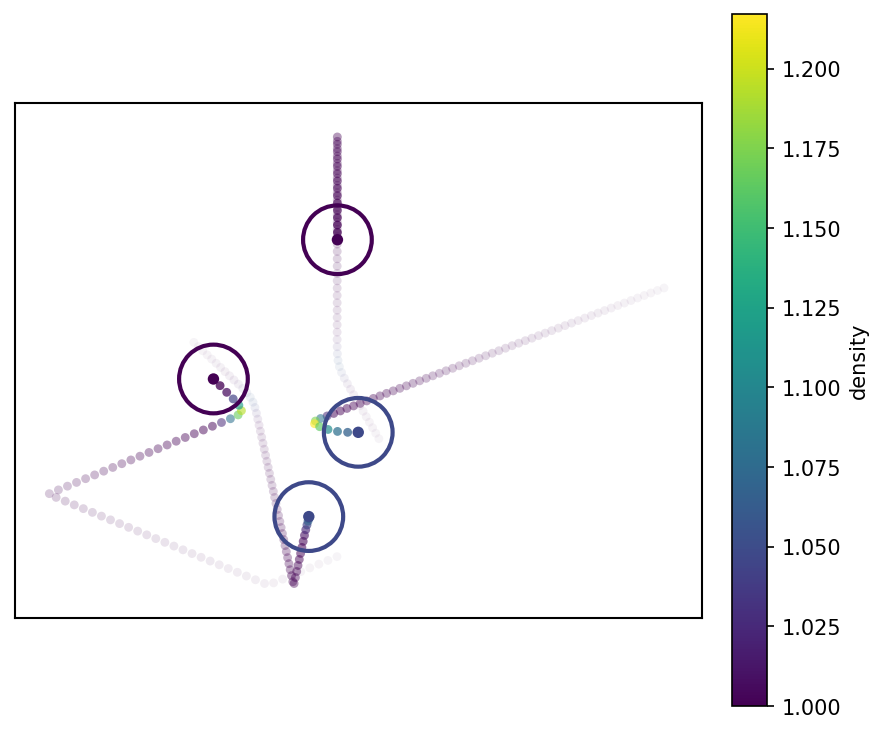}
    \end{subfigure}
    \hspace{1em}
    \begin{subfigure}[b]{\imagewidth}
        \centering
        \tiny $\tau{=}20$
        \includegraphics[width=1.0\columnwidth, trim=0 50 80 40, clip]{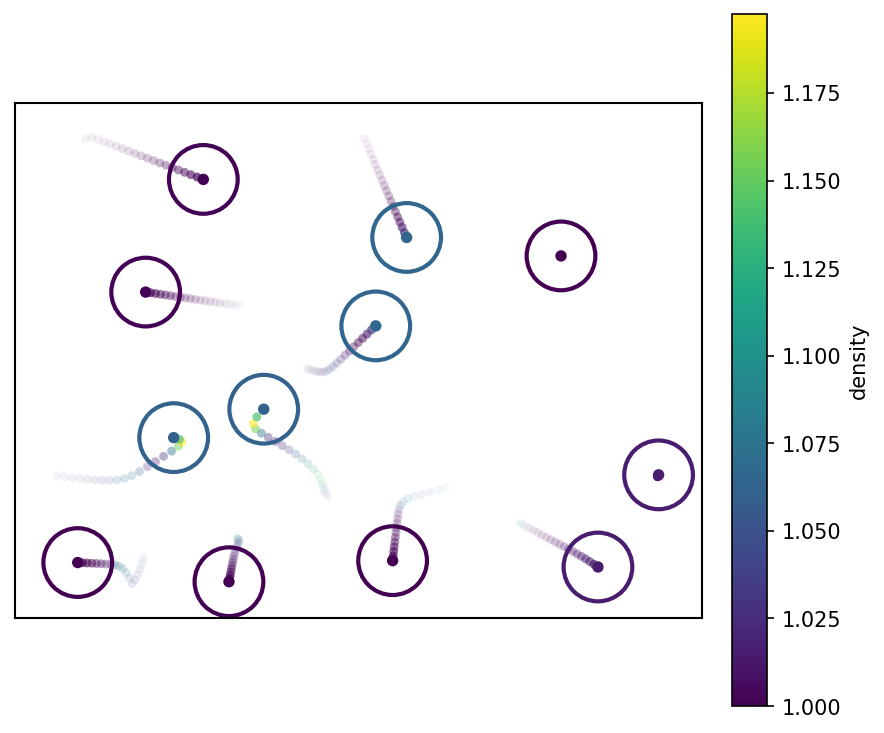}
    \end{subfigure}
    \begin{subfigure}[b]{\imagewidth}
        \centering
        \tiny $\tau{=}40$
        \includegraphics[width=1.0\columnwidth, trim=0 50 80 40, clip]{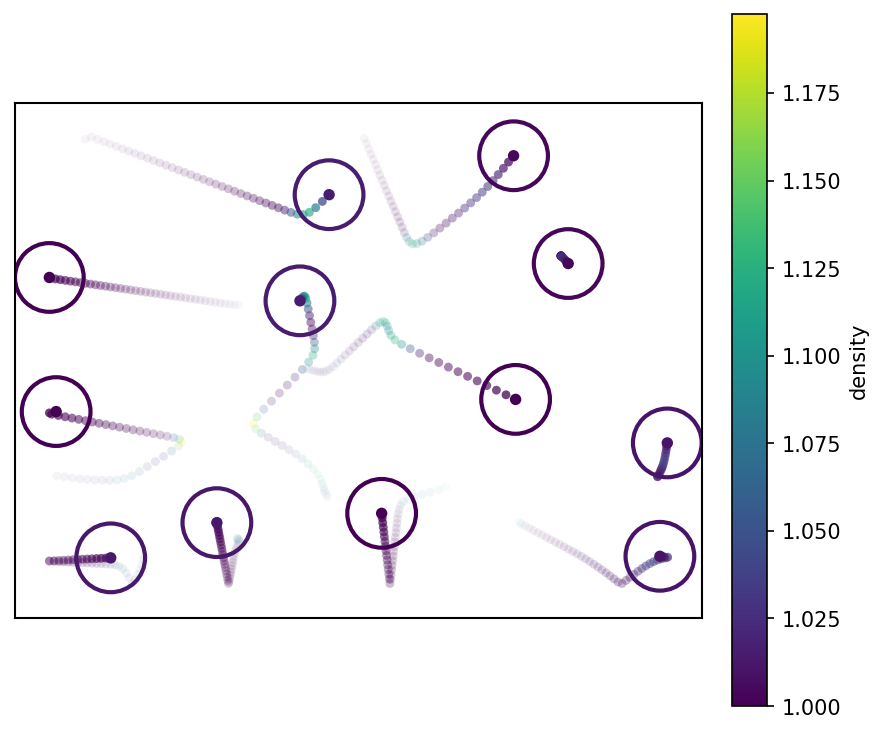}
    \end{subfigure}
    \begin{subfigure}[b]{\imagewidth}
        \centering
        \tiny $\tau{=}60$
        \includegraphics[width=1.0\columnwidth, trim=0 50 80 40, clip]{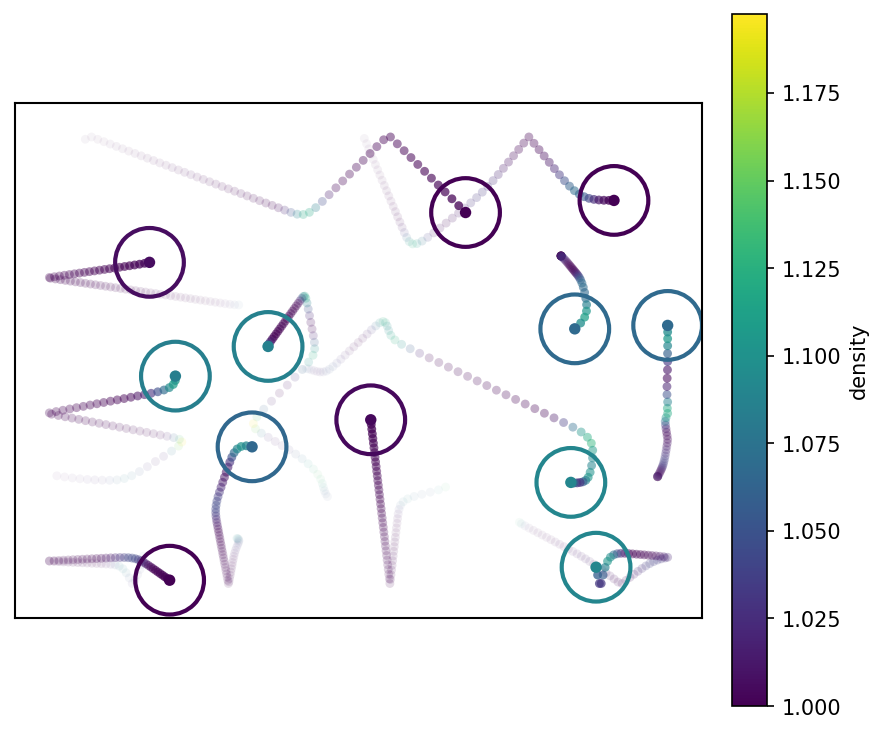}
    \end{subfigure}
    \begin{subfigure}[b]{0.015\textwidth}
        \centering 
        \includegraphics[width=1.0\columnwidth, trim=350 0 20 0, clip]{figs/2d_high_order/gt_ood/frame_059.png}
    \end{subfigure}
    \vspace{-20pt}

    \begin{tabular}{@{}p{\labelwidth}@{}}
        \centering\scriptsize\textbf{NPE} \vspace{5em}
    \end{tabular}
    \hspace{1em}
    \begin{subfigure}[b]{\imagewidth}
        \centering
        \includegraphics[width=1.0\columnwidth, trim=0 50 80 40, clip]{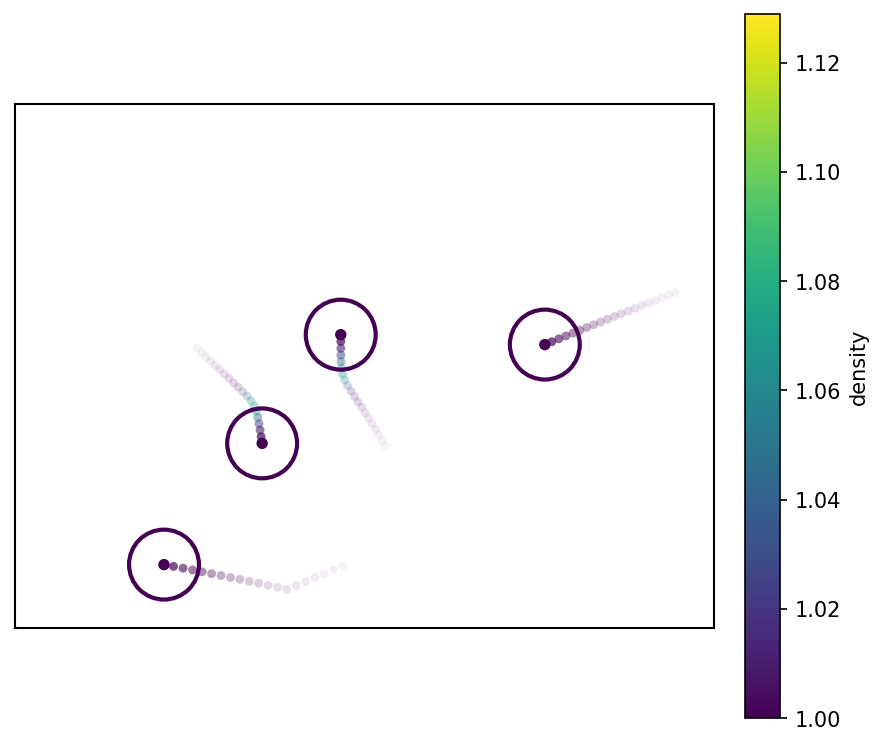}
    \end{subfigure}
    \begin{subfigure}[b]{\imagewidth}
        \centering
        \includegraphics[width=1.0\columnwidth, trim=0 50 80 40, clip]{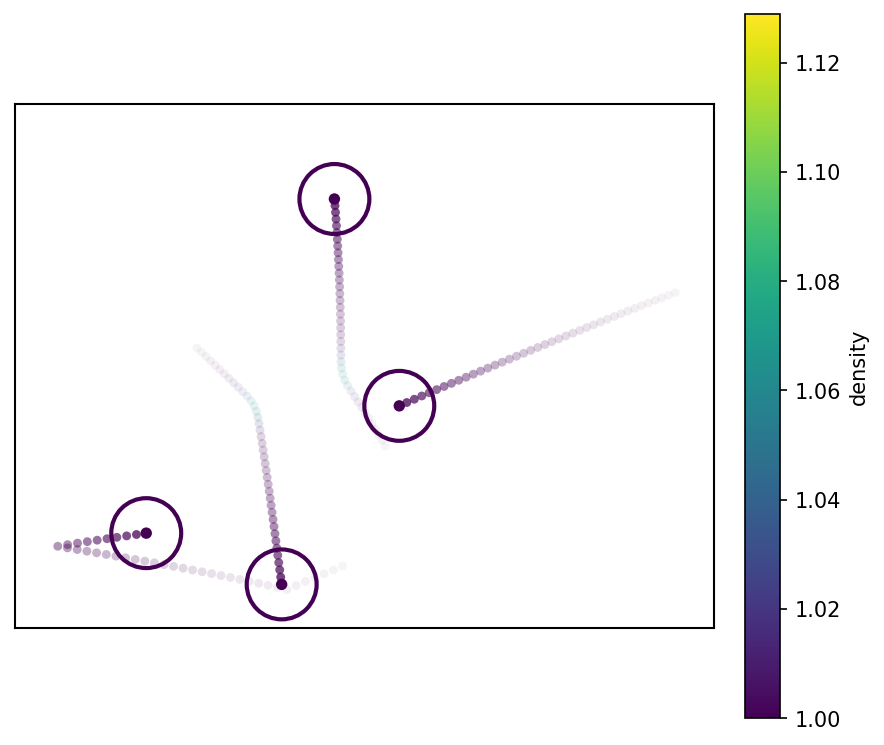}
    \end{subfigure}
    \begin{subfigure}[b]{\imagewidth}
        \centering
        \includegraphics[width=1.0\columnwidth, trim=0 50 80 40, clip]{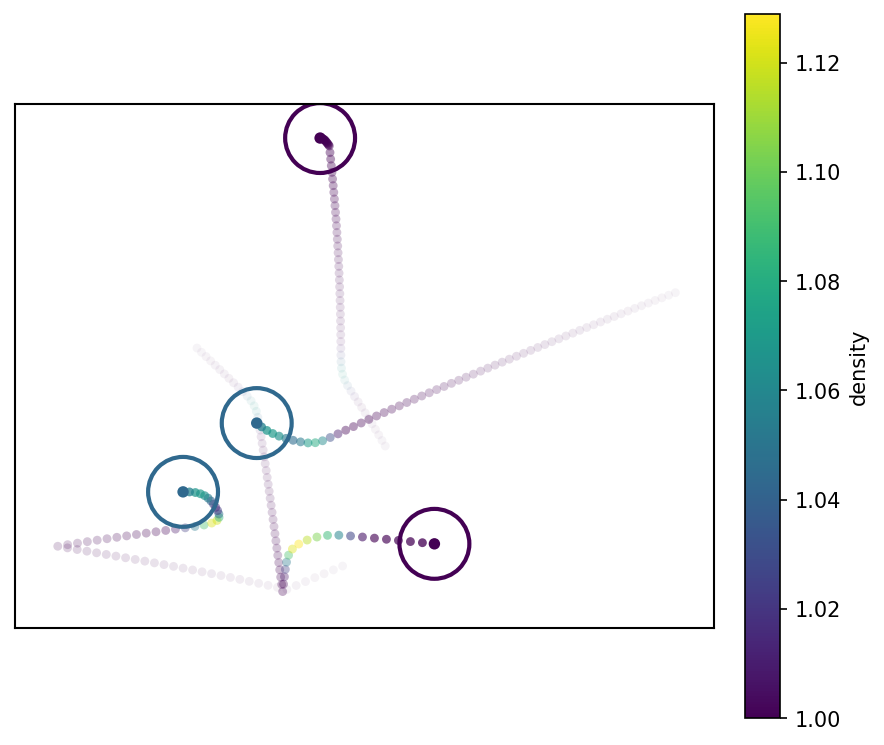}
    \end{subfigure}
    \hspace{1em}
    \begin{subfigure}[b]{\imagewidth}
        \centering
        \includegraphics[width=1.0\columnwidth, trim=0 50 80 40, clip]{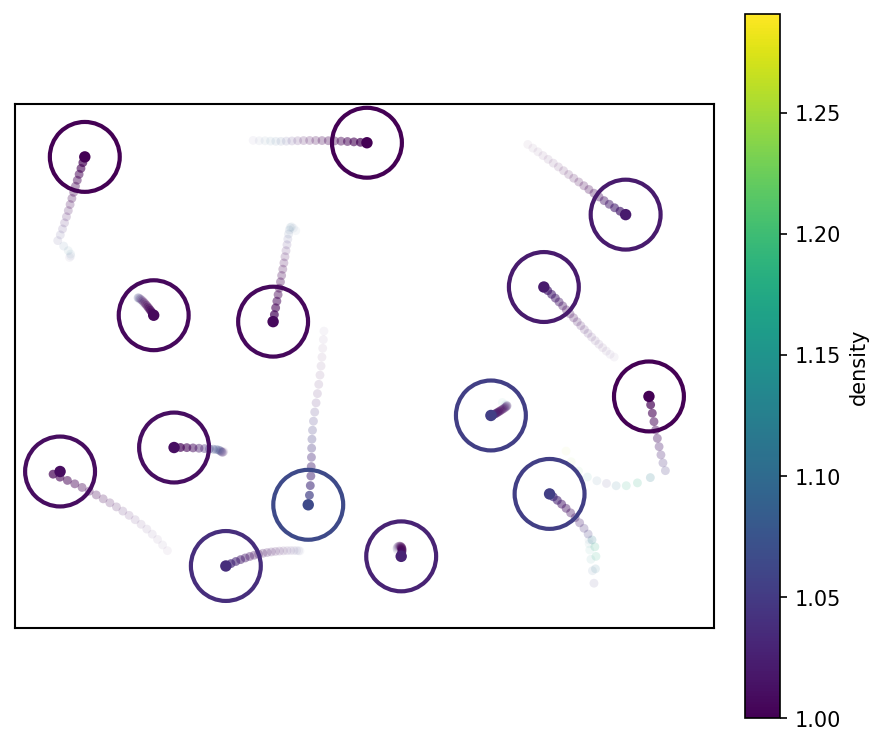}
    \end{subfigure}
    \begin{subfigure}[b]{\imagewidth}
        \centering
        \includegraphics[width=1.0\columnwidth, trim=0 50 80 40, clip]{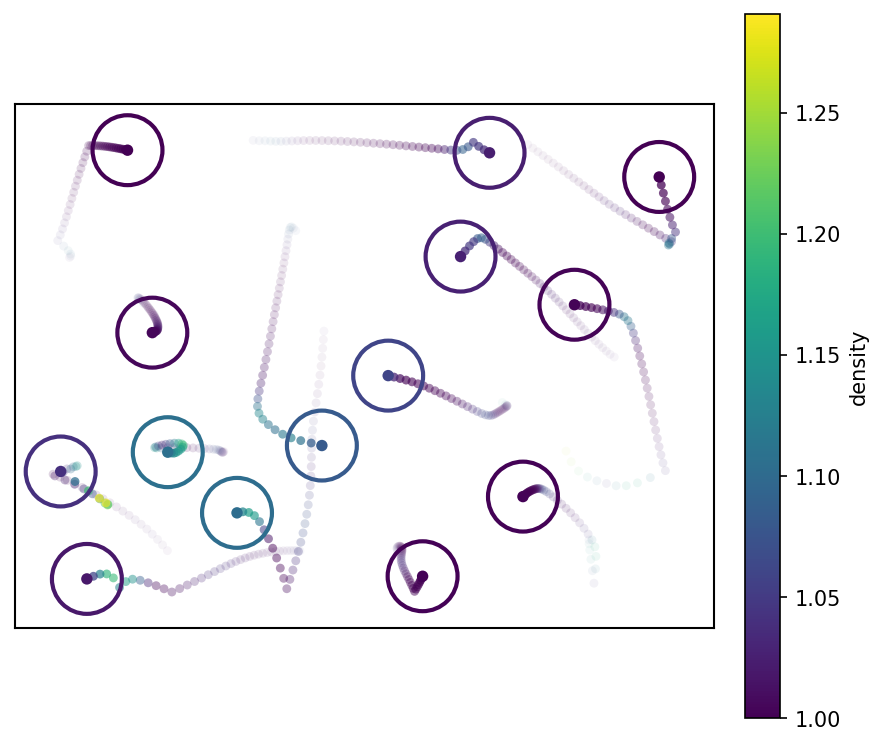}
    \end{subfigure}
    \begin{subfigure}[b]{\imagewidth}
        \centering
        \includegraphics[width=1.0\columnwidth, trim=0 50 80 40, clip]{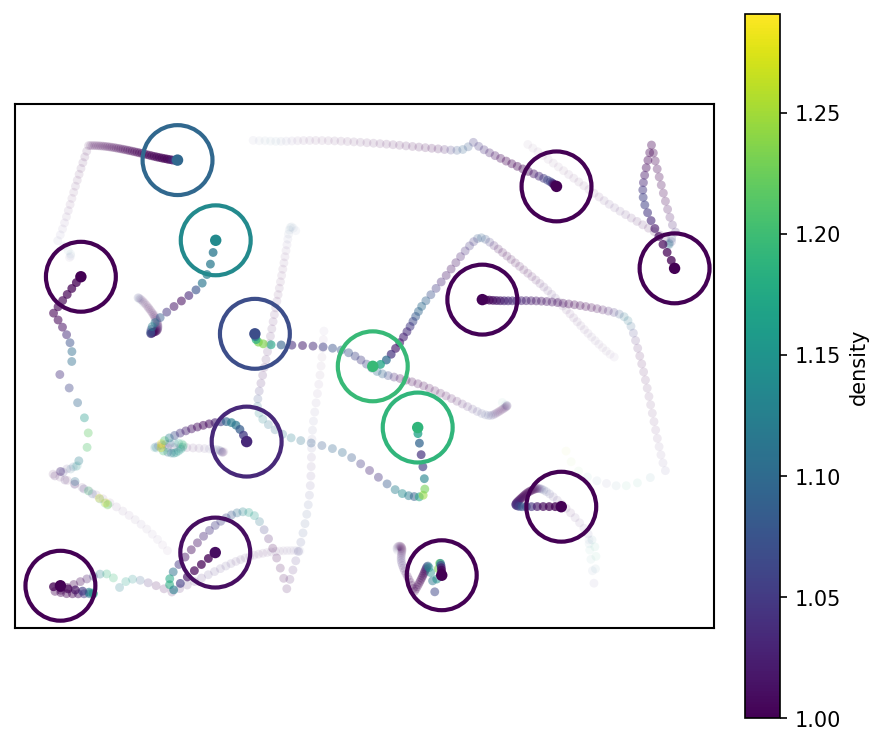}
    \end{subfigure}
    \begin{subfigure}[b]{0.015\textwidth}
        \centering 
        \includegraphics[width=1.0\columnwidth, trim=350 0 20 0, clip]{figs/2d_high_order/gt_ood/frame_059.png}
    \end{subfigure}
    \vspace{-16pt}
    
    \begin{tabular}{@{}p{\labelwidth}@{}}
        \centering\scriptsize\textbf{GNS} \vspace{5em}
    \end{tabular}
    \hspace{1em}
    \begin{subfigure}[b]{\imagewidth}
        \centering
        \includegraphics[width=1.0\columnwidth, trim=0 50 80 40, clip]{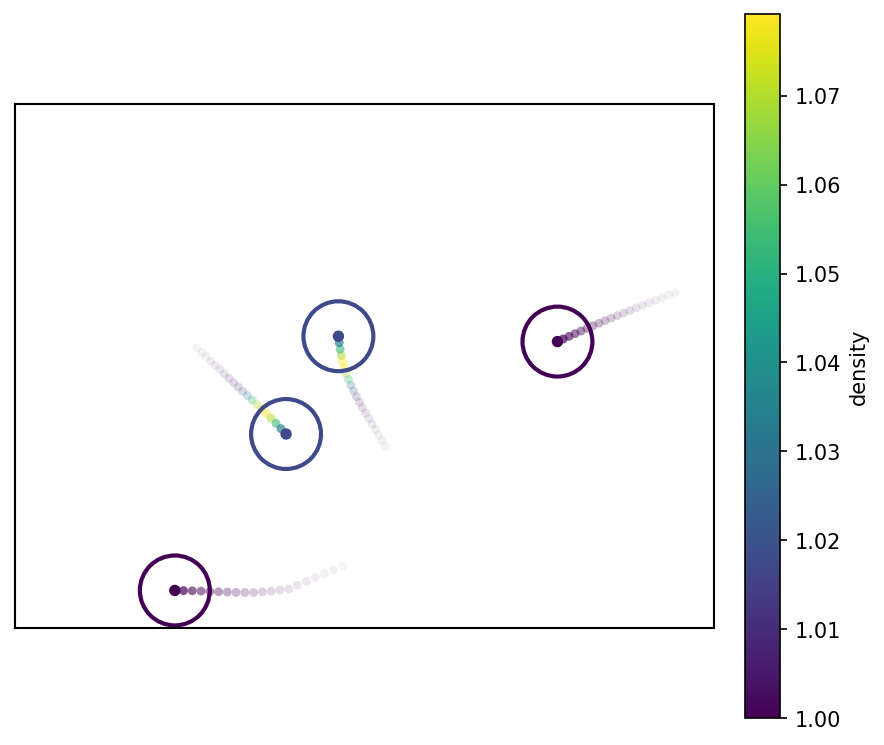}
    \end{subfigure}
    \begin{subfigure}[b]{\imagewidth}
        \centering
        \includegraphics[width=1.0\columnwidth, trim=0 50 80 40, clip]{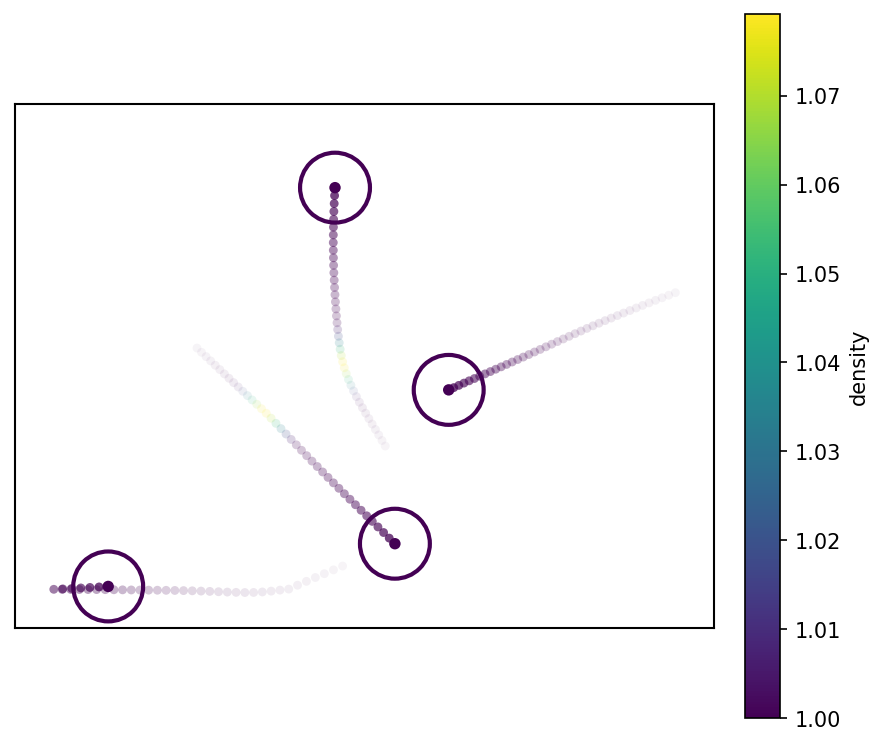}
    \end{subfigure}
    \begin{subfigure}[b]{\imagewidth}
        \centering
        \includegraphics[width=1.0\columnwidth, trim=0 50 80 40, clip]{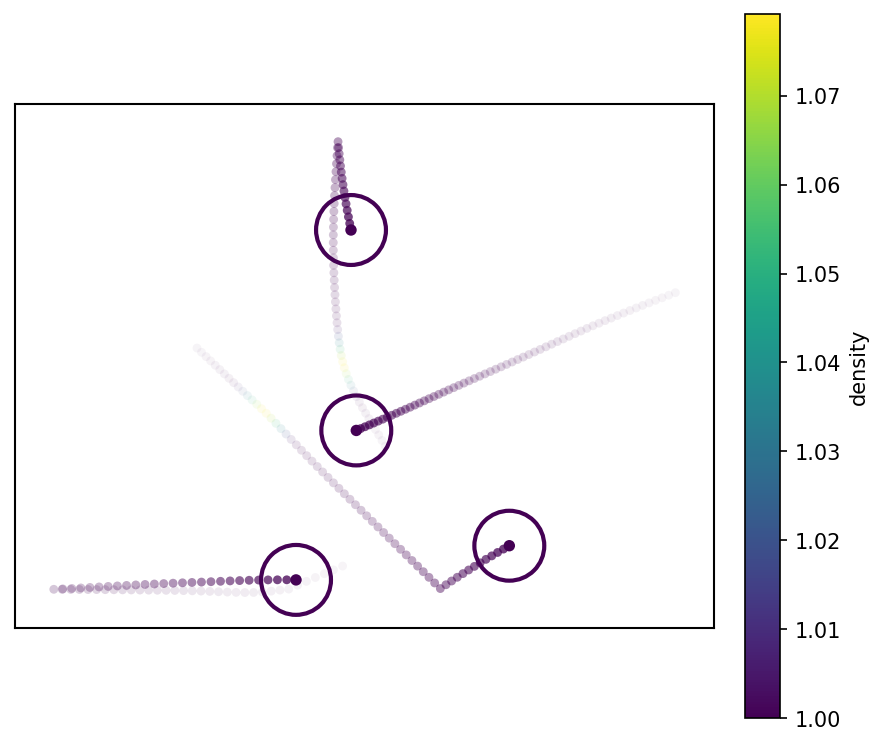}
    \end{subfigure}
    \hspace{1em}
    \begin{subfigure}[b]{\imagewidth}
        \centering
        \includegraphics[width=1.0\columnwidth, trim=0 50 80 40, clip]{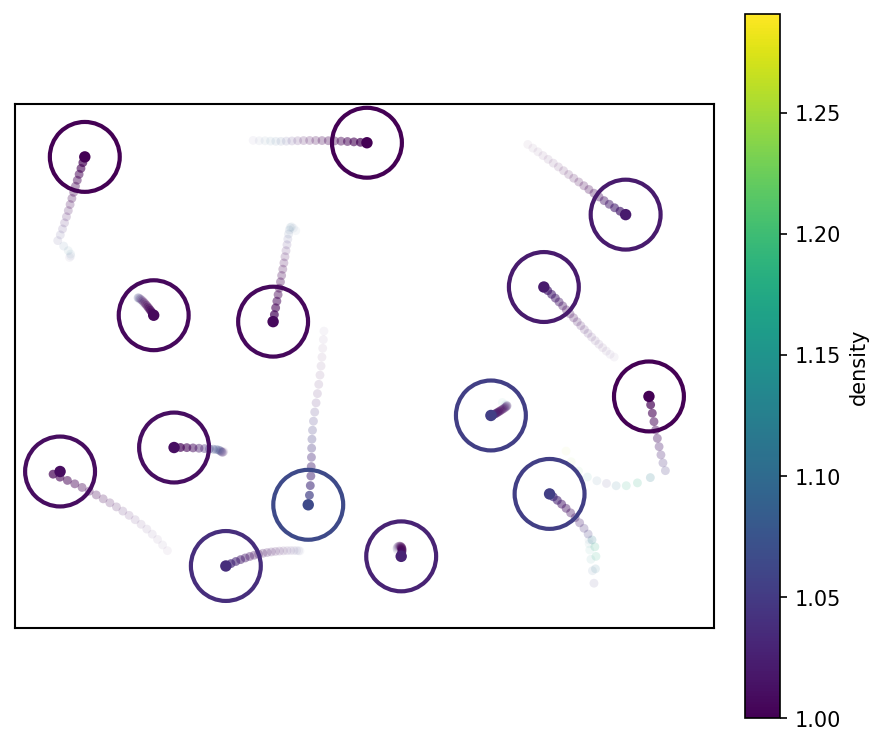}
    \end{subfigure}
    \begin{subfigure}[b]{\imagewidth}
        \centering
        \includegraphics[width=1.0\columnwidth, trim=0 50 80 40, clip]{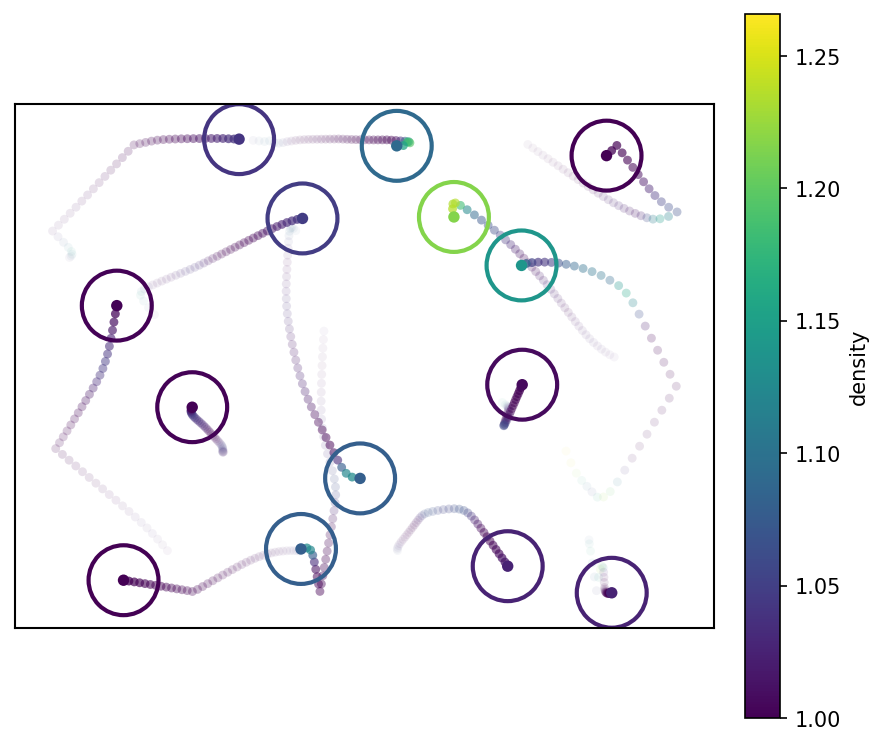}
    \end{subfigure}
    \begin{subfigure}[b]{\imagewidth}
        \centering
        \includegraphics[width=1.0\columnwidth, trim=0 50 80 40, clip]{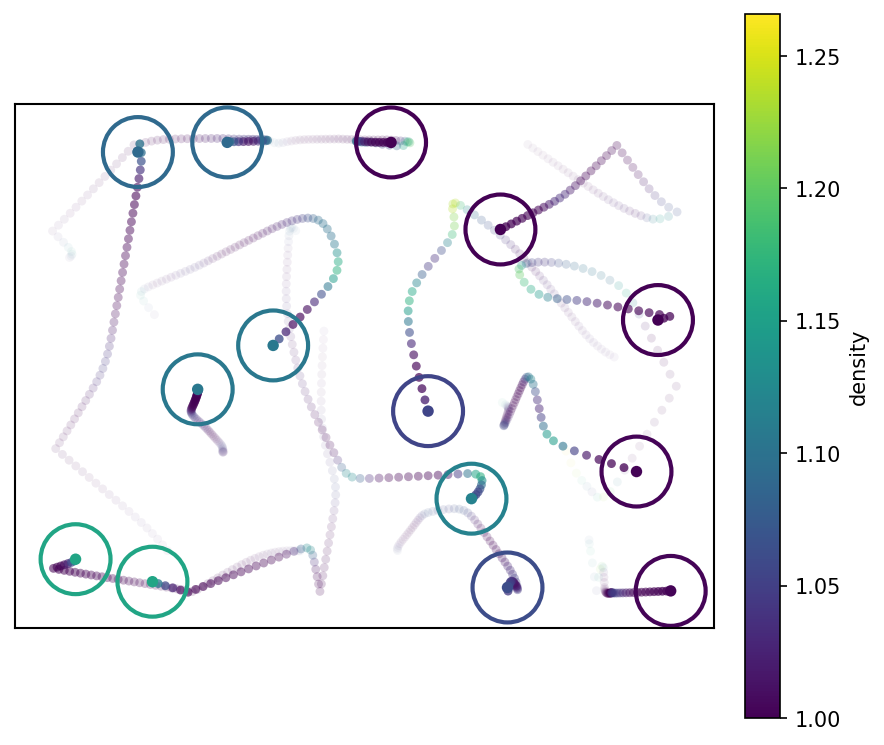}
    \end{subfigure}
    \begin{subfigure}[b]{0.015\textwidth}
        \centering 
        \includegraphics[width=1.0\columnwidth, trim=350 0 20 0, clip]{figs/2d_high_order/gt_ood/frame_059.png}
    \end{subfigure}
    \vspace{-16pt}
    
    \begin{tabular}{@{}p{\labelwidth}@{}}
      \centering\scriptsize\textbf{CPM\\(Ours)} \vspace{5em}
    \end{tabular}
    \hspace{1em}
    \begin{subfigure}[b]{\imagewidth}
        \centering
        \includegraphics[width=1.0\columnwidth, trim=0 50 80 40, clip]{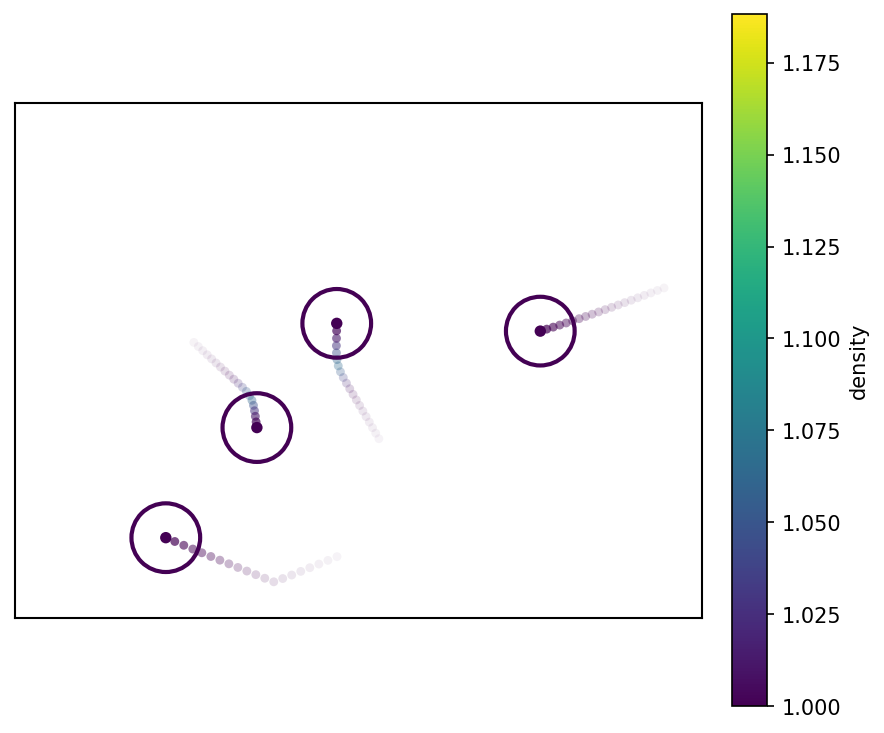}
    \end{subfigure}
    \begin{subfigure}[b]{\imagewidth}
        \centering
        \includegraphics[width=1.0\columnwidth, trim=0 50 80 40, clip]{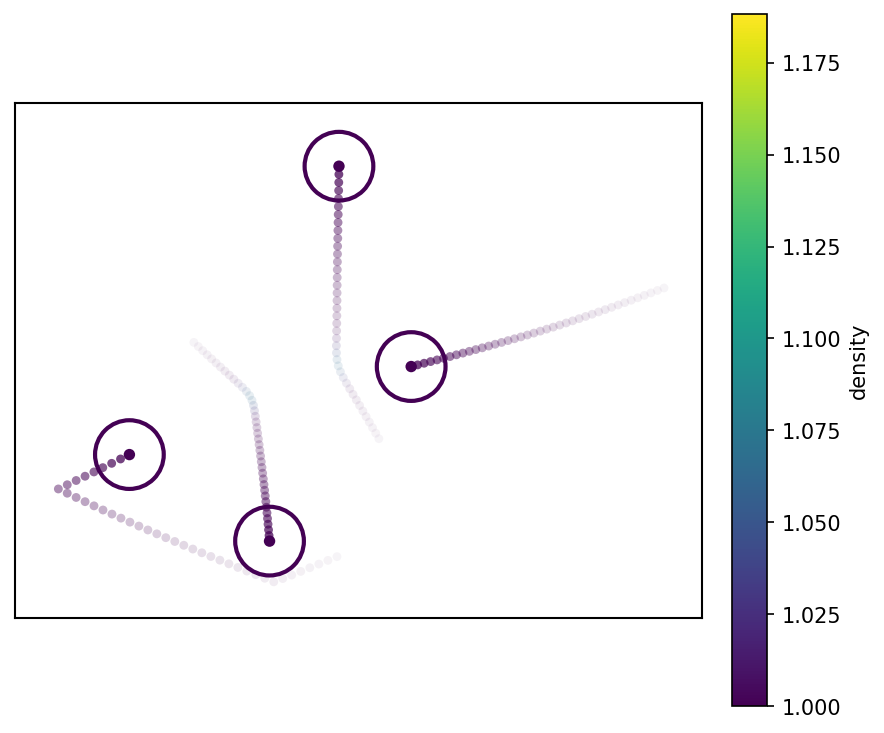}
    \end{subfigure}
    \begin{subfigure}[b]{\imagewidth}
        \centering
        \includegraphics[width=1.0\columnwidth, trim=0 50 80 40, clip]{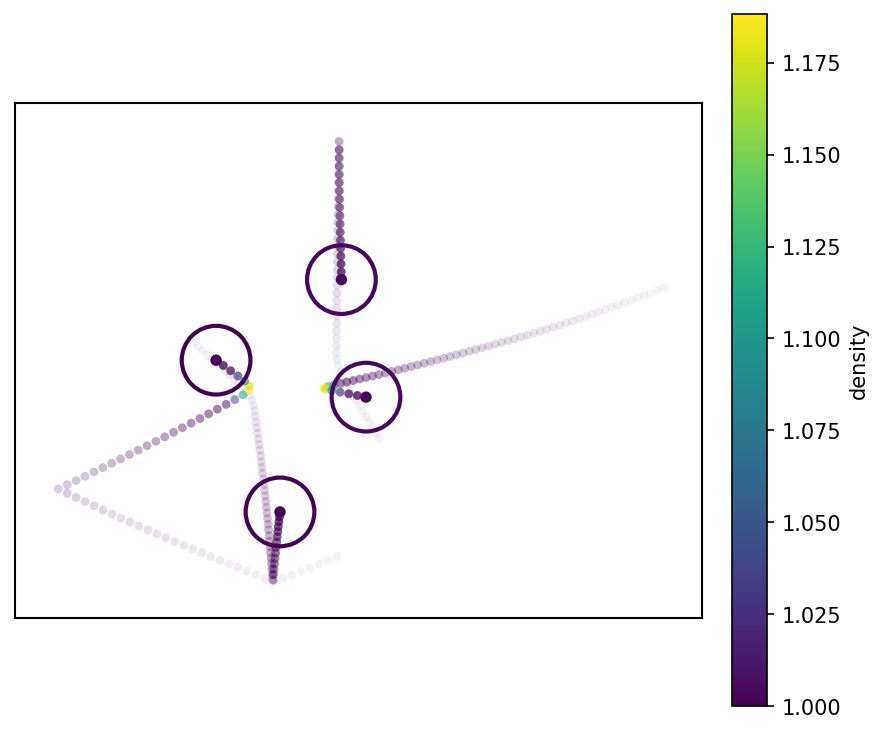}
    \end{subfigure}
    \hspace{1em}    
    \begin{subfigure}[b]{\imagewidth}
        \centering
        \includegraphics[width=1.0\columnwidth, trim=0 50 80 40, clip]{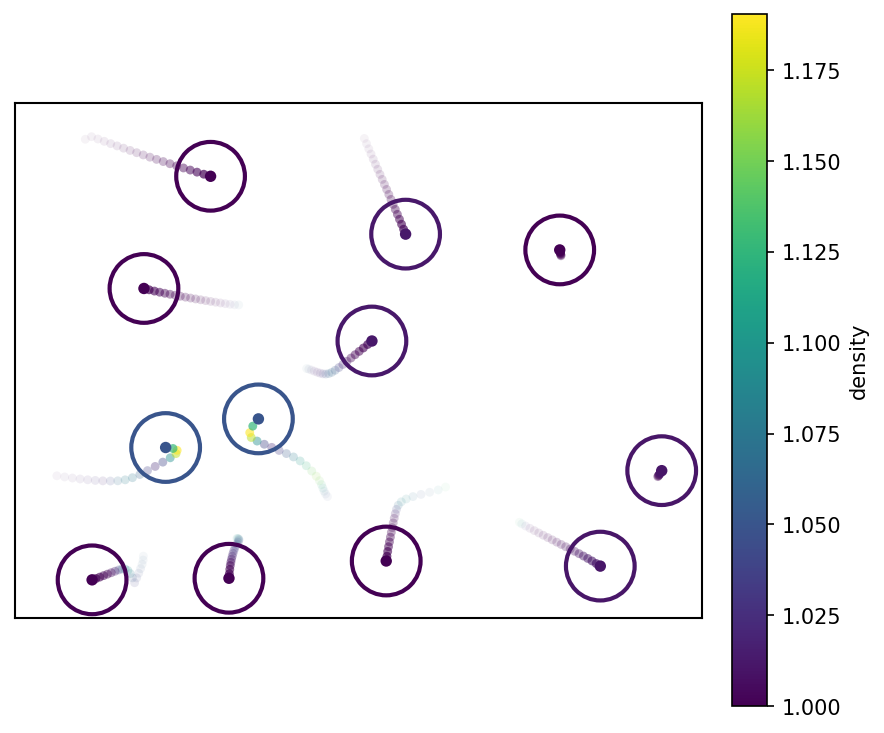}
    \end{subfigure}
    \begin{subfigure}[b]{\imagewidth}
        \centering
        \includegraphics[width=1.0\columnwidth, trim=0 50 80 40, clip]{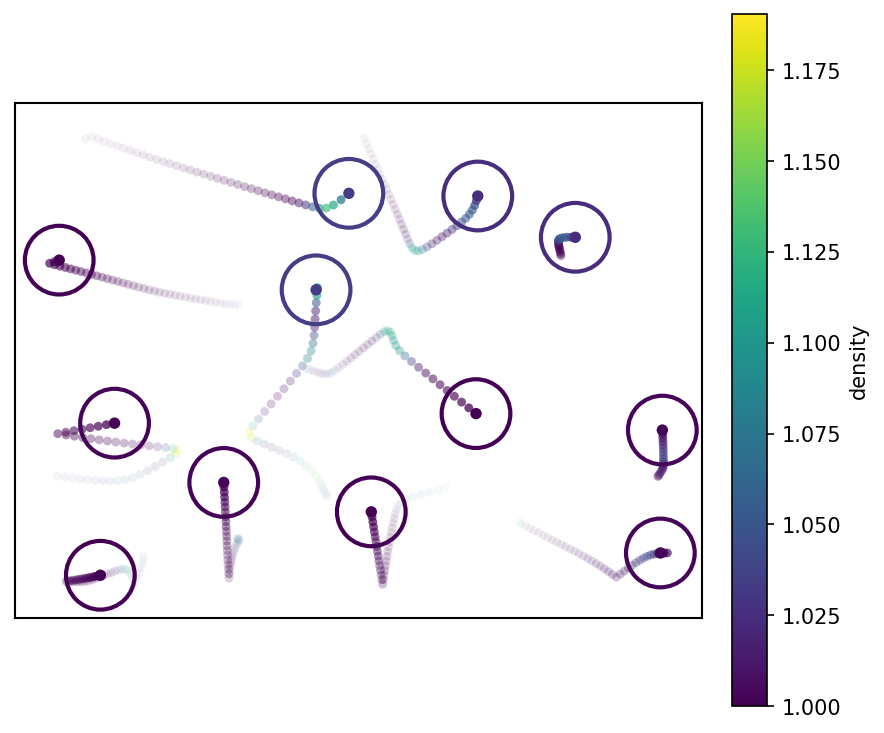}
    \end{subfigure}
    \begin{subfigure}[b]{\imagewidth}
        \centering
        \includegraphics[width=1.0\columnwidth, trim=0 50 80 40, clip]{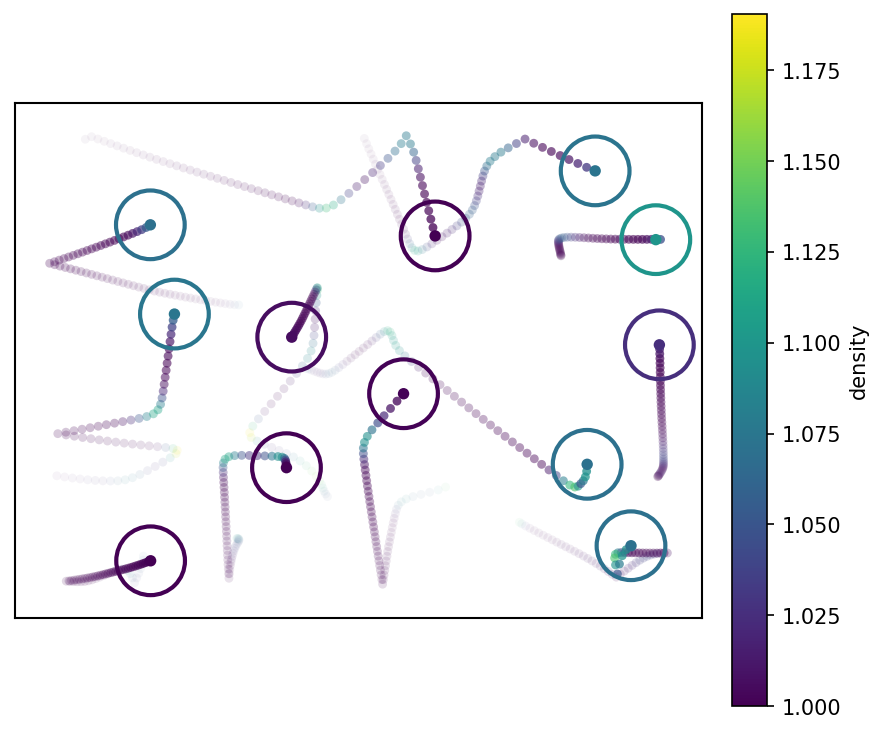}
    \end{subfigure}
    \begin{subfigure}[b]{0.015\textwidth}
        \centering 
        \includegraphics[width=1.0\columnwidth, trim=350 0 20 0, clip]{figs/2d_high_order/gt_ood/frame_059.png}
    \end{subfigure} 
    \vspace{-16pt}
    \caption{
        \textbf{Qualitative Results of 2D High-Order Simulation.} 
        We compare our method with the selected baselines in both in-distribution 
        and out-of-distribution settings at rollout timesteps 
        $\tau{=}20$, $\tau{=}40$, and $\tau{=}60$.
        In this Figure, color intensity represents the density of the particles.
        CPM produces the most accurate predictions in both in-distribution and out-of-distribution settings.
    }
    \label{fig:qualitative_comparison_2d_sim_high_order}
    \vspace{-15pt}
  \end{figure*}

\paragraph{Qualitative Results.}
In Figure~\ref{fig:qualitative_comparison_2d_sim_high_order},
we show trajectory predictions for all methods in an in-distribution setting
(4 balls) and an out-of-distribution setting (12-14 balls).
CPM produces the most accurate predictions in both settings,
while NPE and GNS degrade more severely as the number of interacting objects increases.
In Appendix~\ref{appendix:higher_order_results},
we show the learned potentials acting on a query particle.

\subsection{2D Simulation with Anisotropic Interactions}
\label{sec:anisotropic}

\paragraph{Data.} We generate 2D simulations in which balls interact through elastic collisions
as well as anisotropic dipole-dipole interactions that depend on both the relative direction
between balls and their orientations.
We extend CPM so that the pairwise potentials are additionally conditioned on direction and orientation.
We follow the same experimental setup and baselines as in Section~\ref{sec:2d_simulation}.
Simulation, composition, and training details are in Appendix~\ref{appendix:anisotropic_settings}.

\paragraph{Quantitative Results.}
In Appendix~\ref{appendix:anisotropic_results},
we report the MSE between predicted and ground-truth position, velocity, orientation,
and angular velocity, averaged over 60-timestep rollouts, for both in-distribution
and out-of-distribution settings.
CPM achieves the lowest position MSE in both cases,
with 0.2730 in-distribution (compared to 0.3949 for GNS and 0.4619 for NPE)
and 0.7633 out-of-distribution (compared to 1.1424 for GNS and 1.4786 for NPE).
Likewise, CPM achieves the lowest angular velocity MSE,
with 1.9371 in-distribution (compared to 2.2466 for GNS and 2.5269 for NPE)
and 9.4770 out-of-distribution (compared to 10.5536 for GNS and 12.1953 for NPE).

\paragraph{Qualitative Results.}
In Appendix~\ref{appendix:anisotropic_results}
we show the learned potentials acting on a query particle.
Additionally, we compare rollouts under anisotropic interactions in both in-distribution and
out-of-distribution settings.
CPM produces the most accurate predictions in both cases,
whereas NPE and GNS fail to correctly model the anisotropic interactions and
tend to collapse particles into clusters.

\subsection{3D Simulation}

\paragraph{Data.} We adopt the same 3D environment as in \cite{li2020visual},  
 which simulates the motion and interaction of three rigid cubes.
 The cubes are arranged in a vertical stack and released from above, colliding 
 with each other as they fall. Each cube consists of 64 particles.
 Following the setup of \cite{li2020visual}, the gravitational
acceleration is not constant; instead,
for each simulation, it is sampled uniformly from the range $[-15.0, -5.0]$.
For each rollout, we consider 40 timesteps.

\paragraph{Baselines.} We compare with well-established GNN-based physics 
simulators from the literature,
including Graph Network-based Simulators (GNS) \cite{sanchez2020learning},
Dynamic Particle Interaction Networks (DPI) \cite{li2018learning}, 
equivariant graph methods such as Equivariant Graph Neural Networks
(EGNN) \cite{satorras2021n}, and 
state-of-the-art equivariant methods that explicitly disentangle gravity 
such as Subequivariant Graph Neural Networks
(SGNN) \cite{han2022learning}.

\begin{table*}[t]
    \centering
    \scriptsize
    \renewcommand{\arraystretch}{1.05}
    \setlength{\tabcolsep}{3.5pt}
    \begin{tabular}{l *{8}{r}}
    \toprule
    & \multicolumn{2}{c}{$|\text{Train}| = 200$} & \multicolumn{2}{c}{$|\text{Train}| = 500$} & \multicolumn{2}{c}{$|\text{Train}| = 1000$} & \multicolumn{2}{c}{$|\text{Train}| = 5000$} \\
    & \multicolumn{1}{c}{$\tau{=}20$} & \multicolumn{1}{c}{$\tau{=}40$} & \multicolumn{1}{c}{$\tau{=}20$} & \multicolumn{1}{c}{$\tau{=}40$} & \multicolumn{1}{c}{$\tau{=}20$} & \multicolumn{1}{c}{$\tau{=}40$} & \multicolumn{1}{c}{$\tau{=}20$} & \multicolumn{1}{c}{$\tau{=}40$} \\
    \midrule
    GNS   & 2.40$\pm$1.32 & 6.79$\pm$3.43 & 1.89$\pm$0.87 & 5.41$\pm$2.78 & 1.09$\pm$0.70 & 3.38$\pm$2.15 & 0.65$\pm$0.43 & 2.38$\pm$1.66 \\
    DPI   & 1.71$\pm$0.87 & 5.37$\pm$2.86 & 1.48$\pm$0.78 & 4.67$\pm$2.55 & 1.24$\pm$0.72 & 3.97$\pm$2.35 & 0.52$\pm$0.36 & 2.40$\pm$1.53 \\
    EGNN  & 1.89$\pm$1.34 & 5.66$\pm$2.81 & 1.07$\pm$0.71 & 3.94$\pm$2.20 & 0.95$\pm$0.44 & 2.72$\pm$1.75 & 0.78$\pm$0.45 & 2.63$\pm$1.72 \\
    SGNN  & 0.72$\pm$0.60 & 2.44$\pm$1.74 & 0.39$\pm$0.23 & 1.47$\pm$1.26 & 0.31$\pm$0.17 & 1.09$\pm$0.93 & 0.20$\pm$0.14 & 1.01$\pm$0.97 \\
    CPM (Ours)  & \textbf{0.30}$\pm$0.35 & \textbf{1.59}$\pm$1.30 &  \textbf{0.14}$\pm$0.39 & \textbf{1.03}$\pm$1.28 &  \textbf{0.06}$\pm$0.10 & \textbf{0.65}$\pm$0.91 & \textbf{0.03}$\pm$0.05 & \textbf{0.36}$\pm$0.49 \\
    \bottomrule
    \end{tabular}
    \caption{
      \textbf{3D Simulation Evaluation.} We compare our method with state-of-the-art neural physics simulators.
      We report mean$\,\pm\,$std MSE ($\times10^{-2}$) averaged over 500 trajectories for different training set sizes and
      simulation timesteps ($\tau{=}20$ and $\tau{=}40$).
      Our method achieves the lowest MSE across all settings. With CPM, we report results obtained with $S{=}7$.
    }
    \label{tab:quantitative_3d_sim}
    \vspace{-16pt}
\end{table*}

\begin{figure}[t]
    \centering
    \scriptsize
    \def\labelwidth{0.08\textwidth}
    \def\imagewidth{0.12\textwidth}
    \newcommand{\rffig}[1]{\includegraphics[width=1.0\columnwidth, trim=250 250 150 50, clip]{#1}}

    \begin{minipage}[b]{\labelwidth}
        \centering
        \scriptsize\phantom{\textbf{\shortstack{Ground\\Truth}}}
    \end{minipage}%
    \begin{subfigure}[b]{\imagewidth}
        \centering\scriptsize
        $\tau{=}0$
    \end{subfigure}
    \begin{subfigure}[b]{\imagewidth}
        \centering\scriptsize
        $\tau{=}20$
    \end{subfigure}
    \begin{subfigure}[b]{\imagewidth}
        \centering\scriptsize
        $\tau{=}30$
    \end{subfigure}
    \begin{subfigure}[b]{\imagewidth}
        \centering\scriptsize
        $\tau{=}40$
    \end{subfigure}
    \\[0.5ex]

    \begin{minipage}[b]{\labelwidth}
        \centering
        \scriptsize\textbf{\shortstack{Ground\\Truth}}
        \vspace{1.2em}
    \end{minipage}%
    \begin{subfigure}[b]{\imagewidth}
        \centering
        \rffig{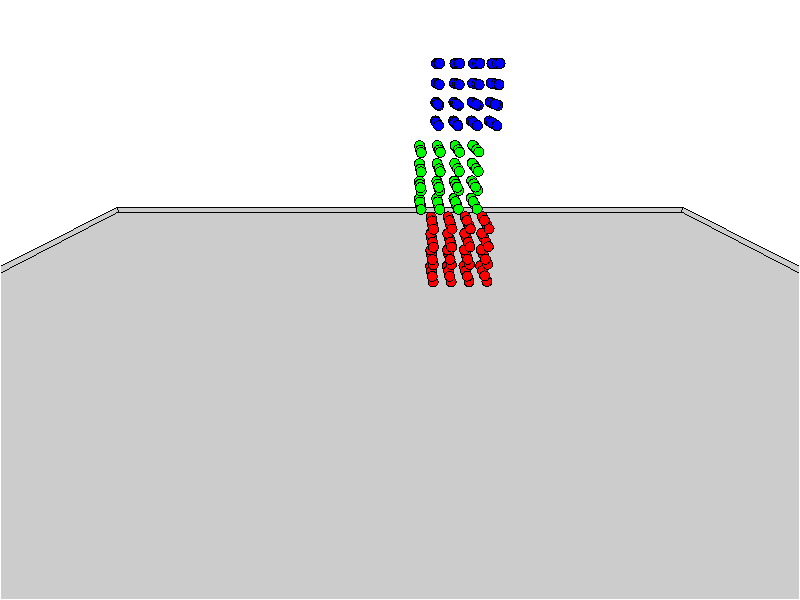}
    \end{subfigure}
    \begin{subfigure}[b]{\imagewidth}
        \centering
        \rffig{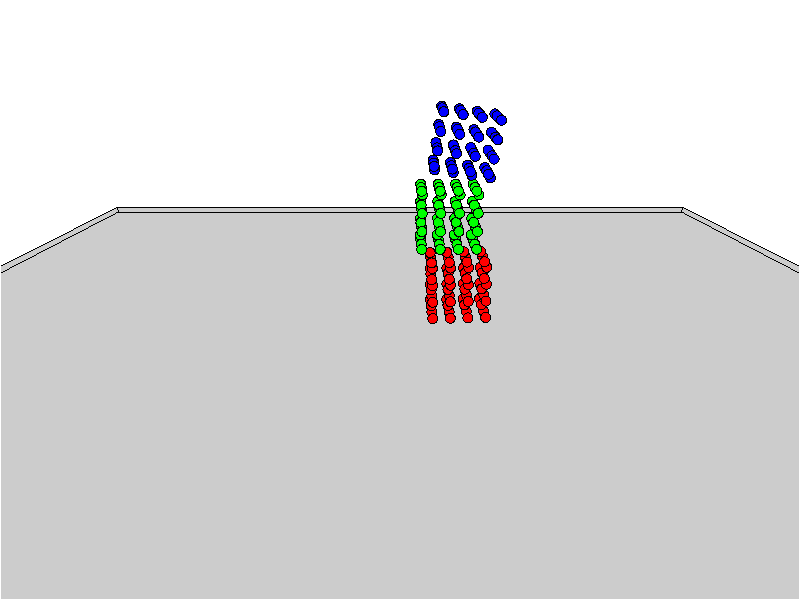}
    \end{subfigure}
    \begin{subfigure}[b]{\imagewidth}
        \centering
        \rffig{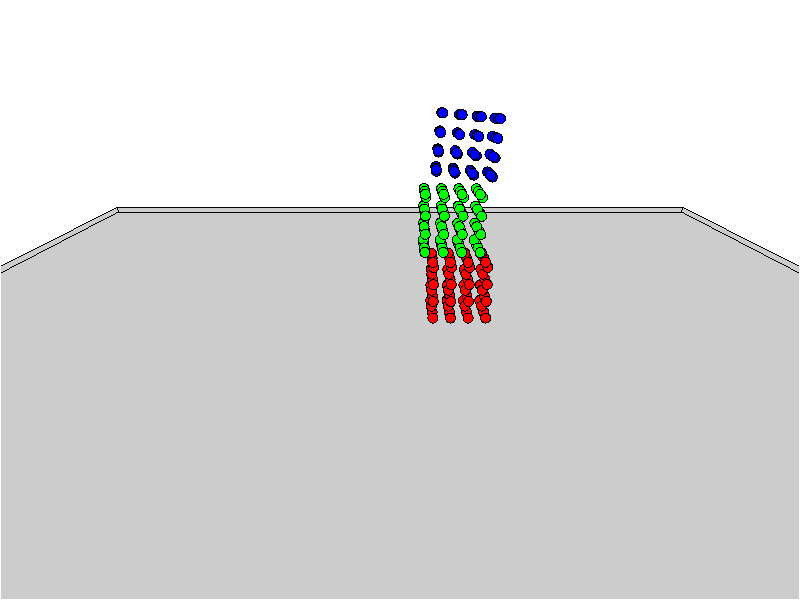}
    \end{subfigure}
    \begin{subfigure}[b]{\imagewidth}
        \centering
        \rffig{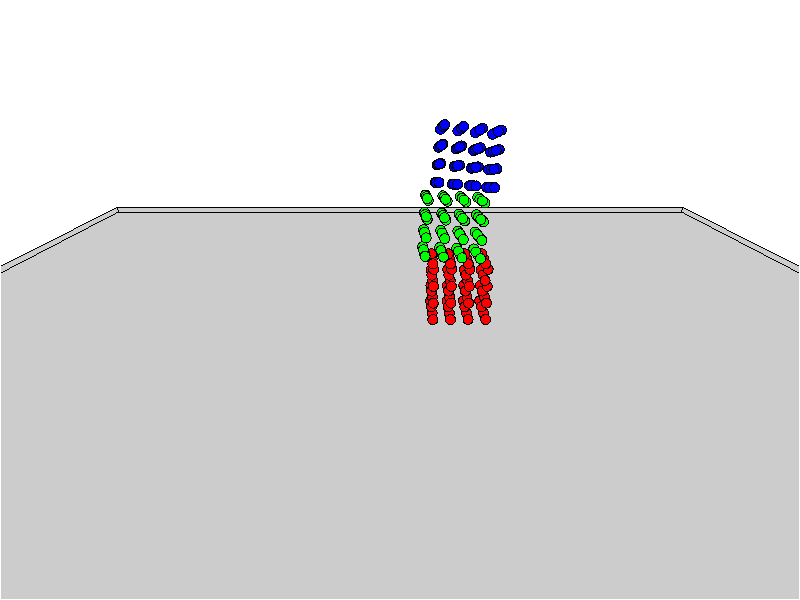}
    \end{subfigure}
    \\[0.5ex]

    \begin{minipage}[b]{\labelwidth}
        \centering
        \scriptsize\textbf{SGNN}
        \vspace{1.5em}
    \end{minipage}%
    \begin{subfigure}[b]{\imagewidth}
        \centering
        \rffig{figs/3d/gt_26_0.png} 
    \end{subfigure}
    \begin{subfigure}[b]{\imagewidth}
        \centering
        \rffig{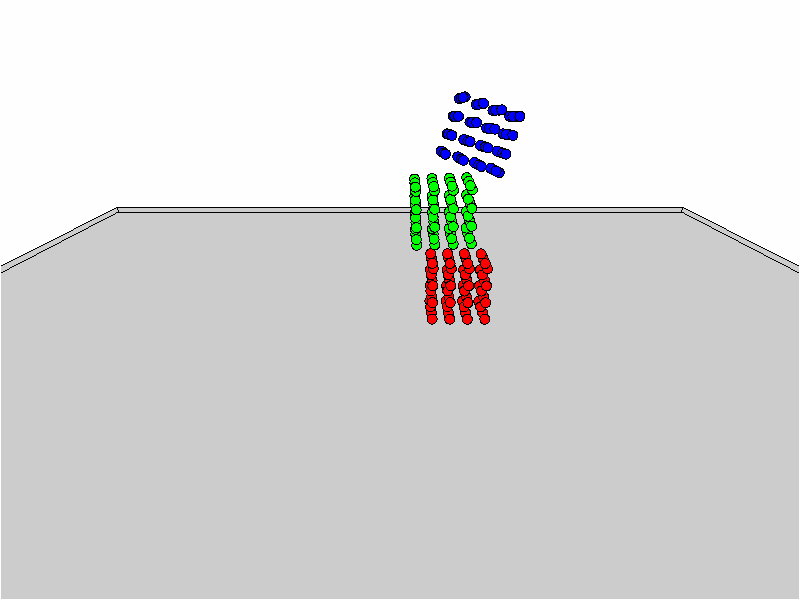}
    \end{subfigure}
    \begin{subfigure}[b]{\imagewidth}
        \centering
        \rffig{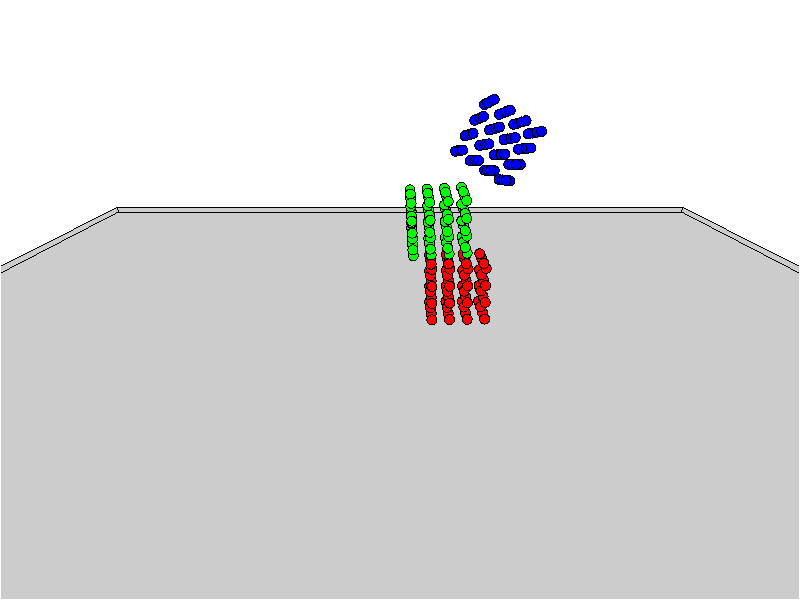}
    \end{subfigure}
    \begin{subfigure}[b]{\imagewidth}
        \centering
        \rffig{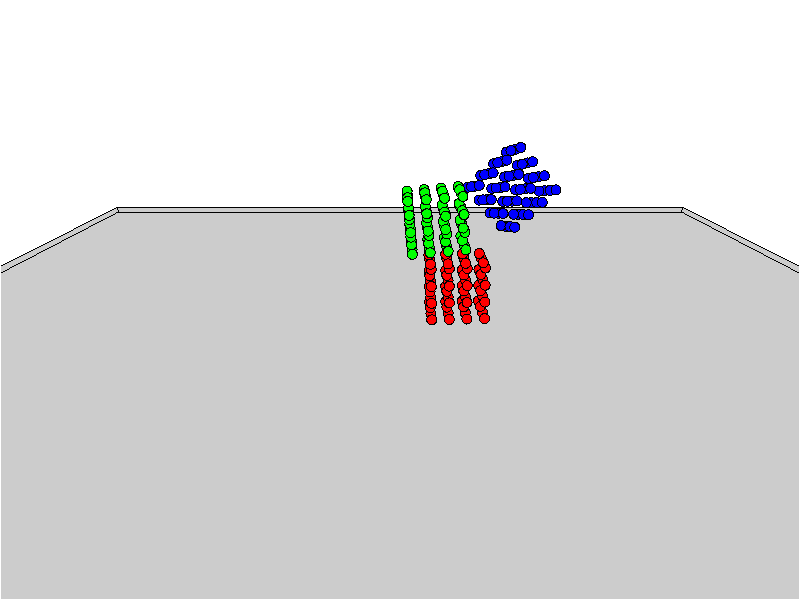}
    \end{subfigure}
    \\[0.5ex]

    \begin{minipage}[b]{\labelwidth}
        \centering
        \scriptsize\textbf{\shortstack{CPM\\(Ours)}}
        \vspace{1.2em}
    \end{minipage}%
    \begin{subfigure}[b]{\imagewidth}
        \centering
        \rffig{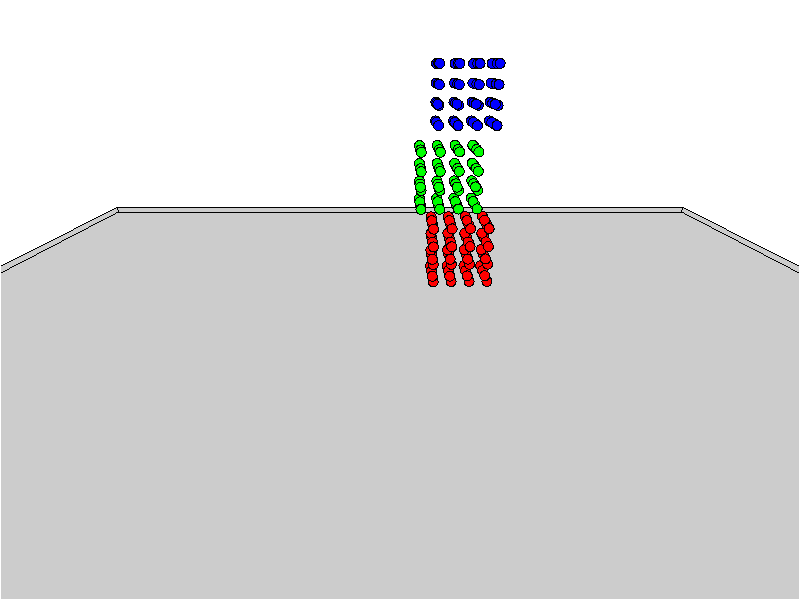}
    \end{subfigure}
    \begin{subfigure}[b]{\imagewidth}
        \centering
        \rffig{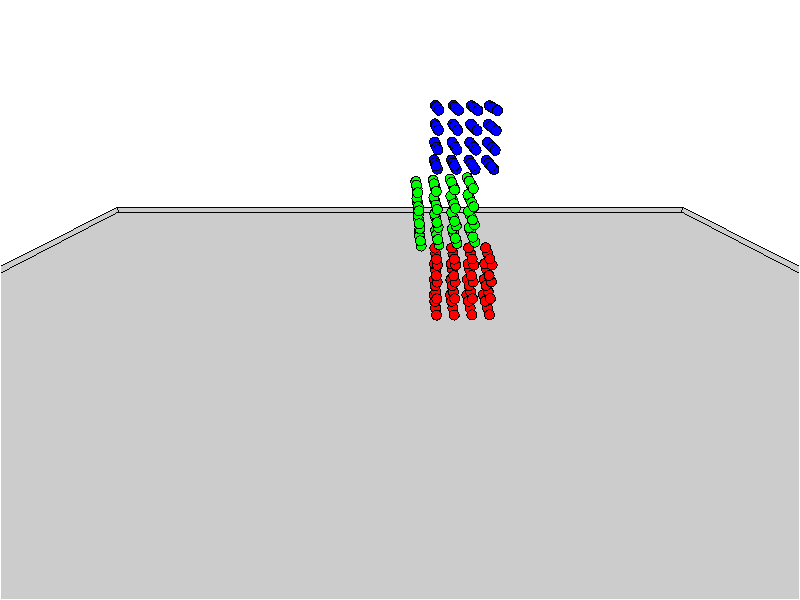}
    \end{subfigure}
    \begin{subfigure}[b]{\imagewidth}
        \centering
        \rffig{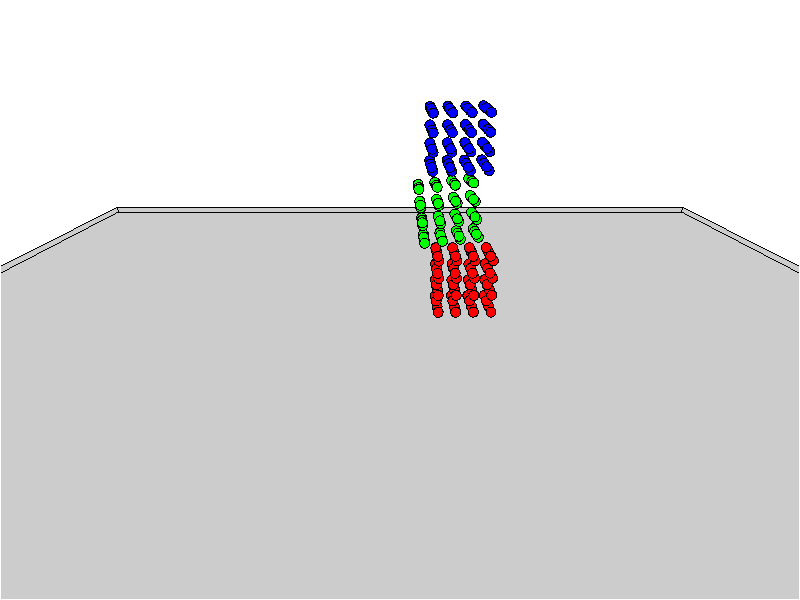}
    \end{subfigure}
    \begin{subfigure}[b]{\imagewidth}
        \centering
        \rffig{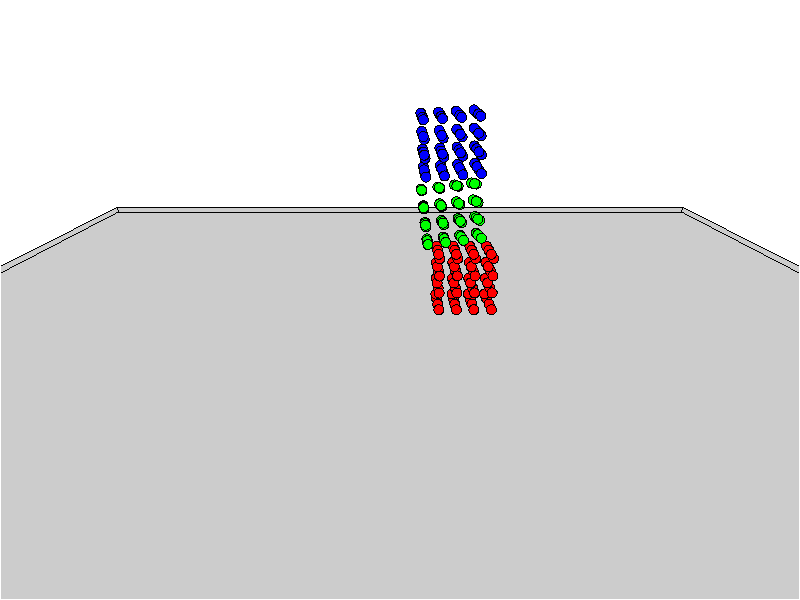}
    \end{subfigure}

    \caption{
        \textbf{Qualitative Results of 3D Simulation.}
        We show a comparison of the rollout simulation of our method and SGNN
        with 200 training samples and at timesteps $\tau{=}0$, $\tau{=}20$, $\tau{=}30$, and $\tau{=}40$.
        CPM maintains a coherent and physically consistent simulation, suggesting a more faithful modeling of physical interactions.
    }
    \label{fig:qualitative_comparison_3d_sim}
    \vspace{-12pt}
\end{figure}

\paragraph{Quantitative Results.} In Table \ref{tab:quantitative_3d_sim} we report MSE averaged over 500 rollouts between the ground-truth
 and predicted velocities across different training set sizes and
 simulation timesteps.
CPM consistently outperforms state-of-the-art GNN-based baselines in all settings.
In the low-data regime (200 training samples), CPM achieves an MSE
of 0.30 compared to 0.72 for SGNN at $\tau{=}20$, and 1.59 compared
to 2.44 at $\tau{=}40$. In the largest training set (5{,}000 samples), the gap widens further,
with CPM reaching 0.03 compared to 0.20 for SGNN at $\tau{=}20$,
and 0.36 compared to 1.01 at $\tau{=}40$. This highlights how the decomposition of forces into separate potentials of our CPM framework enables more data-efficient learning of physical dynamics.

\paragraph{Qualitative Results.} In Figure \ref{fig:qualitative_comparison_3d_sim}
 we show trajectory predictions in the low-data regime (200 training trajectories).
 In this data regime, SGNN fails to predict meaningful dynamics, producing an unrealistic trajectory.
CPM, despite being trained on the same limited data, is able to maintain a coherent simulation.

\begin{figure}[t]
    \centering
    \scriptsize
    \begin{subfigure}[b]{0.32\textwidth}
      \centering
      \begin{tikzpicture}[baseline]
  \begin{axis}[
    scale only axis,
    width=3.0cm,
    height=2.0cm,
    xlabel={Gradient Descent Steps ($S$)},
    ylabel={MSE ($\tau{=}20$)},
    xmin=0.4, xmax=9.6,
    ymin=0.0195, ymax=0.1305,
    xtick={1,3,5,7,9},
    ytick={0.03, 0.06, 0.09, 0.12},
    scaled y ticks=false,
    yticklabel style={
      /pgf/number format/fixed,
      /pgf/number format/fixed zerofill,
      /pgf/number format/precision=2,
    },
    grid=major,
    grid style={dashed, gray!30, line width=0.35pt},
    axis x line*=bottom,
    axis y line*=left,
    axis line style={draw=black!80, line width=0.5pt},
    tick align=outside,
    tick style={draw=black!70, line width=0.4pt},
    major tick length=2pt,
    label style={font=\scriptsize},
    xlabel style={yshift=2pt},
    ylabel style={yshift=-2pt},
    tick label style={font=\scriptsize},
  ]
    \addplot[
      color={rgb,255:red,196;green,58;blue,49},
      line width=0.9pt,
      mark=square*,
      mark size=0.8pt,
      mark options={fill={rgb,255:red,196;green,58;blue,49}, draw={rgb,255:red,196;green,58;blue,49}, line width=0.2pt},
    ] coordinates {
      (1, 0.1154)
      (3, 0.0587)
      (5, 0.0475)
      (7, 0.0288)
      (9, 0.0355)
    };
  \end{axis}
\end{tikzpicture}%
    \end{subfigure}\hfill
    \begin{subfigure}[b]{0.32\textwidth}
      \centering
      \begin{tikzpicture}[baseline]
  \begin{axis}[
    scale only axis,
    width=3.0cm,
    height=2.0cm,
    xlabel={Gradient Descent Steps ($S$)},
    ylabel={MSE ($\tau{=}40$)},
    xmin=0.4, xmax=9.6,
    ymin=0.195, ymax=1.305,
    xtick={1,3,5,7,9},
    ytick={0.3, 0.6, 0.9, 1.2},
    scaled y ticks=false,
    yticklabel style={
      /pgf/number format/fixed,
      /pgf/number format/fixed zerofill,
      /pgf/number format/precision=1,
    },
    grid=major,
    grid style={dashed, gray!30, line width=0.35pt},
    axis x line*=bottom,
    axis y line*=left,
    axis line style={draw=black!80, line width=0.5pt},
    tick align=outside,
    tick style={draw=black!70, line width=0.4pt},
    major tick length=2pt,
    label style={font=\scriptsize},
    xlabel style={yshift=2pt},
    ylabel style={yshift=-2pt},
    tick label style={font=\scriptsize},
  ]
    \addplot[
      color={rgb,255:red,196;green,58;blue,49},
      line width=0.9pt,
      mark=square*,
      mark size=0.8pt,
      mark options={fill={rgb,255:red,196;green,58;blue,49}, draw={rgb,255:red,196;green,58;blue,49}, line width=0.2pt},
    ] coordinates {
      (1, 1.1087)
      (3, 0.5300)
      (5, 0.4228)
      (7, 0.3467)
      (9, 0.3593)
    };
  \end{axis}
\end{tikzpicture}%
    \end{subfigure}\hfill
    \begin{subfigure}[b]{0.32\textwidth}
      \centering
      \begin{tikzpicture}[baseline]
  \begin{axis}[
    scale only axis,
    width=3.0cm,
    height=2.0cm,
    xlabel={Gradient Descent Steps ($S$)},
    ylabel={Average Energy},
    xmin=0.4, xmax=9.6,
    ymin=73.5916, ymax=73.6064,
    xtick={1,3,5,7,9},
    ytick={73.593, 73.597, 73.601, 73.605},
    scaled y ticks=false,
    yticklabel style={
      /pgf/number format/fixed,
      /pgf/number format/fixed zerofill,
      /pgf/number format/precision=3,
    },
    grid=major,
    grid style={dashed, gray!30, line width=0.35pt},
    axis x line*=bottom,
    axis y line*=left,
    axis line style={draw=black!80, line width=0.5pt},
    tick align=outside,
    tick style={draw=black!70, line width=0.4pt},
    major tick length=2pt,
    label style={font=\scriptsize},
    xlabel style={yshift=2pt},
    ylabel style={yshift=-1pt},
    tick label style={font=\scriptsize},
  ]
    \addplot[
      color={rgb,255:red,55;green,105;blue,155},
      line width=0.9pt,
      mark=square*,
      mark size=0.8pt,
      mark options={fill={rgb,255:red,55;green,105;blue,155}, draw={rgb,255:red,55;green,105;blue,155}, line width=0.2pt},
    ] coordinates {
      (1, 73.6041)
      (3, 73.5963)
      (5, 73.5948)
      (7, 73.5940)
      (9, 73.5934)
    };
  \end{axis}
\end{tikzpicture}%
    \end{subfigure}
    \caption{
      \textbf{Gradient Descent Steps Ablation.} Ablation study of the number of gradient descent steps performed per timestep.
      We report MSE ($\times10^{-2}$) averaged over 500 trajectories at different simulation timesteps. Additionally, we report the energy of the sampled solutions, averaged over simulation timesteps.
      Performance improves with increasing number of gradient descent steps.
    }
    \label{fig:ablation_3d_sim}
    \vspace{-12pt}
\end{figure}
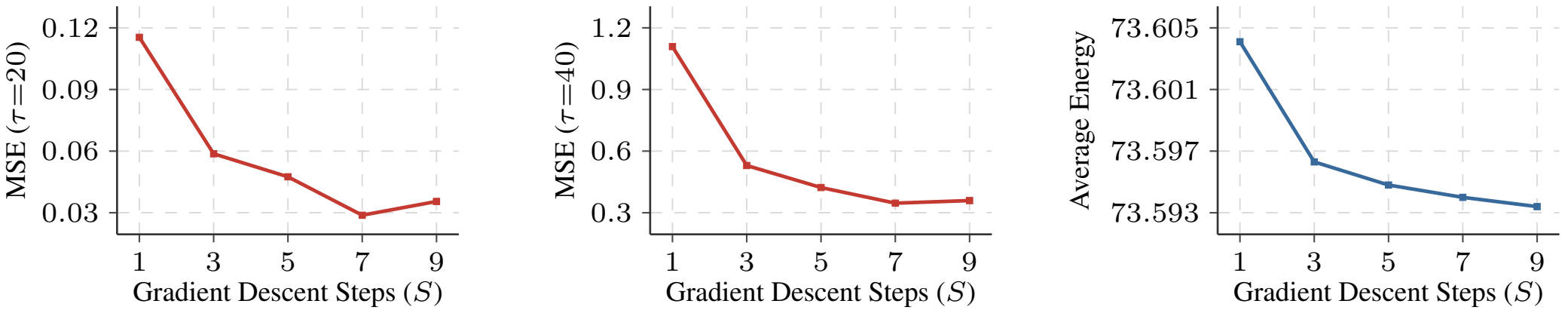

\paragraph{Ablation Studies.} In Figure \ref{fig:ablation_3d_sim}
we ablate the number of gradient descent steps performed per timestep during sampling at $\tau{=}20$ and $\tau{=}40$ in the largest training dataset case (5{,}000 training samples).
We observe that prediction quality improves as the number of steps increases,
reducing the MSE at $\tau{=}20$ from $0.11$ with $S{=}1$ to $0.03$ with $S{=}7$.
We observe that more gradient descent steps correlate with lower MSE, indicating that the iterative refinement helps improve the accuracy of the simulation.

\subsection{Particle Simulation}

\paragraph{Data.} We use the BoxBath setting from \cite{li2018learning},
where a block of fluid interacts with a rigid cube.
The rigid cube position is randomly initialized in the scene.
We generated 1{,}000 rollouts with 150 time steps using the NVIDIA FleX simulator.
The fluid is represented using 960 particles and the rigid cube is 
represented using 64 particles. 
For out-of-distribution evaluation, we generated 
30 rollouts with 1{,}500 and 2{,}160 fluid particles. We keep
the rigid-cube particle count at 64 for all rollouts.

\paragraph{Baselines.} We compare our method with well-established
physics simulators from the literature that
 have demonstrated state-of-the-art performance in the BoxBath setting, including
Graph Network-based Simulators (GNS) \cite{sanchez2020learning}
and Dynamic Particle Interaction Networks (DPI) \cite{li2018learning}.

\begin{figure*}
    \centering
    \def\labelwidth{0.06\textwidth}
    \def\imagewidth{0.09\textwidth}
  
    \begin{tabular}{@{}p{\labelwidth}@{}}
      \centering\scriptsize 
      \end{tabular}
      \begin{subfigure}[b]{0.28\textwidth}
          \centering
          \scriptsize\textbf{In-distribution (960 particles)}
      \end{subfigure}
      \hspace{1em}
      \begin{subfigure}[b]{0.28\textwidth}
          \centering
          \scriptsize\textbf{Out-of-distribution (1500 particles)}
      \end{subfigure}
      \hspace{1em}
      \begin{subfigure}[b]{0.28\textwidth}
          \centering
          \scriptsize\textbf{Out-of-distribution (2160 particles)}
      \end{subfigure}
  
    \begin{tabular}{@{}p{\labelwidth}@{}}
        \centering\scriptsize\textbf{Ground\\Truth} \vspace{3em}
    \end{tabular}
    \begin{subfigure}[b]{\imagewidth}
        \centering
        \tiny $\tau{=}20$
        \includegraphics[width=1.0\columnwidth]{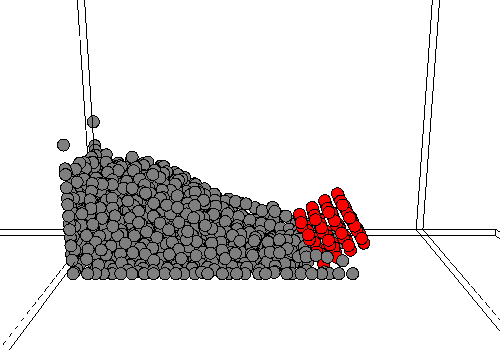}
    \end{subfigure}
    \begin{subfigure}[b]{\imagewidth}
        \centering
        \tiny $\tau{=}100$
        \includegraphics[width=1.0\columnwidth]{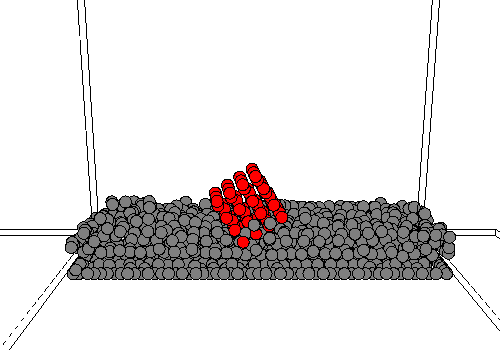}
    \end{subfigure}
    \begin{subfigure}[b]{\imagewidth}
        \centering
        \tiny $\tau{=}150$
        \includegraphics[width=1.0\columnwidth]{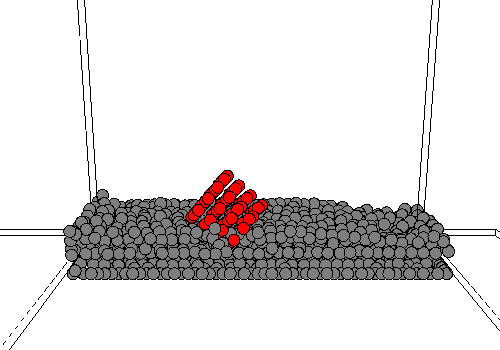}
    \end{subfigure}
    \hspace{1em}
    \begin{subfigure}[b]{\imagewidth}
        \centering
        \tiny $\tau{=}20$
        \includegraphics[width=1.0\columnwidth]{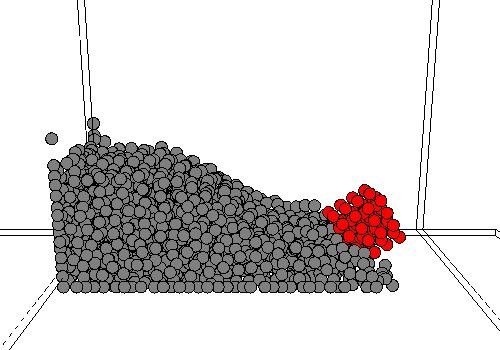}
    \end{subfigure}
    \begin{subfigure}[b]{\imagewidth}
        \centering
        \tiny $\tau{=}100$
        \includegraphics[width=1.0\columnwidth]{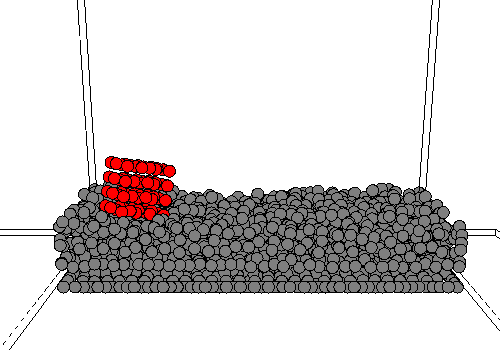}
    \end{subfigure}
    \begin{subfigure}[b]{\imagewidth}
        \centering
        \tiny $\tau{=}150$
        \includegraphics[width=1.0\columnwidth]{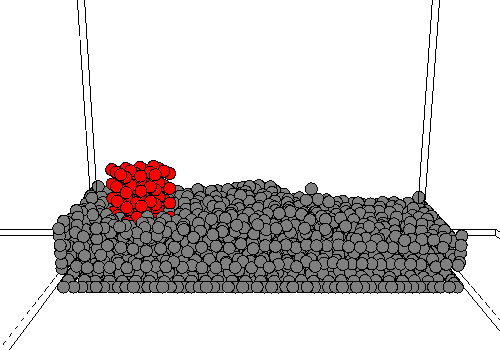}
    \end{subfigure}
    \hspace{1em}
    \begin{subfigure}[b]{\imagewidth}
        \centering
        \tiny $\tau{=}20$
        \includegraphics[width=1.0\columnwidth]{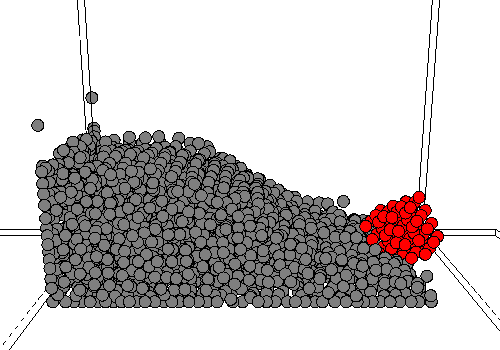}
    \end{subfigure}
    \begin{subfigure}[b]{\imagewidth}
        \centering
        \tiny $\tau{=}100$
        \includegraphics[width=1.0\columnwidth]{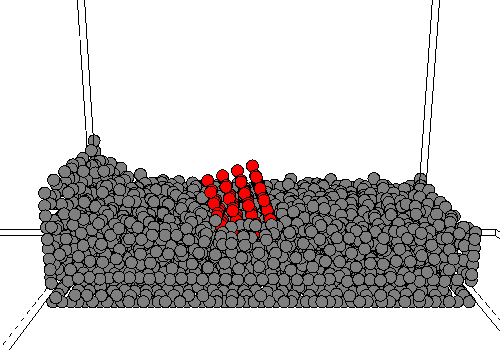}
    \end{subfigure}
    \begin{subfigure}[b]{\imagewidth}
        \centering
        \tiny $\tau{=}150$
        \includegraphics[width=1.0\columnwidth]{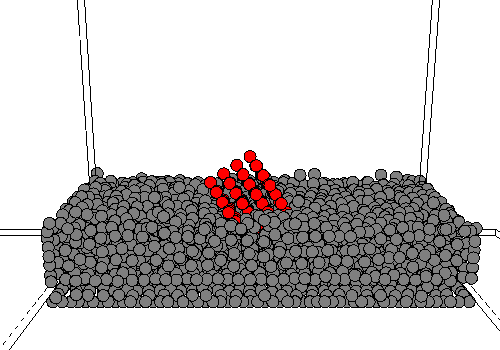}
    \end{subfigure}
    \vspace{-10pt}
    
    \begin{tabular}{@{}p{\labelwidth}@{}}
        \centering\scriptsize\textbf{DPI} \vspace{4em}
    \end{tabular}
    \begin{subfigure}[b]{\imagewidth}
        \centering
        \includegraphics[width=1.0\columnwidth]{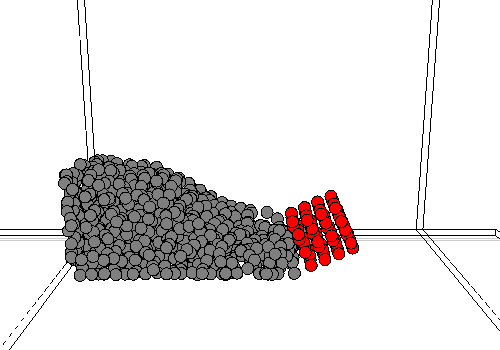}
    \end{subfigure}
    \begin{subfigure}[b]{\imagewidth}
        \centering
        \includegraphics[width=1.0\columnwidth]{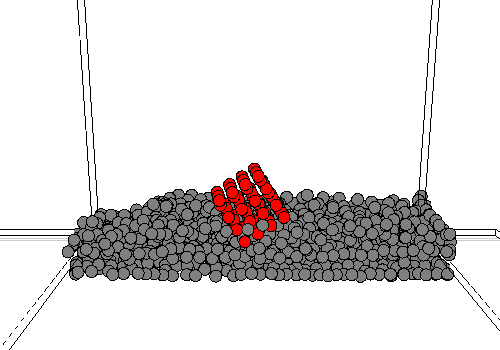}
    \end{subfigure}
    \begin{subfigure}[b]{\imagewidth}
        \centering
        \includegraphics[width=1.0\columnwidth]{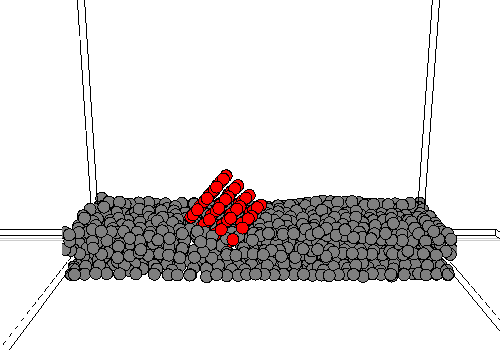}
    \end{subfigure}
    \hspace{1em}
    \begin{subfigure}[b]{\imagewidth}
        \centering
        \includegraphics[width=1.0\columnwidth]{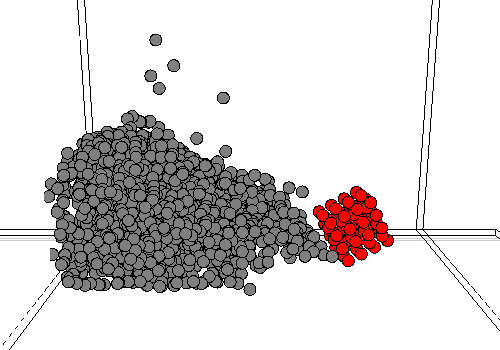}
    \end{subfigure}
    \begin{subfigure}[b]{\imagewidth}
        \centering
        \includegraphics[width=1.0\columnwidth]{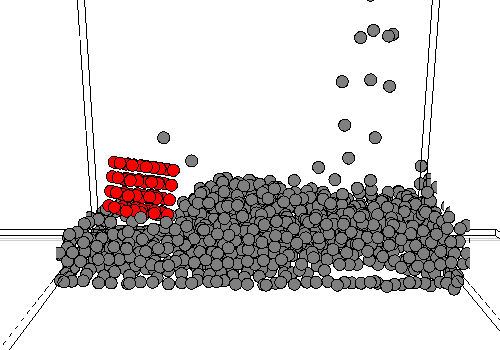}
    \end{subfigure}
    \begin{subfigure}[b]{\imagewidth}
        \centering
        \includegraphics[width=1.0\columnwidth]{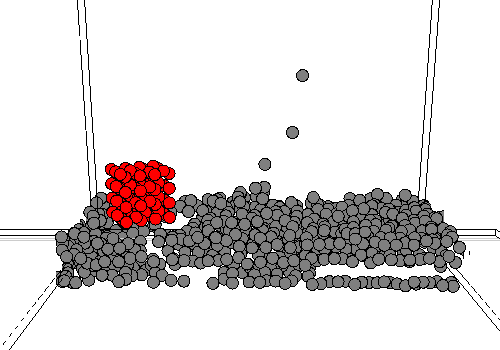}
    \end{subfigure}
    \hspace{1em}
    \begin{subfigure}[b]{\imagewidth}
        \centering
        \includegraphics[width=1.0\columnwidth]{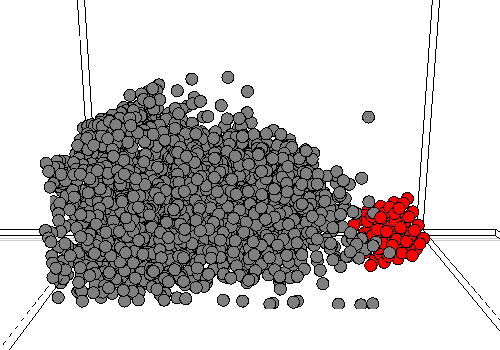}
    \end{subfigure}
    \begin{subfigure}[b]{\imagewidth}
        \centering
        \includegraphics[width=1.0\columnwidth]{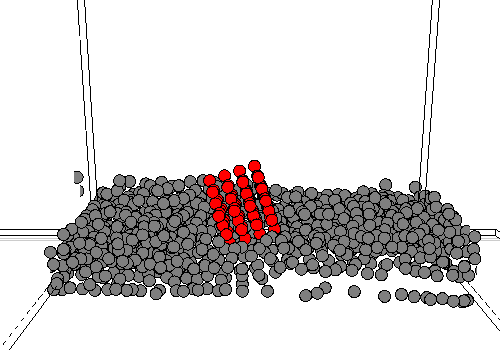}
    \end{subfigure}
    \begin{subfigure}[b]{\imagewidth}
        \centering
        \includegraphics[width=1.0\columnwidth]{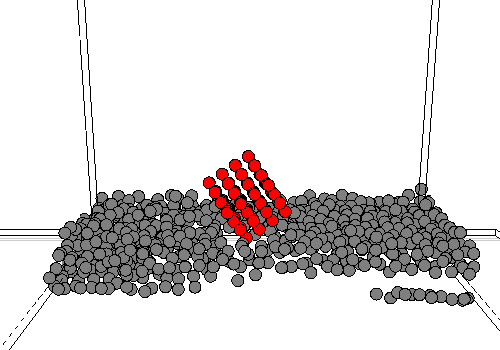}
    \end{subfigure} 
    \vspace{-10pt}
    
      \begin{tabular}{@{}p{\labelwidth}@{}}
        \centering\scriptsize\textbf{GNS} \vspace{4em}
    \end{tabular}
    \begin{subfigure}[b]{\imagewidth}
        \centering
        \includegraphics[width=1.0\columnwidth]{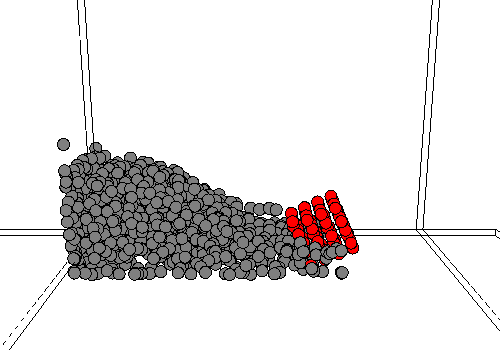}
    \end{subfigure}
    \begin{subfigure}[b]{\imagewidth}
        \centering
        \includegraphics[width=1.0\columnwidth]{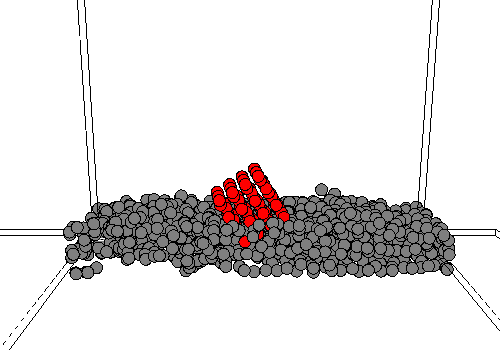}
    \end{subfigure}
    \begin{subfigure}[b]{\imagewidth}
        \centering
        \includegraphics[width=1.0\columnwidth]{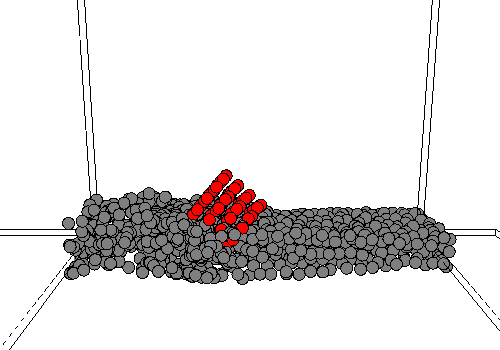}
    \end{subfigure}
    \hspace{1em}
    \begin{subfigure}[b]{\imagewidth}
        \centering
        \includegraphics[width=1.0\columnwidth]{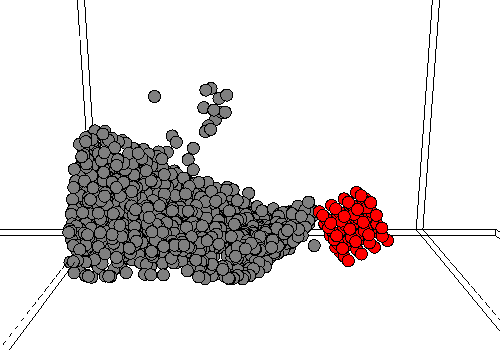}
    \end{subfigure}
    \begin{subfigure}[b]{\imagewidth}
        \centering
        \includegraphics[width=1.0\columnwidth]{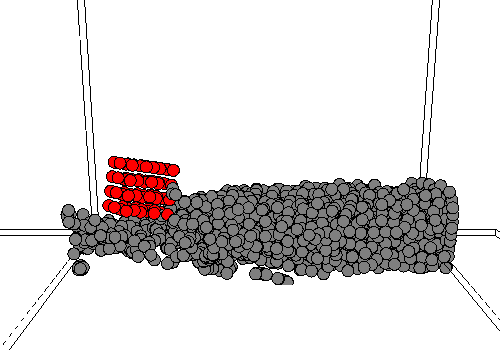}
    \end{subfigure}
    \begin{subfigure}[b]{\imagewidth}
        \centering
        \includegraphics[width=1.0\columnwidth]{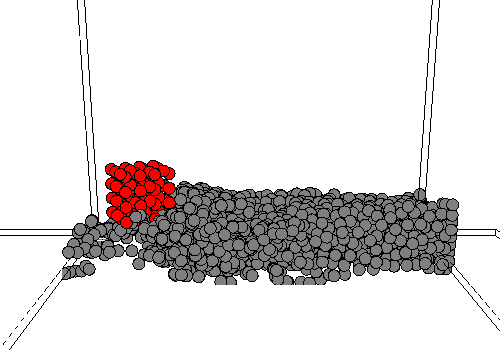}
    \end{subfigure}
    \hspace{1em}
    \begin{subfigure}[b]{\imagewidth}
        \centering
        \includegraphics[width=1.0\columnwidth]{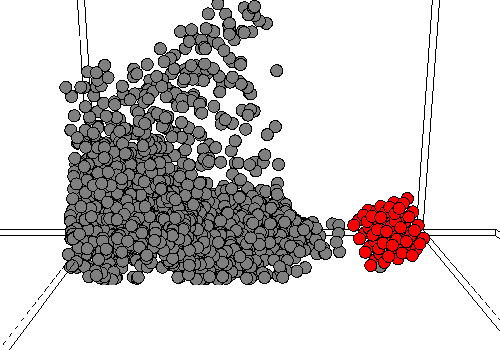}
    \end{subfigure}
    \begin{subfigure}[b]{\imagewidth}
        \centering
        \includegraphics[width=1.0\columnwidth]{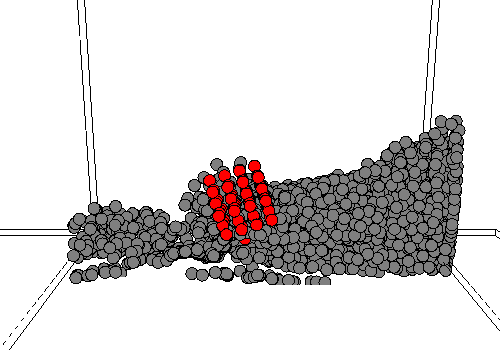}
    \end{subfigure}
    \begin{subfigure}[b]{\imagewidth}
        \centering
        \includegraphics[width=1.0\columnwidth]{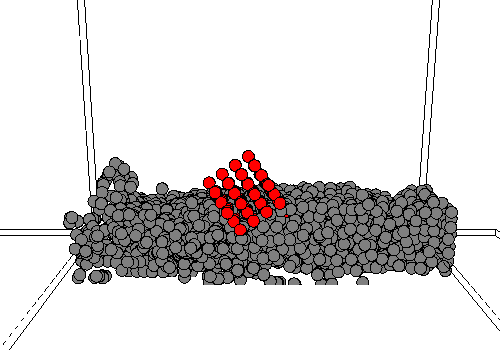}
    \end{subfigure}
    \vspace{-10pt}
    
    \begin{tabular}{@{}p{\labelwidth}@{}}
      \centering\scriptsize\textbf{CPM\\(Ours)} \vspace{3em}
    \end{tabular}
    \begin{subfigure}[b]{\imagewidth}
        \centering
        \includegraphics[width=1.0\columnwidth]{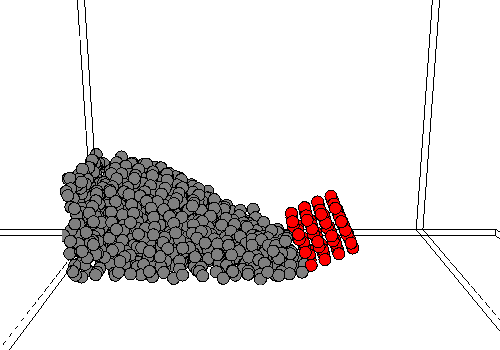}
    \end{subfigure}
    \begin{subfigure}[b]{\imagewidth}
        \centering
        \includegraphics[width=1.0\columnwidth]{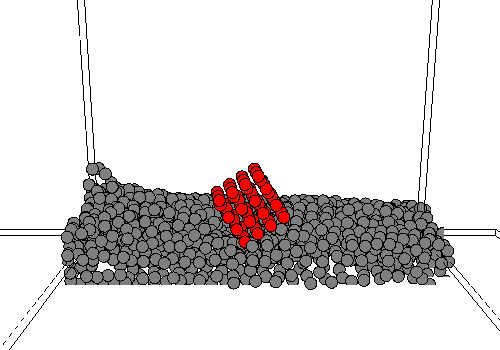}
    \end{subfigure}
    \begin{subfigure}[b]{\imagewidth}
        \centering
        \includegraphics[width=1.0\columnwidth]{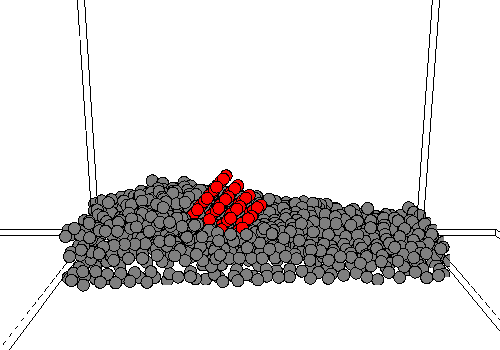}
    \end{subfigure}
    \hspace{1em}
    \begin{subfigure}[b]{\imagewidth}
        \centering
        \includegraphics[width=1.0\columnwidth]{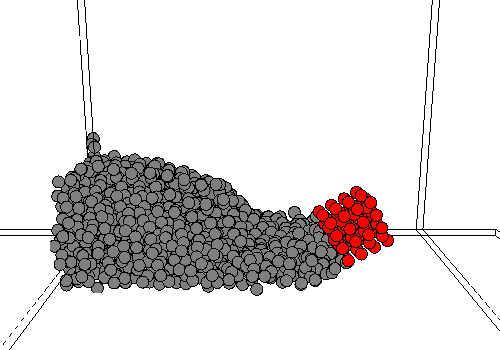}
    \end{subfigure}
    \begin{subfigure}[b]{\imagewidth}
        \centering
        \includegraphics[width=1.0\columnwidth]{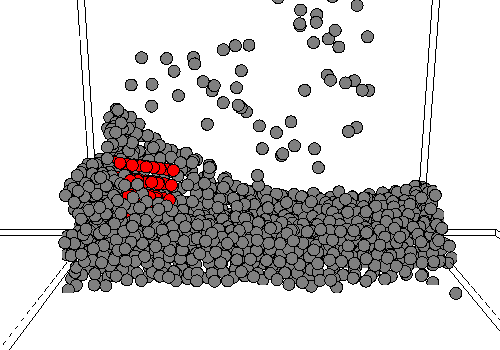}
    \end{subfigure}
    \begin{subfigure}[b]{\imagewidth}
        \centering
        \includegraphics[width=1.0\columnwidth]{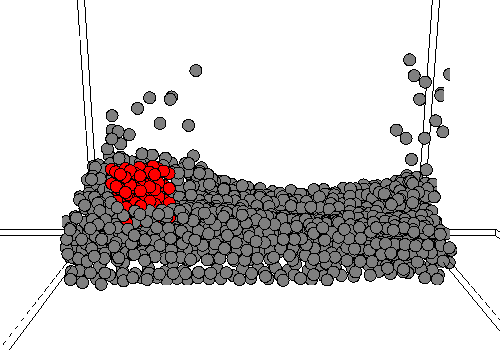}
    \end{subfigure}
    \hspace{1em}
    \begin{subfigure}[b]{\imagewidth}
        \centering
        \includegraphics[width=1.0\columnwidth]{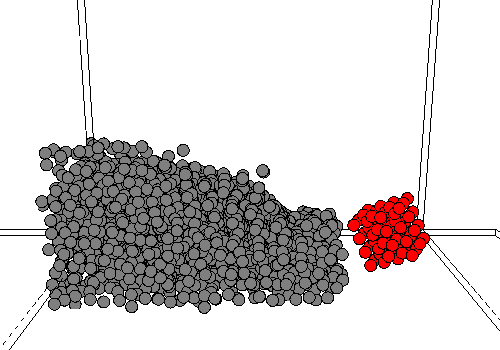}
    \end{subfigure}
    \begin{subfigure}[b]{\imagewidth}
        \centering
        \includegraphics[width=1.0\columnwidth]{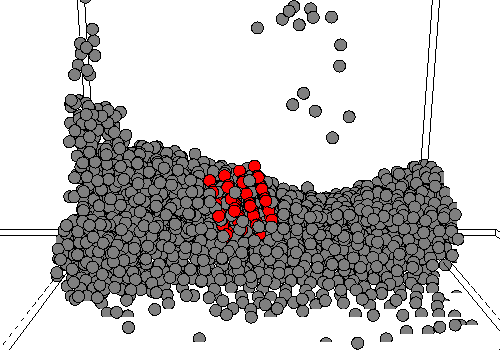}
    \end{subfigure}
    \begin{subfigure}[b]{\imagewidth}
        \centering
        \includegraphics[width=1.0\columnwidth]{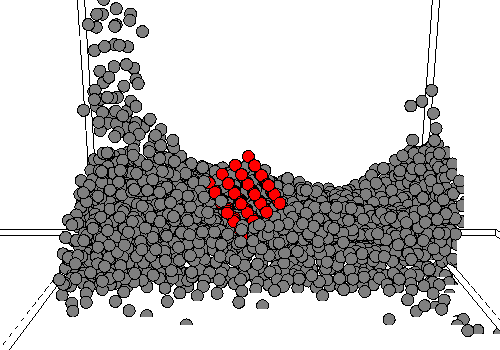}
    \end{subfigure}
    \vspace{-16pt}
    \caption{
        \textbf{Qualitative Results of Particle Simulation.} 
        We show a comparison of our method with established physics simulators in the BoxBath setting at timesteps 
        $\tau{=}20$, $\tau{=}100$, and $\tau{=}150$, across in-distribution (960 particles) 
        and out-of-distribution (1{,}500 and 2{,}160 particles) settings.
        CPM maintains physically consistent particle dynamics across settings, 
        generalizing zero-shot to particle counts beyond those seen during training.
        }
    \label{fig:qualitative_comparison_particle_sim}
    \vspace{-4pt}
  \end{figure*}

\begin{table*}
    \scriptsize
    \centering
    \begin{tabular}{l@{\hspace{0.5em}}ccc}
    \toprule
    & \multicolumn{1}{c}{\textbf{Similar Distribution}} 
    & \multicolumn{2}{c}{\textbf{Larger Distribution}} \\
    \cmidrule[0.2pt](lr){2-2} \cmidrule[0.2pt](lr){3-4}
    \textbf{Model}
    & 960 Particles
    & 1500 Particles
    & 2160 Particles \\
    \midrule
    DPI & 0.0147 $\pm$ 0.0128 & \textemdash$^\dagger$ & \textemdash$^\dagger$ \\
    GNS         & 0.0163 $\pm$ 0.0089 & 0.0139 $\pm$ 0.0090 & 0.0247 $\pm$ 0.0151 \\
    CPM (Ours)  & \textbf{0.0117 $\pm$ 0.0109} 
                & \textbf{0.0100 $\pm$ 0.0088} 
                & \textbf{0.0103 $\pm$ 0.0078} \\
    \bottomrule
    \end{tabular}
    \caption{
    \textbf{Particle Simulation Evaluation.} 
    We compare our method with established physics simulators in the
        BoxBath setting. We report mean$\,\pm\,$std position MSE averaged over 
        150 simulation timesteps for different numbers of fluid particles, 
        including the in-distribution case (960 particles) and
        out-of-distribution cases (1,500 and 2,160 particles). 
        Our method achieves the lowest MSE across all settings, demonstrating
        strong generalization to larger particle counts. 
        For CPM, we report results obtained by sampling with $S{=}5$ steps.
        $^\dagger$DPI simulations diverge in the out-of-distribution cases, producing unbounded MSE values.
    }
    \label{tab:quantitative_comparison_particle_sim}
    \vspace{-8pt}
\end{table*}

\paragraph{Quantitative Results.} In Table 
\ref{tab:quantitative_comparison_particle_sim} we report the position 
MSE between ground-truth and predicted particle positions in the BoxBath 
setting for different numbers of fluid particles, including the 
in-distribution case (960 particles) and out-of-distribution cases 
(1{,}500 and 2{,}160 particles).
In-distribution, our method outperforms all baselines, achieving an MSE of 
0.0117 compared to 0.0147 for DPI and 0.0163 for GNS. This demonstrates that iterative energy minimization produces more 
accurate predictions than single-pass feedforward approaches.
Out-of-distribution, the advantage of CPM becomes more pronounced. DPI diverges at larger 
particle counts, with unbounded simulation errors. GNS reaches an MSE of 0.0139 at 1{,}500 particles 
and 0.0247 at 2{,}160 particles. CPM remains stable across both settings, achieving an MSE of 0.0100 and 0.0103. This demonstrates how the compositional approach enables zero-shot generalization to many more particles.

\paragraph{Qualitative Results.} In Figure \ref{fig:qualitative_comparison_particle_sim}, we provide a qualitative comparison of generated rollouts in the BoxBath setting for both 
in-distribution and out-of-distribution particle counts.
Generally, all methods produce reasonable simulations in-distribution.
Out-of-distribution, the baselines exhibit clear physical failures.
In the out-of-distribution case,
DPI quickly becomes unstable, producing noisy and diverging predictions. 
Additionally, in both DPI and GNS, particles fail to stack naturally, resulting in a
compressed mass that does not spread evenly across the floor of the scene.
CPM, by contrast, preserves the shape of the particle mass throughout 
the rollout, maintaining stable dynamics and physically consistent particle interactions
 even as the number of particles increases.

\paragraph{Ablation Studies.} In Appendix \ref{appendix:additional}  we show that in both in-distribution and out-of-distribution, increasing the number of gradient steps improves the accuracy of the solutions, highlighting the ability to refine sample solutions. In-distribution, MSE is reduced from 0.0113 to 0.0098 with $S{=}10$. Out-of-distribution, it is reduced from 0.0144 to 0.0100 MSE with $S{=}5$.

\section{Limitations and Conclusion} \label{sec:limitations}

\paragraph{Limitations.} While CPM demonstrates strong generalization across a range of physical simulation settings, several limitations remain. First, inference requires iterative gradient descent over composed landscapes. During inference, each of the composed potentials is evaluated independently. Increasing the number of interacting components introduces additional computational costs.  Future work could explore strategies to accelerate sampling, such as progressive distillation, compressing multiple iterative steps into a single pass, or through learned sparse interaction graphs that reduce the number of pairwise terms. Second, although it has been shown that CPM can be extended to model higher-order interactions, hierarchical or long-range compositions for still more complex systems remain open. Finally, CPM has not yet been extended to control tasks, where the composed energy landscape could accommodate additional objectives as energy terms.

\paragraph{Conclusion.} In this work, we introduce CPM, a framework that models physics simulation as a minimization of a composed energy landscape. 
By expressing physical interactions as additive potentials, 
CPM generalizes zero-shot to systems larger than seen during training. 
To improve sampling from composed functions, we propose augmenting MCMC sampling with gradient descent steps. 
Our approach outperforms foundational and state-of-the-art GNN-based physics simulators in 2D 
(including elastic, higher-order, and anisotropic interactions), 3D, and particle simulation.

\section*{Acknowledgments}
This work has been made possible in part by a gift from the Chan Zuckerberg Initiative Foundation to establish the Kempner Institute for the Study of Natural and Artificial Intelligence at Harvard University.

\bibliographystyle{plain}
\bibliography{neurips_2026}


\newpage
\appendix

\section*{Appendix Overview}

The Appendix is organized as follows: Section~\ref{appendix:experimental}
describes the experimental settings, including hyperparameters and training details
for the elastic 2D, higher-order, anisotropic, 3D, and particle settings;
Section~\ref{appendix:additional} presents additional quantitative results and ablations,
including elastic 2D simulation (Section~\ref{appendix:2d_results}),
higher-order potentials (Section~\ref{appendix:higher_order_results}),
anisotropic interactions (Section~\ref{appendix:anisotropic_results}),
and particle simulation (Section~\ref{appendix:particle_results}).

\section{Experimental Settings} \label{appendix:experimental}

\subsection{2D Simulation} \label{appendix:2d_settings}

\paragraph{Dataset Setup.} For all baselines, out of the 30{,}000 generated trajectories, we randomly select 3{,}000 for validation and use the remainder for training. For simulation, we use Euler steps and resolve elastic wall and inter-ball collisions using impulse-based collision response with positional correction to prevent overlap.

\paragraph{Compositional Approach.} We compose a self-potential model, which models the 
ball's own motion independently of its neighbors, and a pairwise potential, which models the interaction with each neighboring ball. 
The total potential acting on each ball is the composition of the self-potential with one instance of the shared pairwise potential per neighbor.

\begin{wraptable}{r}{0.48\columnwidth}
    \centering
    \scriptsize
    \begin{tabular}{lcc}
    \toprule
    \textbf{Num.\ Balls}
    & \textbf{GNS}
    & \textbf{CPM} \\
    \midrule
    4  & 0.0143 & 0.7309 \\
    6  & 0.0147 & 0.7770 \\
    8  & 0.0138 & 0.7687 \\
    10 & 0.0144 & 0.7867 \\
    12 & 0.0136 & 0.7752 \\
    14 & 0.0137 & 0.7864 \\
    \bottomrule
    \end{tabular}
    \caption{
      \textbf{2D Simulation Inference Time.} Average inference wall-clock time in seconds per simulation timestep
      across different numbers of balls.
    }
    \label{tab:2d_wall_clock_time}
\end{wraptable}
\paragraph{Experimental Setup.} For both self-potential and pairwise potential models, we train a 6-layer MLP with skip connections and each layer having layer normalization, 3 linear layers of dimensions 128, 256, 128, followed by a ReLU activation. The self-potential takes as input the 
absolute position and velocity of the current particle. The pairwise 
potential takes as input the absolute positions and velocities of 
each interacting pair. We train for 200 epochs with the AdamW optimizer, learning rate of $10^{-4}$, and batch size 2048.  For scheduled noise, we used a linear schedule with
$T{=}30$ timesteps. Training requires approximately 12 hours on a single NVIDIA A10 GPU (24GB).
In Table \ref{tab:2d_wall_clock_time} we report the average inference wall-clock time in seconds for a simulation timestep 
across different numbers of balls. 
For CPM, we observe no significant difference in wall-clock time when scaling from 4 balls (0.7309s on average) to 14 balls (0.7864s on average).

\paragraph{Baselines.} For both NPE and GNS, we train for 50 epochs using the AdamW optimizer, learning rate of $10^{-4}$ and batch size 2048. For NPE, we used MLPs of 6 layers and hidden dimension 128. For GNS, we used 6 message passing steps with a hidden dimension of 128 and 2-layer MLPs.

\subsection{2D Simulation with Higher-Order Interactions}
\label{appendix:higher_order_settings}

\paragraph{Dataset Setup.} 
For all baselines, out of the 30{,}000 generated trajectories, we randomly select 3{,}000 for validation and use the remainder for training. 
For simulation, we use Euler steps and resolve elastic wall and inter-ball collisions using impulse-based collision response 
with positional correction to prevent overlap. Beyond elastic collisions, 
balls interact through smoothed particle hydrodynamics forces: 
local density is computed with a cubic spline kernel (smoothing length $h{=}2r$, where $r$ is the ball radius), 
pressure follows the nonlinear equation of state 
$P = k(\rho^{\gamma} - \rho_0^{\gamma})$ with $k{=}5$, $\gamma{=}4$, $\rho_0{=}1$, 
and each ball is accelerated by the resulting pressure gradient together with a viscosity term ($\mu{=}0.3$). 
Because density aggregates over all neighbors within $2h$, these forces are non-additive and cannot be decomposed into independent pairwise interactions.

\paragraph{Compositional Approach.} To model self-potential and pairwise
interactions, we follow the approach introduced in
Appendix~\ref{appendix:2d_settings}. However, pairwise potentials alone are not
sufficient to capture the higher-order interactions induced by the SPH forces.
We therefore extend the system in \eqref{eq:energy_system_pairwise} with an
additional potential defined over triplets of objects, which allows the model
to represent interactions beyond the pairwise level. Formally, let
$\mathcal{Z}_i$ denote the set of objects interacting with object $i$
(excluding $i$ itself). The total potential acting on object $i$ is obtained by
additively composing self, pairwise, and higher-order contributions:
\begin{equation} \label{eq:energy_system_higher_order}
    E_{i}(y) =
    \underbrace{\sum_{j \in \mathcal{Z}_i} E^{(1)}_\theta(y, x_i, x_j)}_{\text{Pairwise interaction}}
    + \underbrace{\sum_{\substack{j,k \in \mathcal{Z}_i \\ j < k}} E^{(2)}_\theta(y, x_i, x_j, x_k)}_{\text{Higher-order interaction}},
\end{equation}
where $E^{(2)}_\theta(y, x_i, x_j, x_k)$ is the higher-order potential acting on
object $i$ due to its joint interaction with objects $j$ and $k$.
For simplicity, we omit the self-potential term in \eqref{eq:energy_system_higher_order}.

\paragraph{Experimental Setup.} For self-potential, pairwise, and higher-order models, 
we train a 4-layer MLP with skip connections and each layer having layer normalization, 
3 linear layers of dimensions 128, 128, 128, followed by a ReLU activation. The self-potential takes as input the 
absolute position and velocity of the current particle. The pairwise and higher-order models
take as input the absolute positions and velocities of each ball. 
We train for 200 epochs with the AdamW optimizer, learning rate of $10^{-4}$, and batch size 2048.  
For scheduled noise, we used a linear schedule with
$T{=}30$ timesteps. Training requires approximately 24 hours on a single NVIDIA A10 GPU (24GB).

\paragraph{Baselines.} We use the same baselines and settings as introduced in Appendix \ref{appendix:2d_settings},
trained on the higher-order trajectories.

\subsection{2D Simulation with Anisotropic Interactions}
\label{appendix:anisotropic_settings}

    \paragraph{Dataset Setup.} 
    For all baselines, out of the 30{,}000 generated trajectories, we randomly select 3{,}000 for validation and use the remainder for training. 
    For simulation, we use Euler steps and resolve elastic wall and inter-ball collisions using 
    impulse-based collision response with positional correction to prevent overlap. 
    Balls are initialized with zero angular velocity. 
    Beyond elastic collisions, each ball carries a magnetic dipole moment 
    $\mathbf{m}_i = |m|(\cos\theta_i, \sin\theta_i)$ with $|m| = 1$, orientation $\theta_i$, and angular velocity $\omega_i$. 
    The field at ball $i$ is the sum of a uniform external field $\mathbf{B}_{\mathrm{ext}} = (0.5, 0)$ 
    and the point-dipole fields of all other balls, 
    $\mathbf{B}_i = \mathbf{B}_{\mathrm{ext}} + \sum_{j \neq i} \kappa\, \big(3(\mathbf{m}_j \cdot \hat{\mathbf{r}}_{ij})\hat{\mathbf{r}}_{ij} - \mathbf{m}_j\big)/\lVert \mathbf{r}_{ij} \rVert^3$, 
    with coupling strength $\kappa = 10^8$. 
    Each ball experiences the torque $\mathcal{T}_i = \mathbf{m}_i \times \mathbf{B}_i$, giving the angular acceleration 
    $\alpha_i = \mathcal{T}_i / I$ with moment of inertia $I = 50$, together with the translational
    dipole--dipole force $\mathbf{F}_i$ from the other dipoles, which decays as $1/r^4$. 
    The angular velocity is additionally subject to weak linear damping with coefficient $0.1$. 
    For all balls we assume the same mass $M = 1$.
    The resulting interactions are anisotropic and depend on the orientations of both balls.
    Collisions are frictionless and do not alter $\theta$ or $\omega$.

\paragraph{Compositional Approach.} As in the isotropic setting introduced in Appendix \ref{appendix:2d_settings},
we model interactions using a self-potential and a pairwise potential.
In this case, the simulation is also anisotropic, meaning that interactions also depend on orientation
and direction of the balls. To model this, we extend the system in \eqref{eq:energy_system_pairwise} 
with orientation and angular velocity terms for each interacting ball. Formally, the total potential acting on object $i$ is obtained by:
\begin{equation} \label{eq:energy_system_anisotropic}
        E_{i}(y) = \sum_{j \in \mathcal{Z}_i} E_{\theta}(y, x_i, x_j, \theta_i, \theta_j, \omega_i, \omega_j)
\end{equation}
where $\theta_i$ and $\theta_j$ are the orientations of balls $i$ and $j$, and $\omega_i$ and $\omega_j$ are the angular velocities.
For simplicity, we omit the self-potential term in \eqref{eq:energy_system_anisotropic}.

\paragraph{Experimental Setup.} For both self-potential and pairwise models, 
we train a 4-layer MLP with skip connections and each layer having layer normalization, 
3 linear layers of dimensions 128, 128, 128, followed by a ReLU activation. The self-potential takes as input the 
absolute position and velocity of the current particle. The pairwise model
takes as input the absolute positions, velocities, orientations, and angular velocities of each ball.
The system is trained to recover velocity, change in orientation, and angular velocity.
We train for 200 epochs with the AdamW optimizer, learning rate of $10^{-4}$, and batch size 2048.  
For scheduled noise, we used a linear schedule with
$T{=}30$ timesteps. Training requires approximately 16 hours on a single NVIDIA A10 GPU (24GB).

\paragraph{Baselines.} We use the same baselines and settings from Appendix \ref{appendix:2d_settings},
trained on the anisotropic trajectories. The baselines are extended to also receive the orientation and angular velocity as input.

\subsection{3D Simulation}

\paragraph{Dataset Setup.} We use the data and experimental settings from \cite{li2020visual}. 

\paragraph{Compositional Approach.} We compose two potential models: one that captures gravity interaction exclusively, and an E(3)-equivariant, object-aware potential model adapted from \cite{han2022learning} to model interactions between cubes. This 
decomposition allows cube interactions to be modeled without relaxing the equivariance 
constraints to accommodate gravitational forces.

\paragraph{Experimental Setup.} For the gravity potential, we train a 6-layer MLP with skip connections, where each layer consists of layer normalization followed by three linear 
layers of hidden dimension 128 and a ReLU activation.
For the interaction potential, we train an E(3)-equivariant, object-aware message-passing 
network with 4 message-passing steps, hidden dimension 200, and SiLU activations.
The gravity potential takes a particle's velocity as input, while the interaction potential takes both positions and velocities.
For training set sizes of 200, 500, 1{,}000, and 5{,}000, we train for 400, 400, 150, 
and 75 epochs, respectively.
We train using the AdamW optimizer, learning rate of $10^{-4}$, and batch size 16.
For scheduled noise, we used a linear schedule with
$T{=}30$ timesteps. Training takes approximately 2 days in the low-data regime and up to 4 days for the largest dataset, on a single NVIDIA A10 GPU (24GB).

\paragraph{Baselines.} For SGNN hyperparameters and all other baselines, we refer the 
reader to \cite{li2020visual}.

\subsection{Particle Simulation}

\paragraph{Dataset Setup.} We follow the setting of \cite{li2018learning} to generate 1{,}000 BoxBath training samples, and use a random 10\% split for validation.

\paragraph{Compositional Approach.} For each particle we compose a self-potential to capture each particle's individual motion, 
and pairwise potentials to model interactions with neighboring particles.
If a particle interacts with the rigid body, a separate potential is composed. Similarly, 
wall interactions are modeled through an additional potential when particles are close to boundaries. 
To capture higher-order effects such as density, we further include a long-range potential.

\begin{wraptable}{r}{0.48\columnwidth}
    \centering
    \scriptsize
    \begin{tabular}{lcc}
    \toprule
    \textbf{Num.\ Particles}
    & \textbf{GNS}
    & \textbf{CPM} \\
    \midrule
    960  & 0.0129 & 0.8846 \\
    1500 & 0.0121 & 0.9625 \\
    2160 & 0.0141 & 1.3489 \\
    \bottomrule
    \end{tabular}
    \caption{
      \textbf{Particle Simulation Inference Time.} Average inference wall-clock time in seconds per simulation timestep
      across different numbers of particles.
    }
    \label{tab:particle_wall_clock_time}
\end{wraptable}
\paragraph{Experimental Setup.}  All local interaction potentials are parametrized by a 6-layer MLP with skip connections, where each layer consists of layer normalization followed by three linear 
layers of hidden dimension 128, 256, 128 and a ReLU activation. The long-range potential is modeled using a 10-layer message-passing network with hidden dimension 128. For pairwise potentials, the inputs are relative positions and velocities. 
All models receive as input the type of each particle (particle or rigid body). 
The wall interaction model takes the relevant axis-aligned position and velocity as input, while all other models use absolute positions and velocities. 
During training, the velocities of the rigid particles are predicted separately.
During inference, we follow the same approach as \cite{li2018learning}
and predicted velocities are aggregated
into rigid body transformations using the Kabsch algorithm.
For all models, instead of predicting a single next step, we predict the next 5 simulation steps. For scheduled noise, we used a linear schedule with
$T{=}30$ timesteps. Training proceeds in two phases. First local potentials are trained using the AdamW optimizer, learning rate of $3 \cdot 10^{-4}$, and batch size 4 for 200 epochs. In the second phase, we freeze these models, introduce the long-range potential, and fine-tune the full system using the AdamW optimizer, learning rate of $3 \cdot 10^{-4}$, and batch size 4 for 10 epochs. Training takes approximately 3 days, with an additional 1 day for finetuning, on a single NVIDIA A10 GPU (24GB).
In Table \ref{tab:particle_wall_clock_time}, for CPM, wall-clock time increases from 0.8846\,s on average with 960 particles to 1.3489\,s with 2160 particles.
This is expected, as the number of particles more than doubles and the system grows in scale.
We also observe an overhead relative to GNS, which is expected given the additional optimization steps performed at inference time by CPM.

\paragraph{Baselines.} For both DPI and GNS we use the same hyperparameters reported in the original works for the BoxBath scenario.


\section{Additional Results} \label{appendix:additional}

\subsection{2D Simulation} \label{appendix:2d_results}

\paragraph{Quantitative Results.}
Table~\ref{tab:2d_vs_num_balls} reports the performance of CPM and the GNS
baseline on the 2D simulation task as the number of balls increases. CPM
consistently achieves a lower MSE than GNS across all settings. For the largest
number of balls, CPM attains an average error of $0.8087$, compared to $1.0515$
for GNS.

\begin{table*}
    \centering
    \scriptsize
    \begin{tabular}{lcc}
    \toprule
    \textbf{Num.\ Balls}
    & \textbf{GNS}
    & \textbf{CPM} \\
    \midrule
    4  & $0.3971 \pm 0.6177$ & $0.1648 \pm 0.3344$ \\
    6  & $0.4410 \pm 0.4665$ & $0.3117 \pm 0.4374$ \\
    8  & $0.5826 \pm 0.5152$ & $0.4413 \pm 0.5205$ \\
    10 & $0.6489 \pm 0.4221$ & $0.5320 \pm 0.4508$ \\
    12 & $0.8061 \pm 0.4430$ & $0.7537 \pm 0.5400$ \\
    14 & $1.0515 \pm 0.4533$ & $0.8087 \pm 0.4558$ \\
    \bottomrule
    \end{tabular}
    \caption{
\textbf{2D Simulation Performance vs.\ Number of Balls.}
      We report mean$\,\pm\,$std position MSE averaged across simulation trajectories for numbers of balls
      ranging from 4 (in-distribution) to 6--14 (out-of-distribution).
      We compare with GNS baseline trained on the same dataset.
      CPM consistently achieves lower MSE across all settings. CPM results were sampled using $S{=}10$.
    }
    \label{tab:2d_vs_num_balls}
\end{table*}

\begin{table*}[t]
    \scriptsize
    \centering
    \begin{tabular}{l@{\hspace{0.5em}}c@{\hspace{1em}}cc@{\hspace{1em}}cc}
    \toprule
        & & \multicolumn{2}{c}{\textbf{Similar Distribution}} & \multicolumn{2}{c}{\textbf{Larger Distribution}} \\
    \cmidrule[0.2pt](lr){3-4} \cmidrule[0.2pt](lr){5-6}
    \textbf{Model}
    & \textbf{Composition}
    & \textbf{MSE Position}
    & \textbf{MSE Velocity}
    & \textbf{MSE Position}
    & \textbf{MSE Velocity} \\
    \midrule
    GNS-EBM ($S{=}1$)  & \xmark & 1.7931 $\pm$ 1.3447  & 4.3303 $\pm$ 2.7965 & 2.8754 $\pm$ 0.9150  & 8.0056 $\pm$ 1.9922 \\
    GNS-EBM ($S{=}5$)  & \xmark & 0.9552 $\pm$ 1.1461  & 2.4977 $\pm$ 2.3608 & 2.3624 $\pm$ 1.0402  & 5.1660 $\pm$ 1.9131 \\
    GNS-EBM ($S{=}10$) & \xmark & 1.0028 $\pm$ 1.2190  & 2.5233 $\pm$ 2.2798 & 2.3995 $\pm$ 1.0388  & 5.1341 $\pm$ 1.7329 \\
    CPM ($S{=}10$)                & \cmark & \textbf{0.1648 $\pm$ 0.3344} & \textbf{0.7537 $\pm$ 1.1207} & \textbf{0.6245 $\pm$ 0.3362} & \textbf{2.1156 $\pm$ 0.9692} \\
    \bottomrule
    \end{tabular}
    \caption{
        \textbf{2D Simulation Composition Ablation.}
        Ablation of the composition of potentials on the 2D simulation task. We compare
        CPM against a non-compositional EBM with a GNS architecture (GNS-EBM). We report
        the MSE between predicted and ground-truth positions and velocities, averaged
        over 100 simulations with 60-timestep rollouts, in both the in-distribution and
        out-of-distribution settings. The compositional approach outperforms the
        non-compositional EBM regardless of the number of gradient descent steps per
        timestep.
    }
    \label{tab:ablation_2d_composition}
\end{table*}

\paragraph{Ablation Studies.}
Framing physics simulation as training an energy-based model (EBM) and
performing energy minimization allows sampled solutions to be refined directly
through gradient descent. In this setting, the improvement of CPM could stem
from this refinement ability rather than from the compositional approach. To
show that composition is a key factor in the success of CPM, we conduct an
ablation study on the composition of potentials. To this end, we take the
baseline model and train it as an EBM, i.e., we train it to output a scalar
energy whose gradient with respect to the input points in the direction that
removes noise from the input. Formally, we train the model with the following
loss:
\begin{equation} \label{eq:diffusion_objective_appendix}
    \mathcal{L}_{\text{MSE}}(\theta) = \mathbb{E}_{y_i, \epsilon \sim \mathcal{N}(0, I)}
    \left[ \left\| \epsilon - \sigma_t \nabla_{y_i} E_{\theta}(y_i^*, x_i, t) \right\|^2 \right],
\end{equation}
where $y_i^{*} = \sqrt{1 - \sigma_t^{2}}\, y_i + \sigma_t\,\epsilon$ is a noise-corrupted
version of the ground-truth sample $y_i$ with $\epsilon \sim \mathcal{N}(0, I)$, $\sigma_t$ is the fixed noise schedule
at time $t$, and $E_{\theta}$ is an energy model with a GNS architecture. This
objective allows us to use the sampling procedure in
Algorithm~\ref{alg:grad-descent} without the model being compositional, as
CPM is.

Table~\ref{tab:ablation_2d_composition} reports the results of this ablation. We report
the MSE between the predicted and ground-truth positions and velocities,
averaged over 100 simulations with 60-timestep rollouts, in both the
in-distribution and out-of-distribution settings. We compare CPM against the GNS
baseline trained as an EBM (GNS-EBM). For GNS-EBM, we additionally vary the
number of gradient descent steps per timestep and report results for $1$, $5$,
and $10$ steps. As with CPM, more gradient descent steps during sampling reduce
the prediction error of GNS-EBM: the average position MSE decreases from 1.7931
with 1 step to 0.9552  with 5 steps, and the velocity MSE decreases from 4.3303
to 2.4977. However, despite this improvement, GNS-EBM does not reach the
performance of CPM. This is expected: GNS-EBM is trained to predict ground-truth
samples, but nothing in its construction guarantees generalization to a larger
number of interacting objects, whereas CPM is compositional by construction. We
therefore conclude that the compositional structure of CPM is an essential
contributor to its performance gains.

\subsection{2D Simulation with Higher-Order Interactions}
\label{appendix:higher_order_results}

\paragraph{Quantitative Results.}
In Table \ref{tab:quantitative_2d_hihg_order}, we report the MSE between the predicted and ground-truth position
and velocity, averaged over 100 simulations with 60-timestep rollouts each, 
for both in-distribution and out-of-distribution
settings. In-distribution, CPM achieves the lowest position MSE of 0.1093 compared to 0.3202 for NPE
and 0.2320 for GNS. 
Similarly, in out-of-distribution, the lowest position error is obtained by
CPM with 1.4438 compared to 1.7376 for GNS and 1.8029 for NPE.
In Table \ref{tab:2d_bb_high_order_vs_num_balls}, we 
provide a detailed breakdown of how the error of CPM and GNS
evolves with an increasing number of balls in the simulation, 
ranging from 4 (in-distribution) to 6--14 (out-of-distribution).
CPM consistently achieves lower MSE across all settings. 
In the setting with the largest number of balls,
CPM achieves an average MSE of 1.4761 compared to 1.7564 for GNS.

\begin{table*}
    \scriptsize
    \centering
    \begin{tabular}{l@{\hspace{0.5em}}cccc}
    \toprule
    & \multicolumn{2}{c}{\textbf{Similar Distribution}}
    & \multicolumn{2}{c}{\textbf{Larger Distribution}} \\
    \cmidrule[0.2pt](lr){2-3} \cmidrule[0.2pt](lr){4-5}
    \textbf{Model}
    & \textbf{MSE Position}
    & \textbf{MSE Velocity}
    & \textbf{MSE Position}
    & \textbf{MSE Velocity} \\
    \midrule
    NPE
    & 0.3202 $\pm$ 0.4207
    & 1.1741 $\pm$ 1.0442
    & 1.8029 $\pm$ 0.9474
    & 11.1952 $\pm$ 11.5877 \\
    
    GNS
    & 0.2320 $\pm$ 0.3336
    & 0.8044 $\pm$ 0.7045
    & 1.7376 $\pm$ 1.0196
    & \textbf{10.7748 $\pm$ 11.6633} \\
    
    CPM (Ours)
    & \textbf{0.1093 $\pm$ 0.0937}
    & \textbf{0.7898 $\pm$ 0.7437}
    & \textbf{1.4438 $\pm$ 1.0348}
    & 10.8065 $\pm$ 11.2284 \\
    
    \bottomrule
    \end{tabular}
    \caption{
          \textbf{2D Higher-Order Simulation Evaluation.} 
          We compare our method against widely used neural physics simulators from the literature. 
          We report mean$\,\pm\,$std position and velocity MSE for both in-distribution 
          with 4 balls and out-of-distribution with 12–14 balls. 
          Our method achieves a lower position MSE in both settings. CPM results were sampled using $S{=}5$.
    }
    \label{tab:quantitative_2d_hihg_order}
  \end{table*}

  \begin{table*}
    \centering
    \scriptsize
    \begin{tabular}{lcc}
    \toprule
    \textbf{Num.\ Balls}
    & \textbf{GNS}
    & \textbf{CPM} \\
    \midrule
    4  & $0.2320 \pm 0.3336$ & $0.1093 \pm 0.0937$ \\
    6  & $0.3929 \pm 0.4938$ & $0.2601 \pm 0.3316$ \\
    8  & $0.7105 \pm 0.6753$ & $0.5621 \pm 0.6819$ \\
    10 & $0.8653 \pm 0.7091$ & $0.7466 \pm 0.6445$ \\
    12 & $1.1606 \pm 0.6380$ & $0.9977 \pm 0.7790$ \\
    14 & $1.7564 \pm 0.7982$ & $1.4761 \pm 0.7792$ \\
    \bottomrule
    \end{tabular}
    \caption{
\textbf{2D Higher-Order Simulation Performance vs.\ Number of Balls.}
      We report mean$\,\pm\,$std position MSE averaged across simulation trajectories for numbers of balls
      ranging from 4 (in-distribution) to 6--14 (out-of-distribution).
      We compare with GNS baseline trained on the same dataset.
      CPM consistently achieves lower MSE across all settings. CPM results were sampled using $S{=}5$.
    }
    \label{tab:2d_bb_high_order_vs_num_balls}
\end{table*}

\begin{table*}[t]
    \scriptsize
    \setlength{\tabcolsep}{2pt}   
    \centering
    \resizebox{1.0\textwidth}{!}{
    \begin{tabular}{l@{\hspace{0.5em}}cccccccc}
    \toprule
     & \multicolumn{4}{c}{\textbf{Similar Distribution}}
     & \multicolumn{4}{c}{\textbf{Larger Distribution}} \\
    \cmidrule[0.2pt](lr){2-5} \cmidrule[0.2pt](lr){6-9}
    \textbf{Model}
    & \textbf{MSE Position}
    & \textbf{MSE Velocity}
    & \textbf{MSE Orientation}
    & \textbf{MSE Ang. Velocity}
    & \textbf{MSE Position}
    & \textbf{MSE Velocity}
    & \textbf{MSE Orientation}
    & \textbf{MSE Ang. Velocity} \\
    \midrule
    NPE
    & 0.4619 $\pm$ 0.5688 & 1.1360 $\pm$ 0.9503
    & 3.2354 $\pm$ 1.8057 & 2.5269 $\pm$ 3.2791
    & 1.4786 $\pm$ 0.6378 & 3.5804 $\pm$ 1.1248
    & 5.5284 $\pm$ 0.7511 & 12.1953 $\pm$ 3.0334 \\
    GNS
    & 0.3949 $\pm$ 0.4395 & 1.2438 $\pm$ 1.2023
    & \textbf{3.0168 $\pm$ 1.8775} & 2.2466 $\pm$ 2.9280
    & 1.1424 $\pm$ 0.4279 & \textbf{2.9305 $\pm$ 0.9024}
    & 5.4670 $\pm$ 0.8887 & 10.5536 $\pm$ 2.2653 \\
    CPM (Ours)
    & \textbf{0.2730 $\pm$ 0.4540} & \textbf{1.0396 $\pm$ 0.9058}
    & 3.1505 $\pm$ 1.7247 & \textbf{1.9371 $\pm$ 2.3057} 
    & \textbf{0.7633 $\pm$ 0.3544} & 3.1131 $\pm$ 1.0570
    & \textbf{5.1208 $\pm$ 0.8903} & \textbf{9.4770 $\pm$ 2.1058} \\
    \bottomrule
    \end{tabular}
    }
    \caption{
          \textbf{2D Anisotropic Simulation Evaluation.} 
          We compare our method against widely used neural physics simulators from the literature. 
          We report mean$\,\pm\,$std position, velocity, orientation, and angular velocity MSE for both in-distribution 
          with 4 balls and out-of-distribution with 12–14 balls. 
          CPM achieves lower position and angular velocity MSE in both settings. Results from CPM were sampled using $S{=}5$.
    }
    \label{tab:quantitative_2d_anisotropic}
\end{table*}

\begin{figure}[p]
    \centering
    \scriptsize
    \begin{subfigure}[b]{0.23\textwidth}
        \centering
        \includegraphics[width=0.7\textwidth]{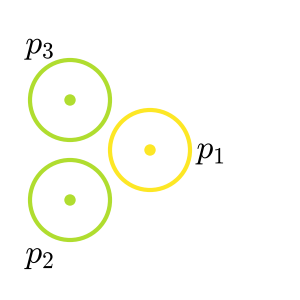}
        \caption{Simulation at $\tau{=}0$}
    \end{subfigure}
    \hfill
    \begin{subfigure}[b]{0.48\textwidth}
        \centering
        \setlength{\tabcolsep}{1pt}
        \renewcommand{\arraystretch}{0.2}
        \begin{tabular}{@{}cccccc@{}}
            \includegraphics[width=0.15\linewidth]{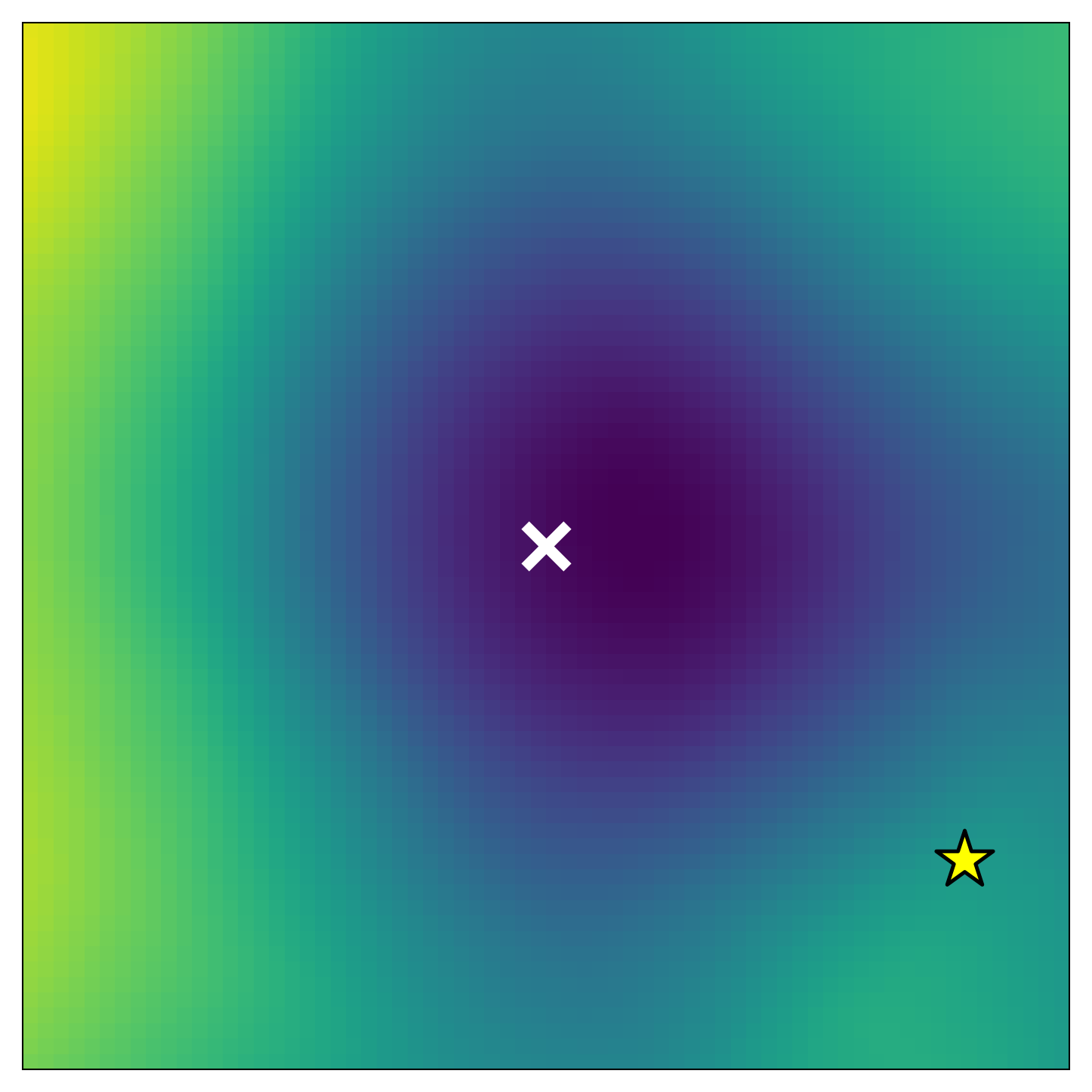} &
            \includegraphics[width=0.15\linewidth]{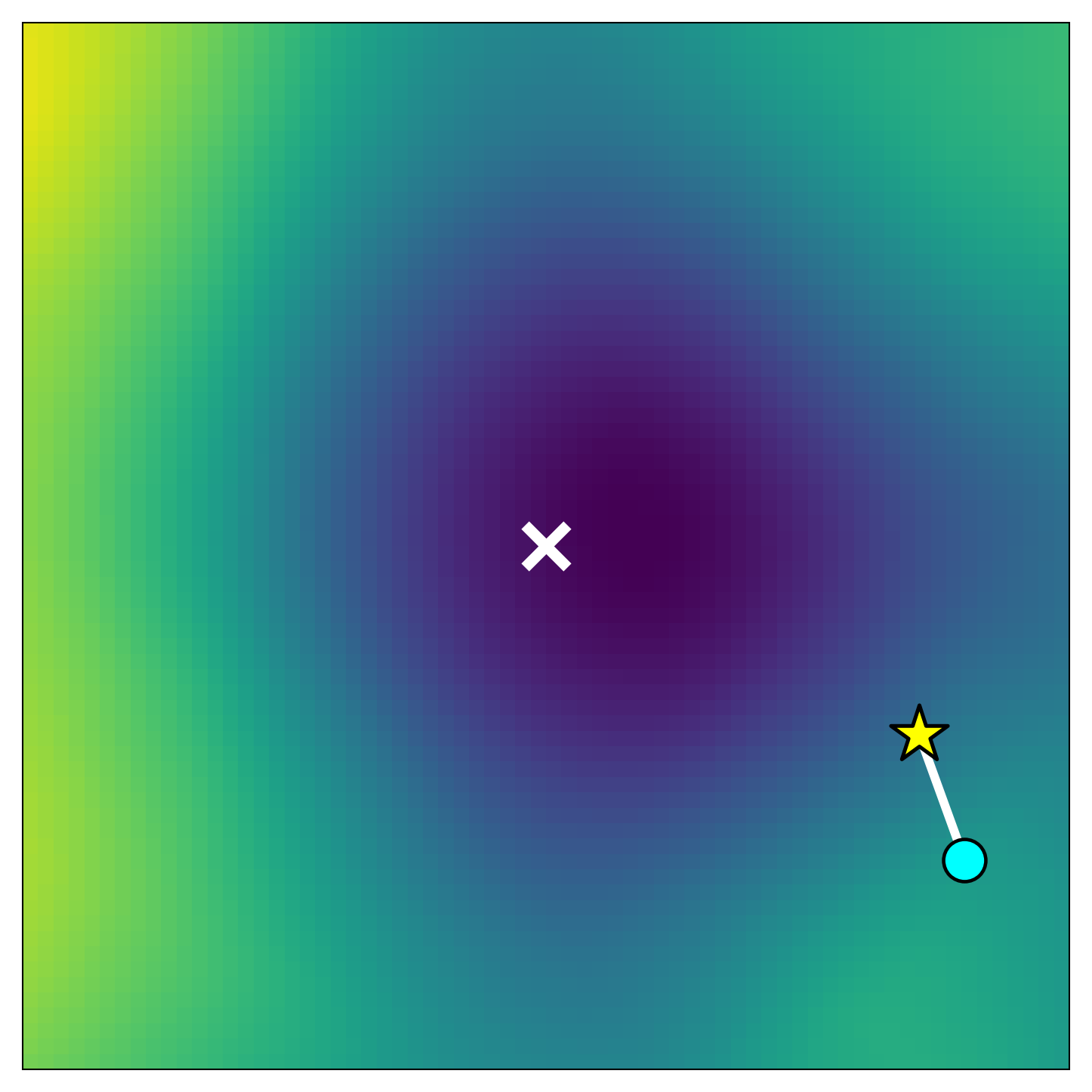} &
            \includegraphics[width=0.15\linewidth]{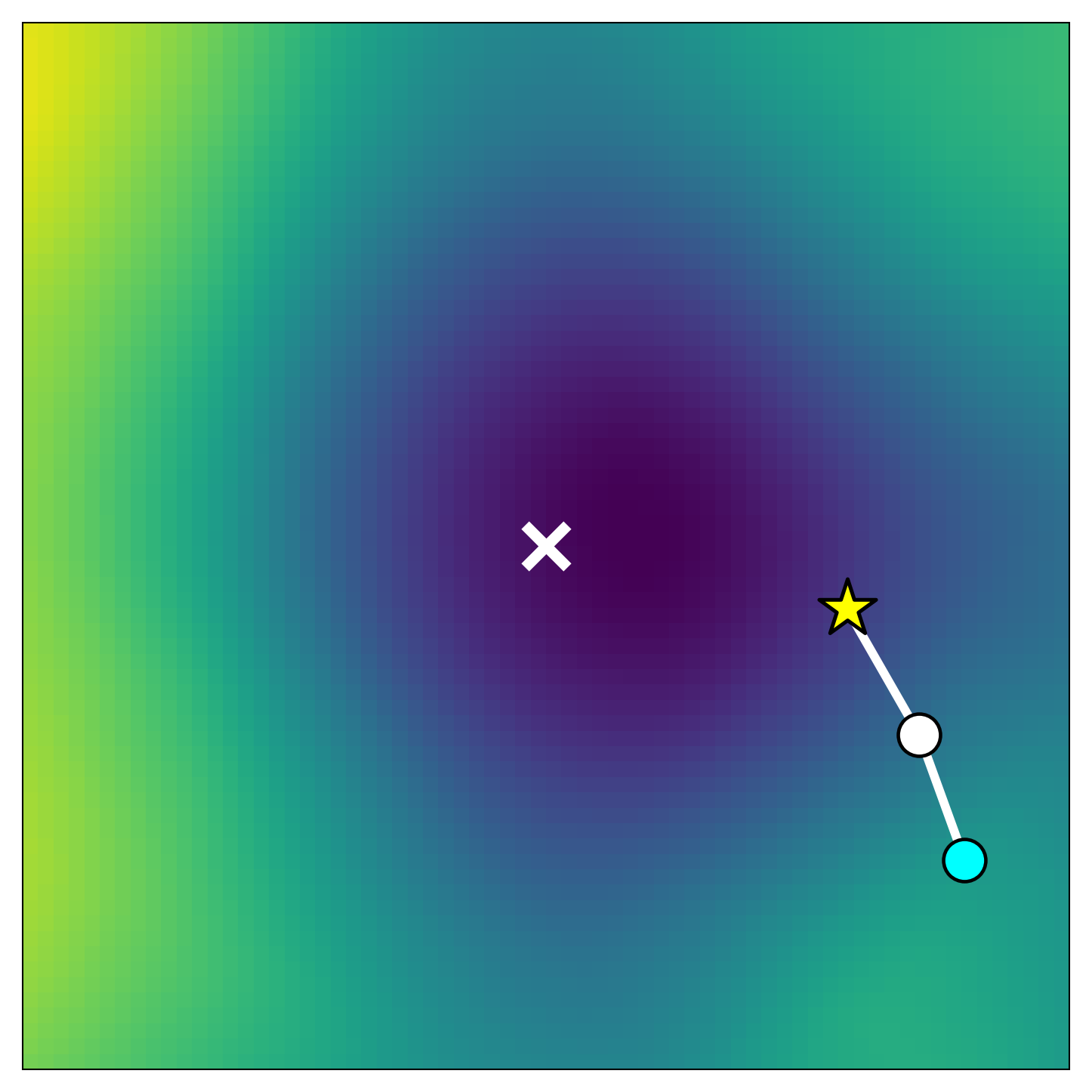} &
            \includegraphics[width=0.15\linewidth]{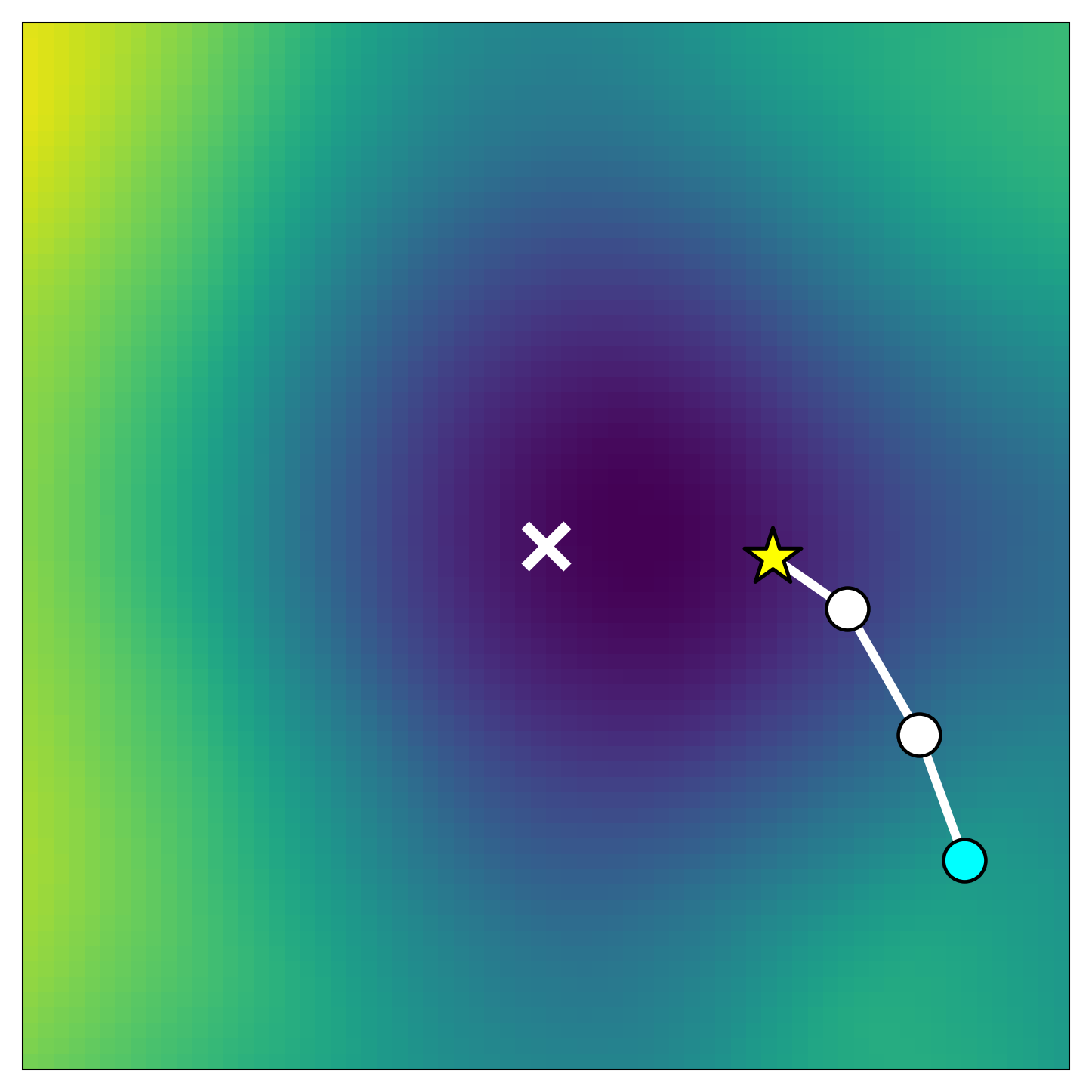} &
            \includegraphics[width=0.15\linewidth]{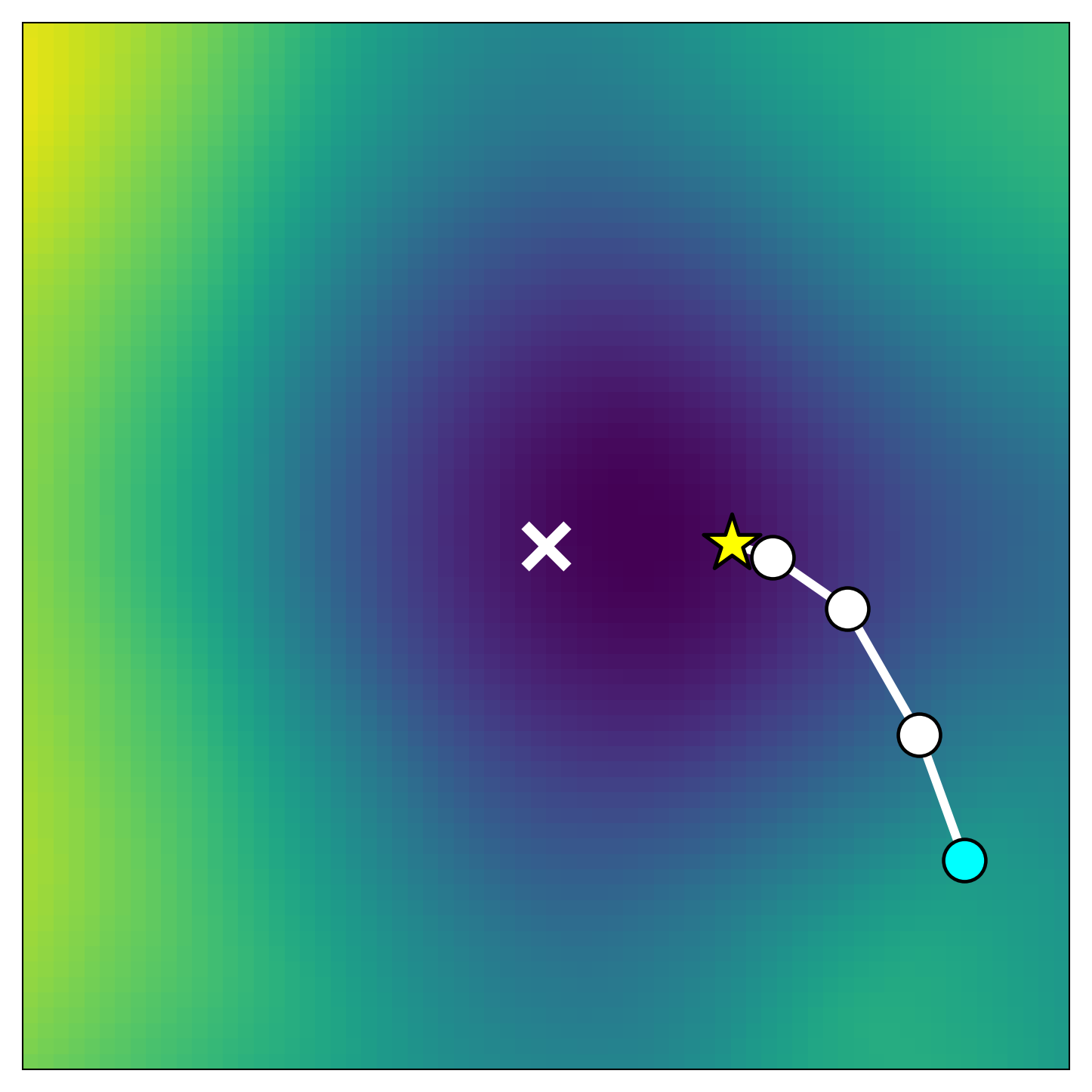} &
            \includegraphics[width=0.15\linewidth]{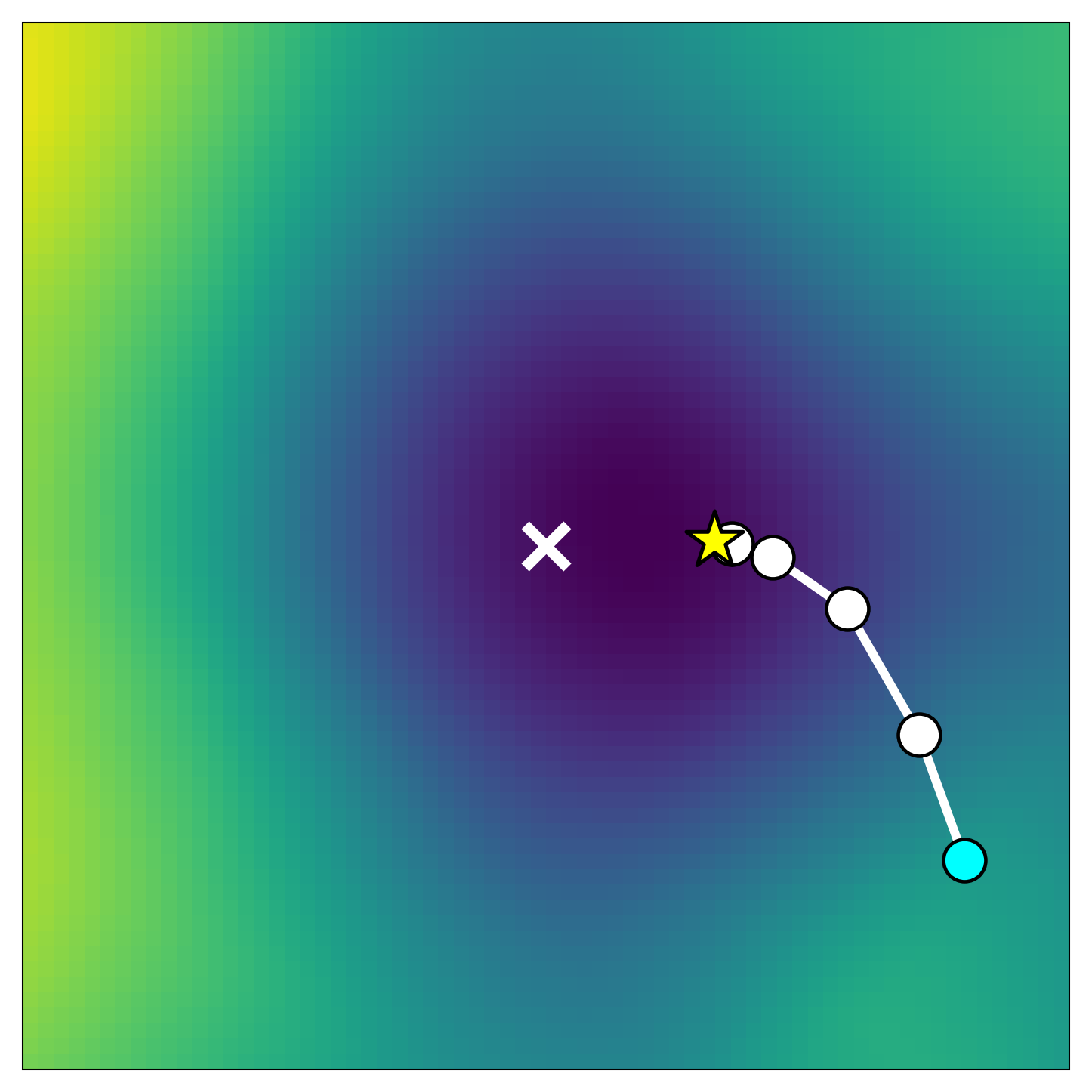} \\
            \includegraphics[width=0.15\linewidth]{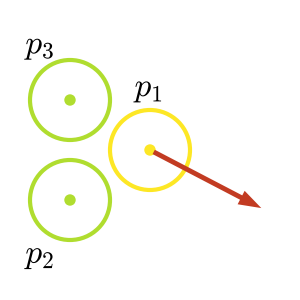} &
            \includegraphics[width=0.15\linewidth]{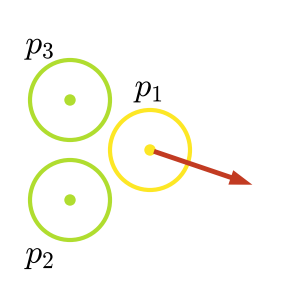} &
            \includegraphics[width=0.15\linewidth]{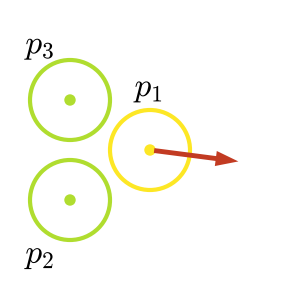} &
            \includegraphics[width=0.15\linewidth]{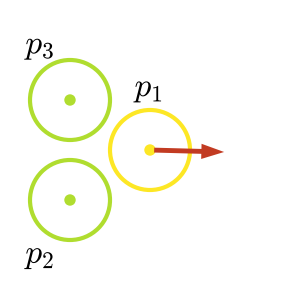} &
            \includegraphics[width=0.15\linewidth]{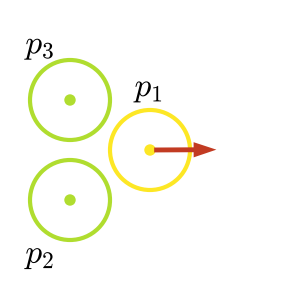} &
            \includegraphics[width=0.15\linewidth]{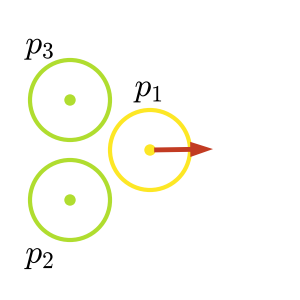}
        \end{tabular}
        \caption{Gradient descent on $E_{total}^{(p_1)}$}
    \end{subfigure}
    \hfill
    \begin{subfigure}[b]{0.23\textwidth}
        \centering
        \includegraphics[width=0.7\textwidth]{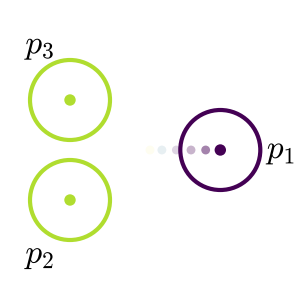}
        \caption{Predicted motion at $\tau{=}1$}
    \end{subfigure}

    \vspace{0.6em}

    \begin{subfigure}[b]{0.20\textwidth}
        \centering
        \includegraphics[width=0.8\linewidth]{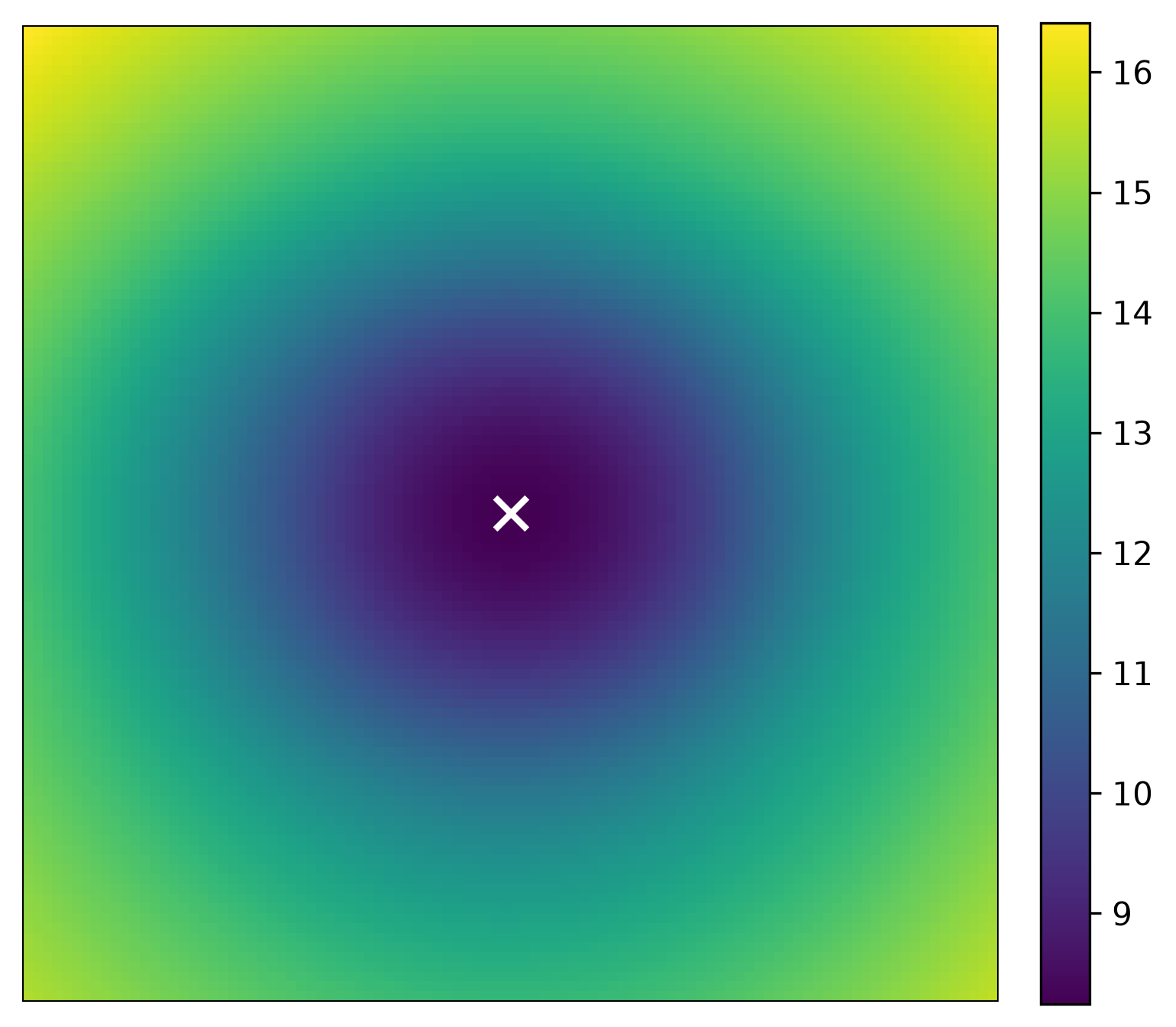}
        \par\vspace{-4pt}
        \caption{$E_{self}^{(p_1)}$}
    \end{subfigure}
    \hfill
    \begin{subfigure}[b]{0.20\textwidth}
        \centering
        \includegraphics[width=0.8\linewidth]{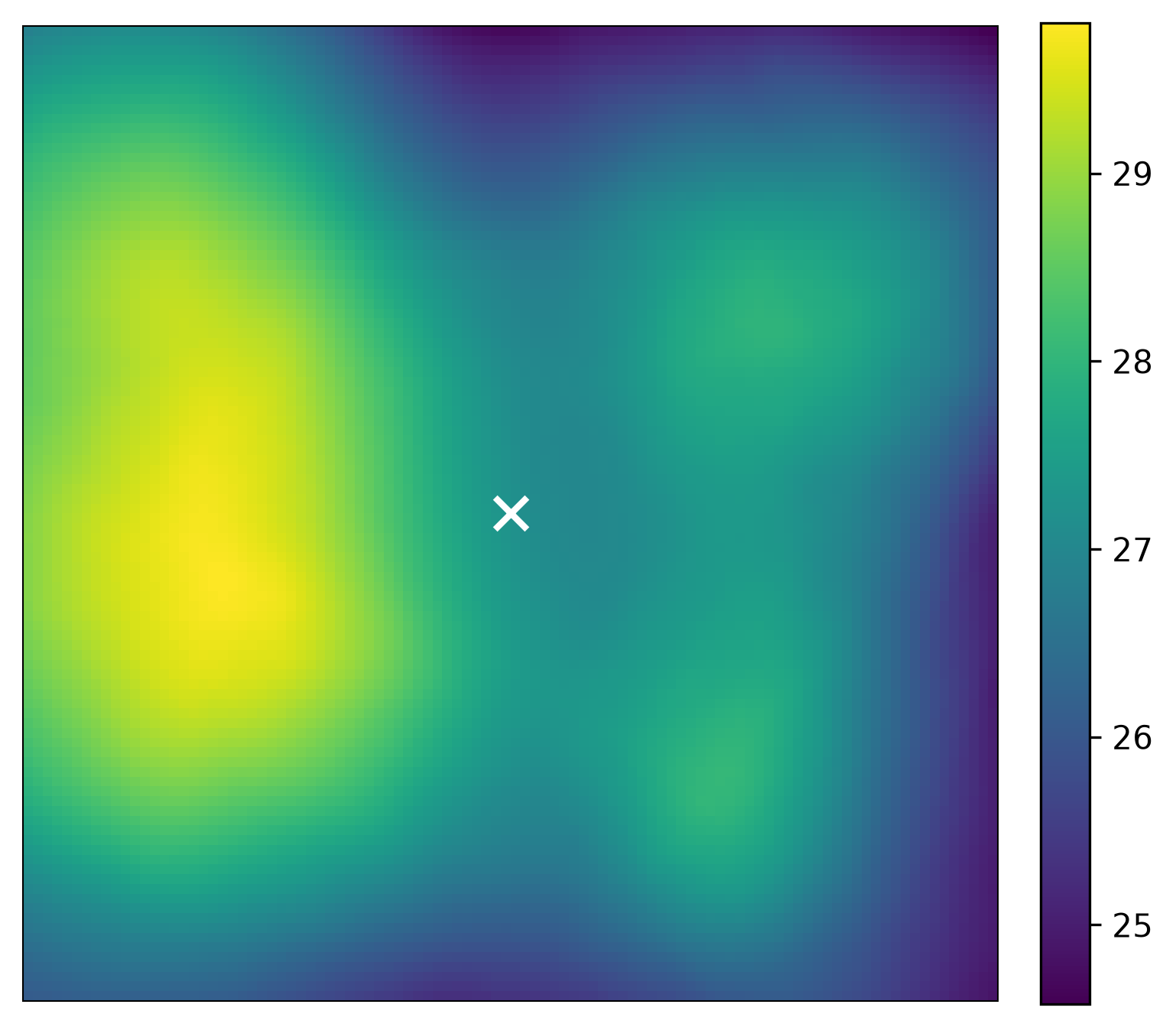}
        \par\vspace{-4pt}
        \caption{$E_{pairwise}^{(p_1)}$}
    \end{subfigure}
    \hfill
    \begin{subfigure}[b]{0.20\textwidth}
        \centering
        \includegraphics[width=0.8\linewidth]{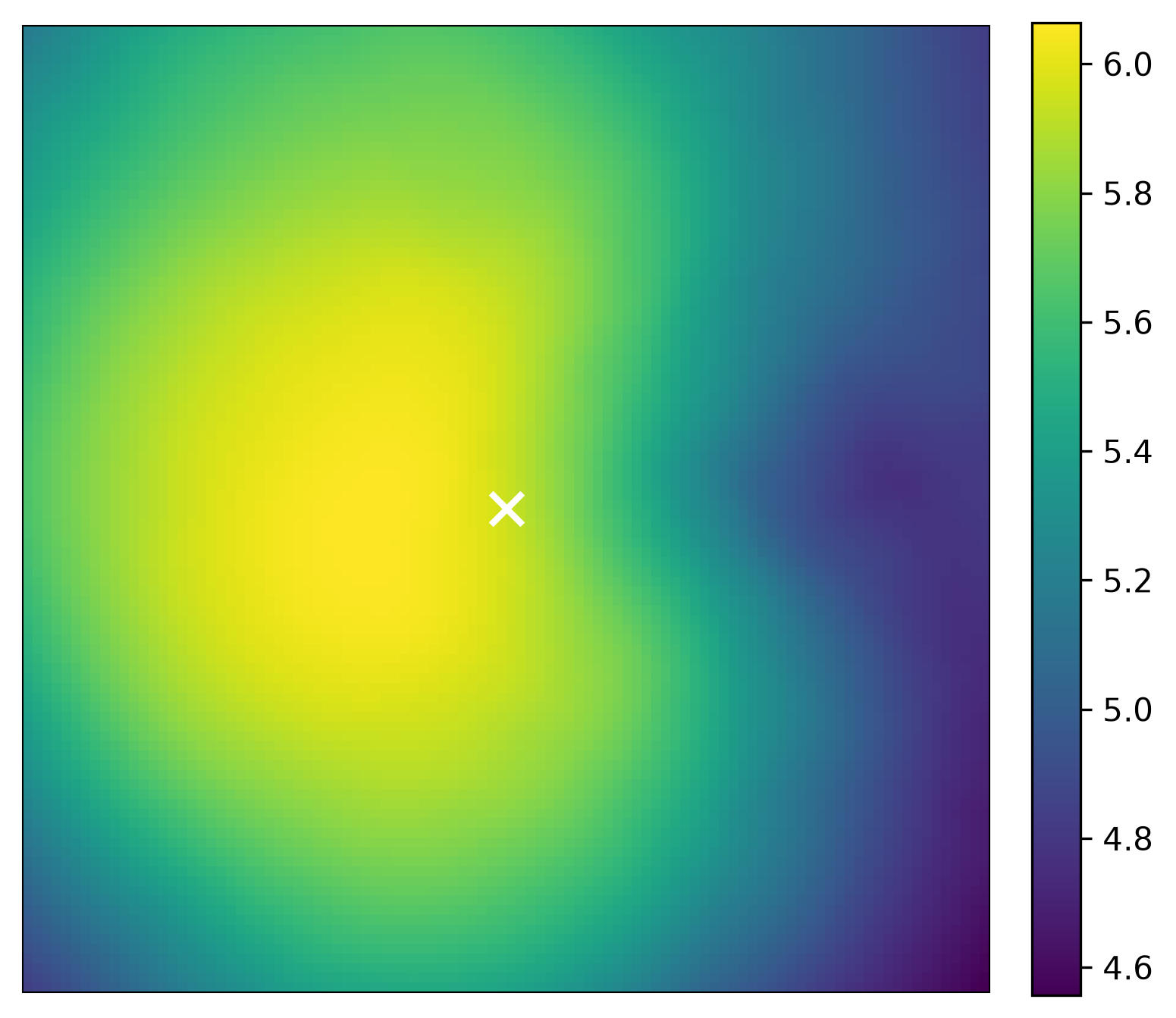}
        \par\vspace{-4pt}
        \caption{$E_{higher\text{-}order}^{(p_1)}$}
    \end{subfigure}
    \hfill
    \begin{subfigure}[b]{0.20\textwidth}
        \centering
        \includegraphics[width=0.8\linewidth]{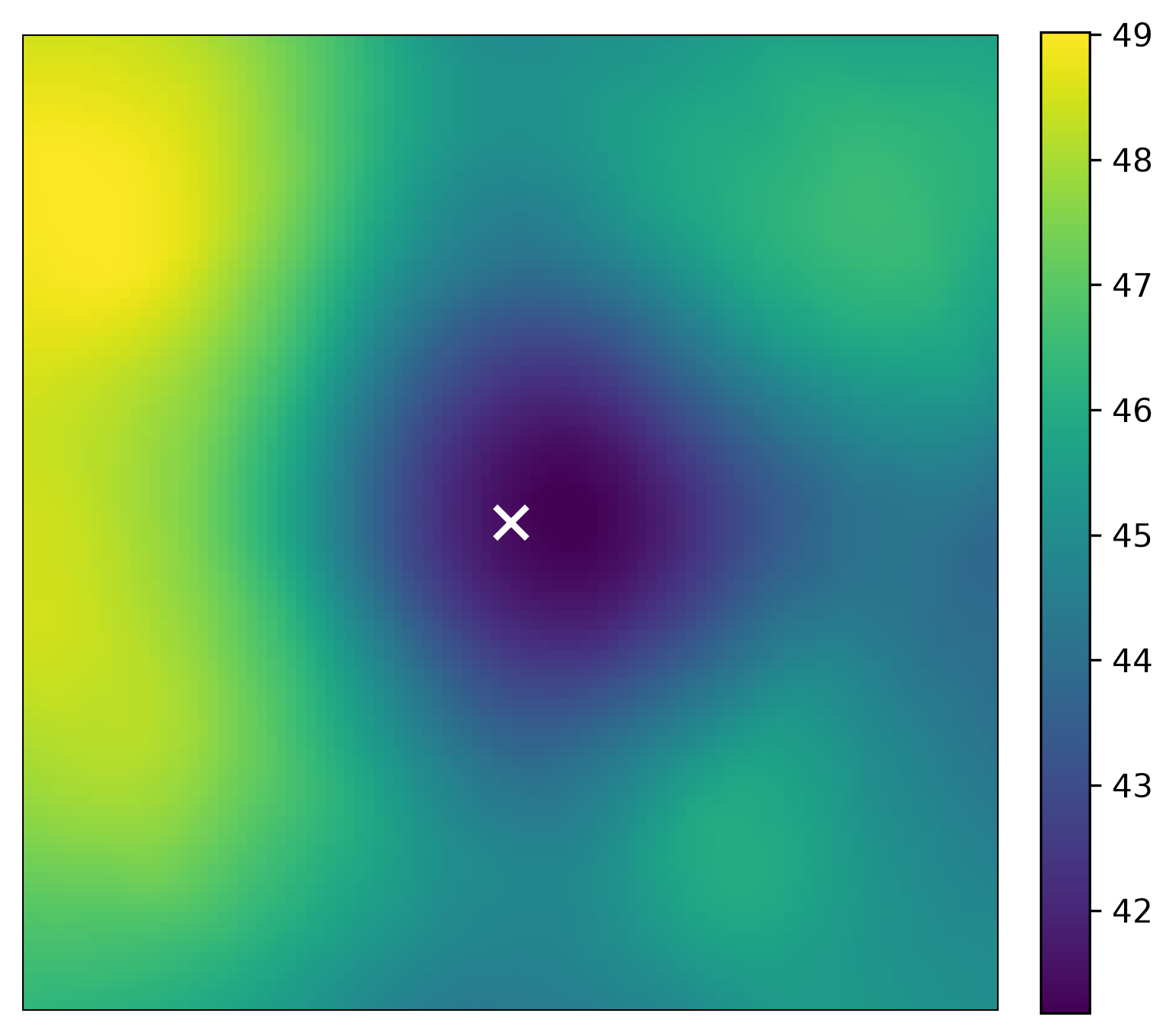}
        \par\vspace{-4pt}
        \caption{$E_{total}^{(p_1)}$}
    \end{subfigure}

    \caption{
        \textbf{Higher-Order Potential Maps Visualization.}
        We plot the learned energies acting on particle $p_1$.
        (a)~Initial configuration at $\tau{=}0$, where yellow indicates higher pressure. Balls have zero initial velocities.
        (b)~Gradient descent on the composed potential of particle $p_1$, $E_{total}^{(p_1)}$ (top), with corresponding particle updates shown below.
        It predicts that $p_1$ moves from current position (marked with a cross) to the right.
        (c)~Predicted next state, obtained by the optimization in~(b), which predicts that $p_1$ moves to the right.
        (d)--(f)~Individual potentials $E_{self}^{(p_1)}$, $E_{pairwise}^{(p_1)}$, and $E_{higher\text{-}order}^{(p_1)}$.
        (g)~Composed potential $E_{total}^{(p_1)} = E_{self}^{(p_1)} + E_{pairwise}^{(p_1)} + E_{higher\text{-}order}^{(p_1)}$, 
        whose minimum corresponds to the predicted next state of particle $p_1$.
    }
    \label{fig:qualitative_2d_higher_order_potentials}
\end{figure}

\paragraph{Qualitative Results.}
Figure~\ref{fig:qualitative_2d_higher_order_potentials} show the learned potentials acting on a query particle $p_1$ 
in a three-ball higher-order interaction setup.
Starting from a zero-velocity configuration at $\tau{=}0$ (a), 
CPM performs gradient descent on the composed potential of particle $p_1$, $E_{total}^{(p_1)}$ (b) to obtain the predicted next state (c), 
in which $p_1$ moves to the right.
Panels (d)--(f) show the learned self, pairwise, and higher-order contributions, 
and (g) their sum $E_{total}^{(p_1)}$, whose minimum coincides with the predicted next state. 

\begin{figure*}[p]
    \centering
    \def\labelwidth{0.06\textwidth}
    \def\imagewidth{0.13\textwidth}
  
    \begin{tabular}{@{}p{\labelwidth}@{}}
      \centering\small 
      \end{tabular}
      \hspace{1em}
      \begin{subfigure}[b]{0.4\textwidth}
          \centering
          \scriptsize \textbf{In-distribution}
      \end{subfigure}
      \hspace{2em}
      \begin{subfigure}[b]{0.4\textwidth}
          \centering
          \scriptsize \textbf{Out-of-distribution}
      \end{subfigure}
      \\[1ex] 
  
    \begin{tabular}{@{}p{\labelwidth}@{}}
        \centering\scriptsize\textbf{Ground\\Truth} \vspace{5em}
    \end{tabular}
    \hspace{1em}
    \begin{subfigure}[b]{\imagewidth}
        \centering
        \tiny $\tau{=}0$
        \includegraphics[width=1.0\columnwidth]{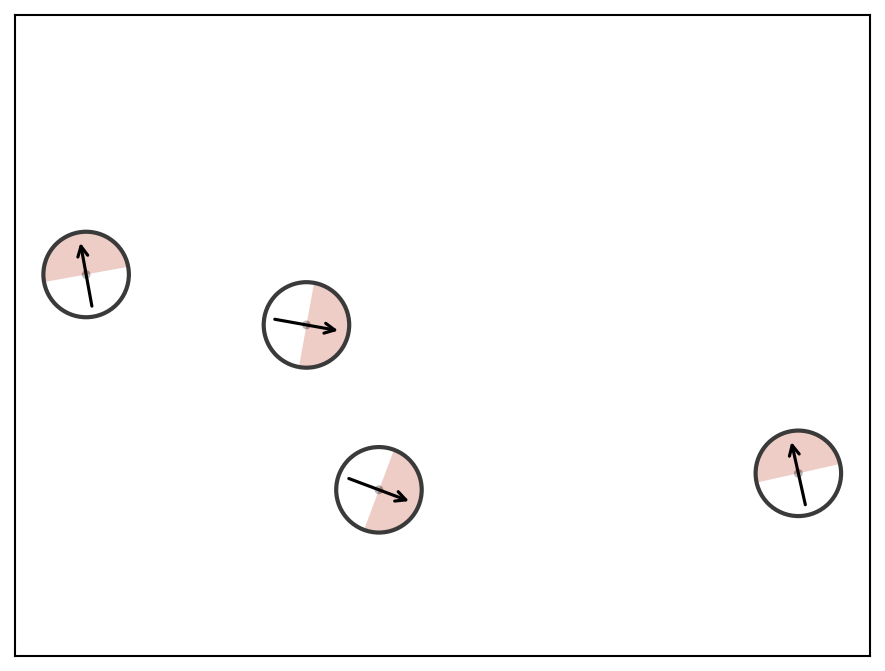}
    \end{subfigure}
    \begin{subfigure}[b]{\imagewidth}
        \centering
        \tiny $\tau{=}20$
        \includegraphics[width=1.0\columnwidth]{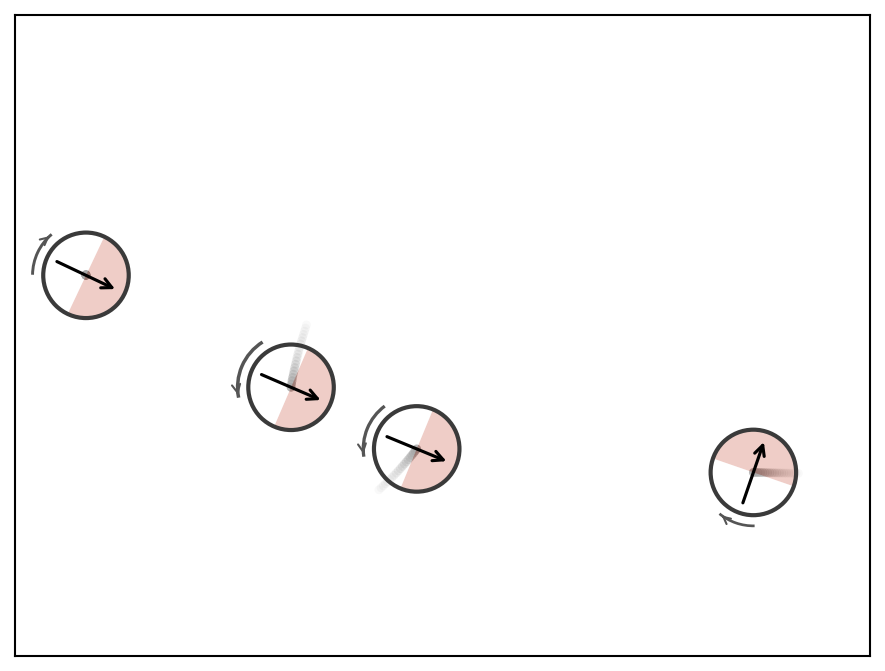}
    \end{subfigure}
    \begin{subfigure}[b]{\imagewidth}
        \centering
        \tiny $\tau{=}40$
        \includegraphics[width=1.0\columnwidth]{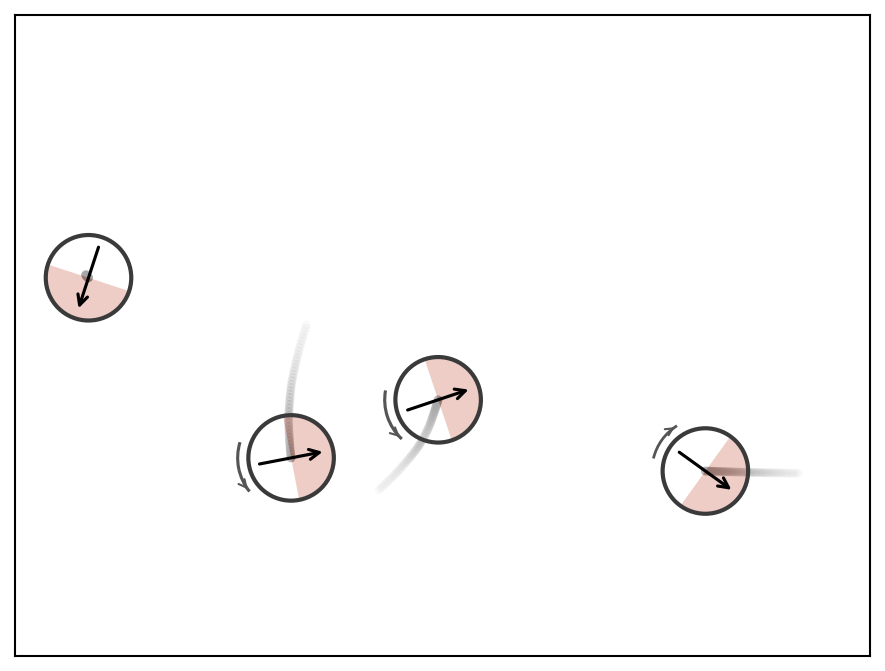}
    \end{subfigure}
    \hspace{1em}
    \begin{subfigure}[b]{\imagewidth}
        \centering
        \tiny $\tau{=}0$
        \includegraphics[width=1.0\columnwidth]{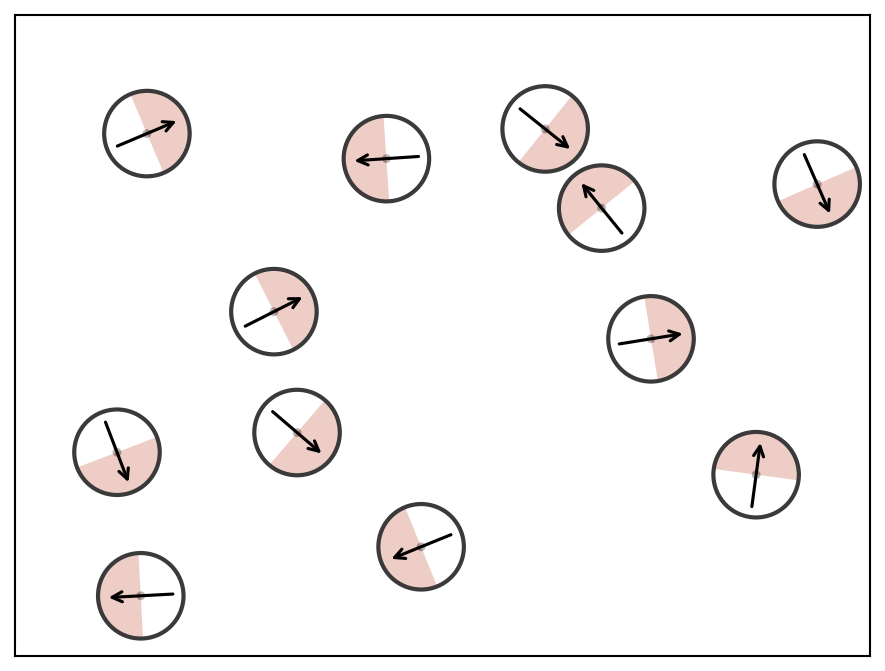}
    \end{subfigure}
    \begin{subfigure}[b]{\imagewidth}
        \centering
        \tiny $\tau{=}20$
        \includegraphics[width=1.0\columnwidth]{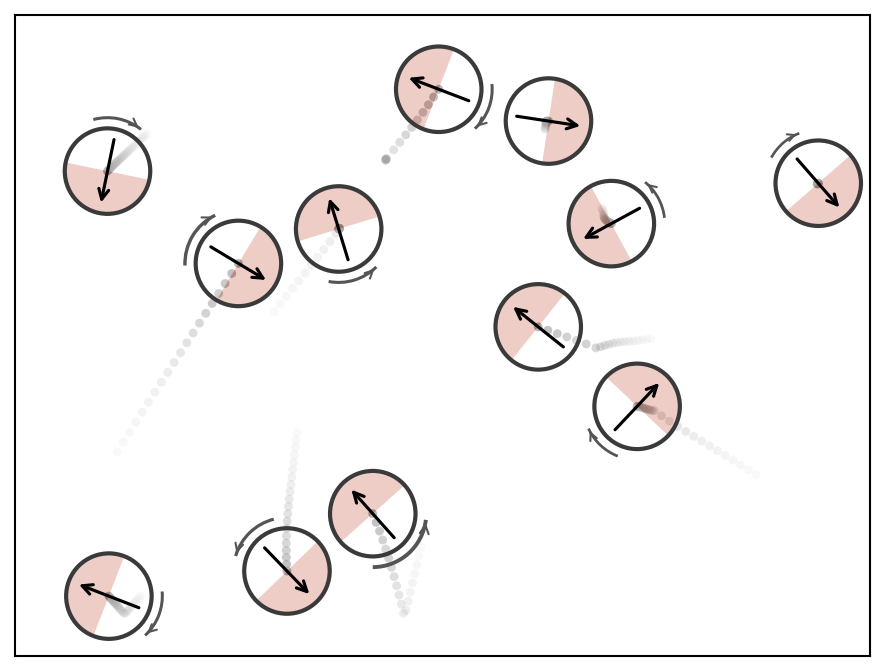}
    \end{subfigure}
    \begin{subfigure}[b]{\imagewidth}
        \centering
        \tiny $\tau{=}40$
        \includegraphics[width=1.0\columnwidth]{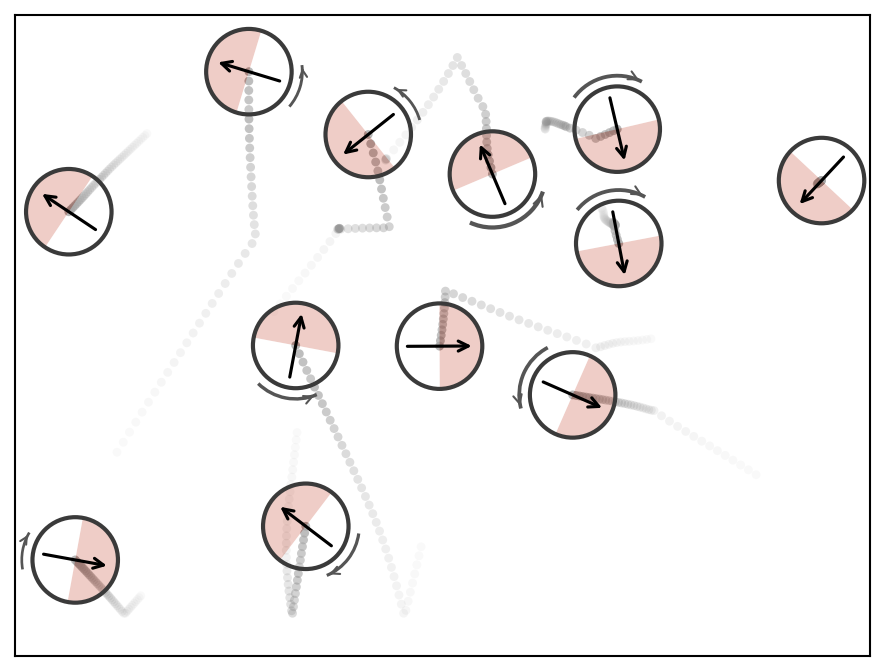}
    \end{subfigure}
    \vspace{-20pt}

    \begin{tabular}{@{}p{\labelwidth}@{}}
        \centering\scriptsize\textbf{NPE} \vspace{5em}
    \end{tabular}
    \hspace{1em}
    \begin{subfigure}[b]{\imagewidth}
        \centering
        \includegraphics[width=1.0\columnwidth]{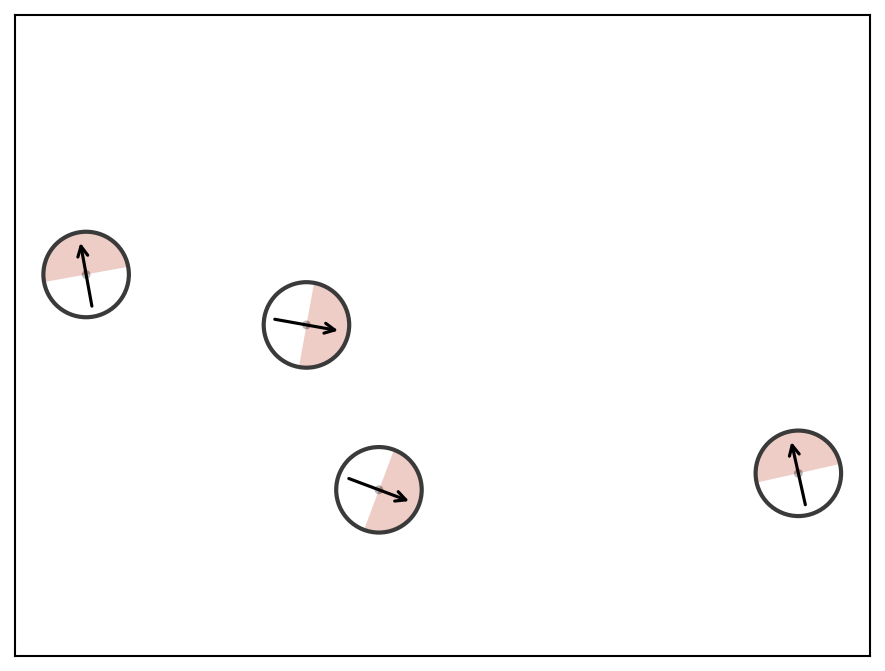}
    \end{subfigure}
    \begin{subfigure}[b]{\imagewidth}
        \centering
        \includegraphics[width=1.0\columnwidth]{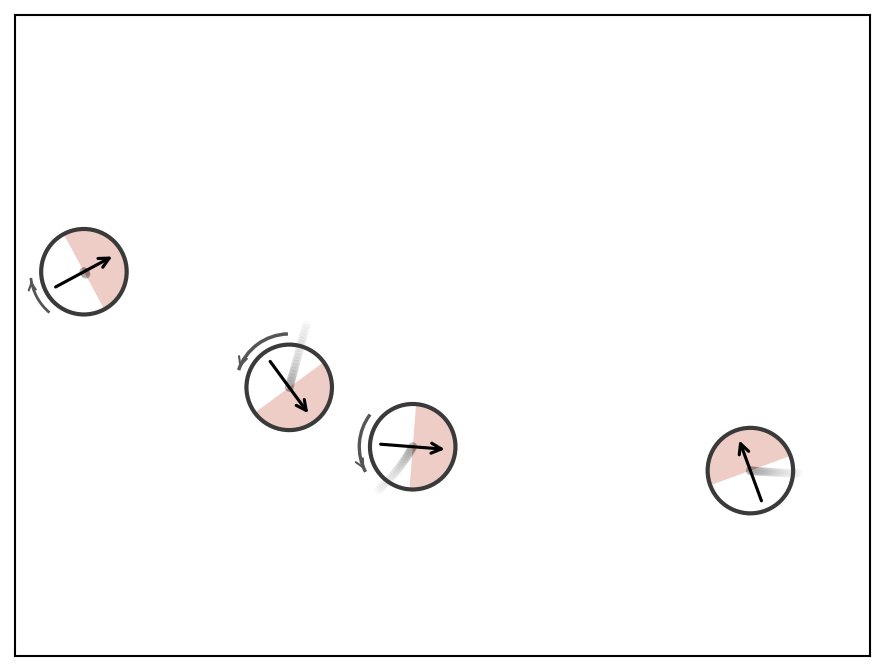}
    \end{subfigure}
    \begin{subfigure}[b]{\imagewidth}
        \centering
        \includegraphics[width=1.0\columnwidth]{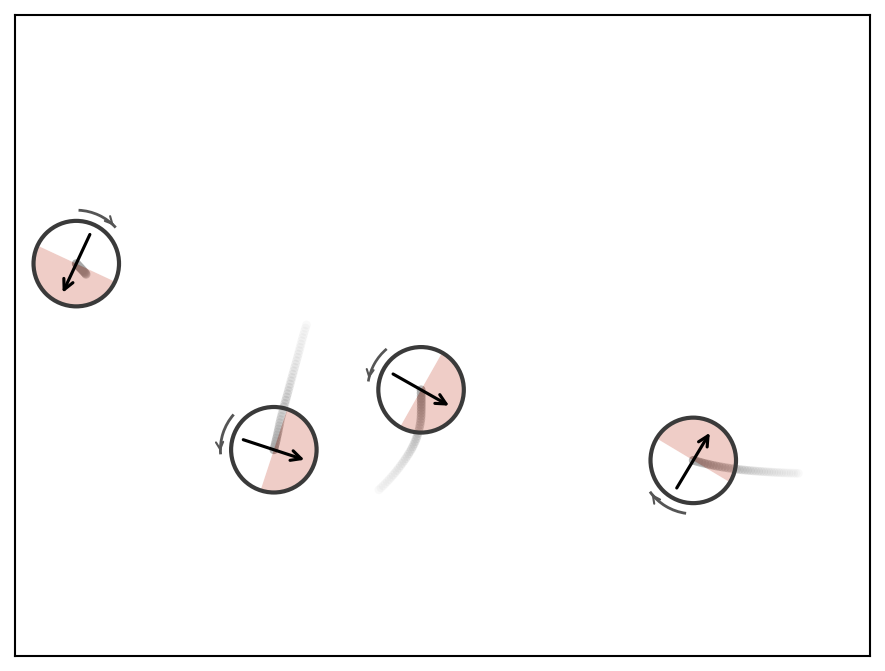}
    \end{subfigure}
    \hspace{1em}
    \begin{subfigure}[b]{\imagewidth}
        \centering
        \includegraphics[width=1.0\columnwidth]{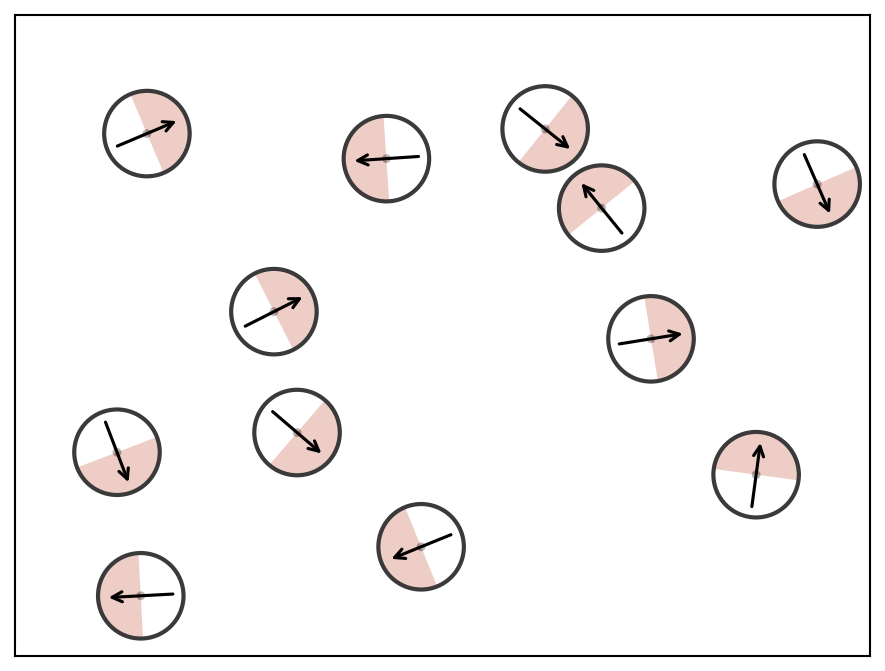}
    \end{subfigure}
    \begin{subfigure}[b]{\imagewidth}
        \centering
        \includegraphics[width=1.0\columnwidth]{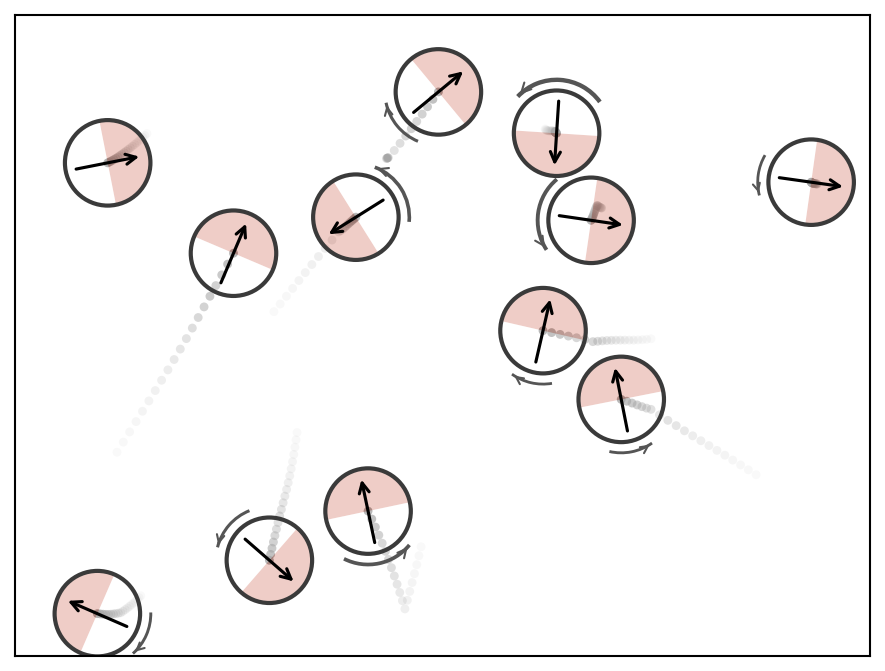}
    \end{subfigure}
    \begin{subfigure}[b]{\imagewidth}
        \centering
        \includegraphics[width=1.0\columnwidth]{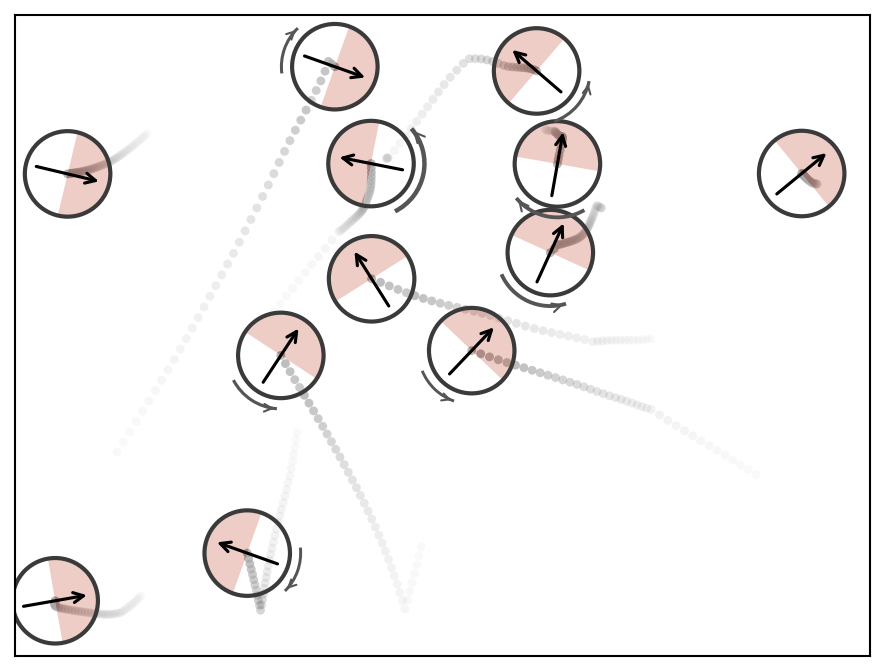}
    \end{subfigure}
    \vspace{-16pt}
    
    \begin{tabular}{@{}p{\labelwidth}@{}}
        \centering\scriptsize\textbf{GNS} \vspace{5em}
    \end{tabular}
    \hspace{1em}
    \begin{subfigure}[b]{\imagewidth}
        \centering
        \includegraphics[width=1.0\columnwidth]{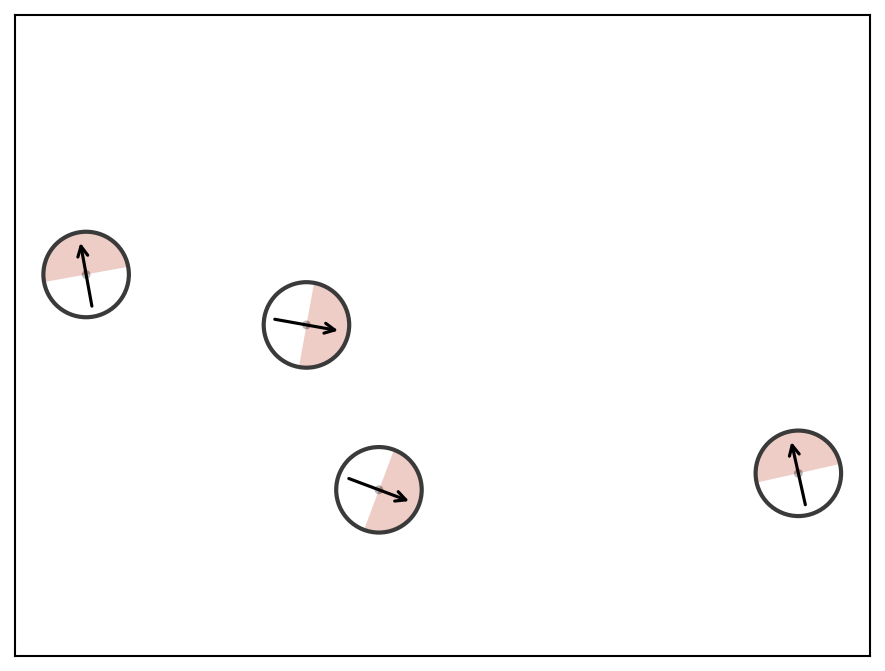}
    \end{subfigure}
    \begin{subfigure}[b]{\imagewidth}
        \centering
        \includegraphics[width=1.0\columnwidth]{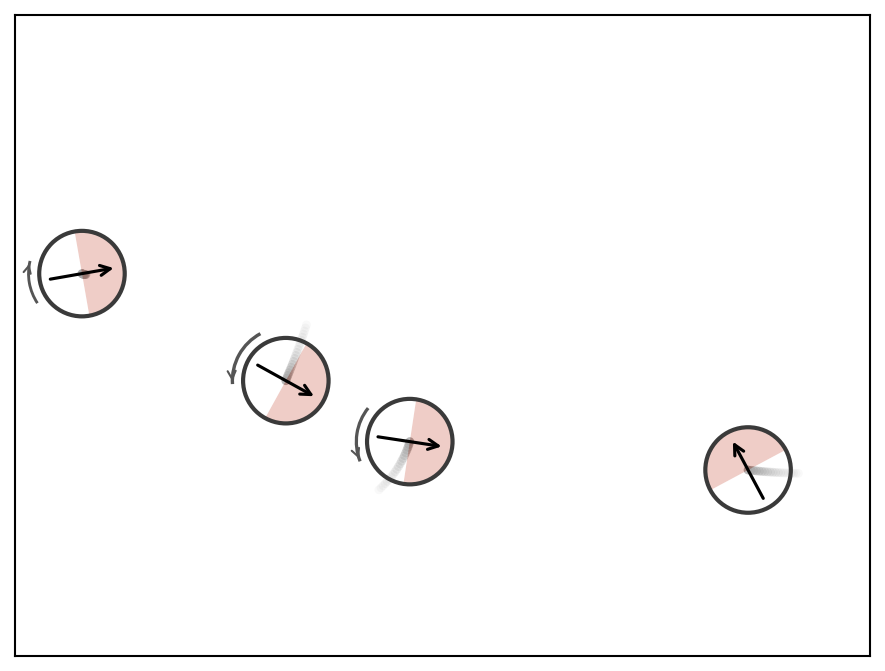}
    \end{subfigure}
    \begin{subfigure}[b]{\imagewidth}
        \centering
        \includegraphics[width=1.0\columnwidth]{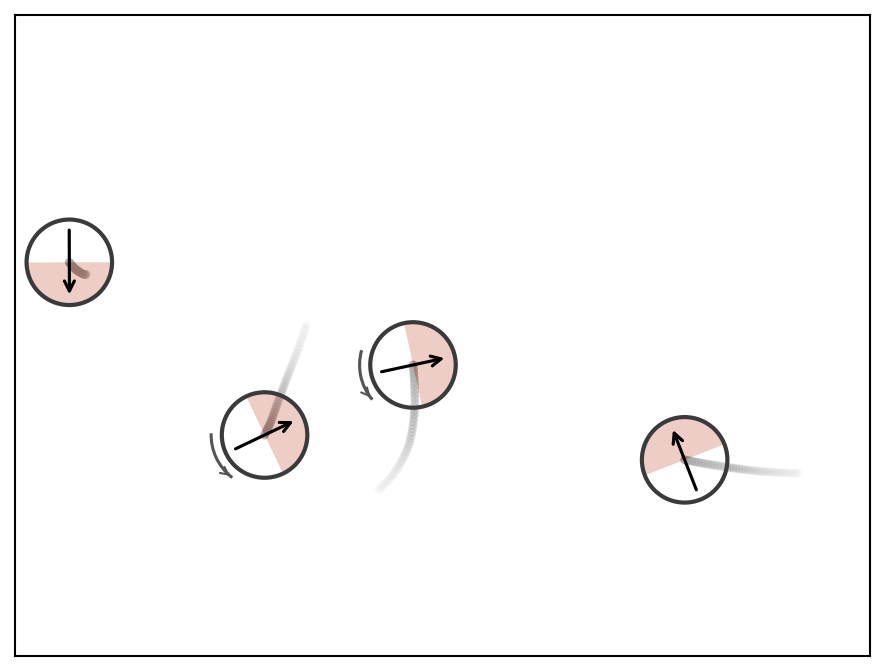}
    \end{subfigure}
    \hspace{1em}
    \begin{subfigure}[b]{\imagewidth}
        \centering
        \includegraphics[width=1.0\columnwidth]{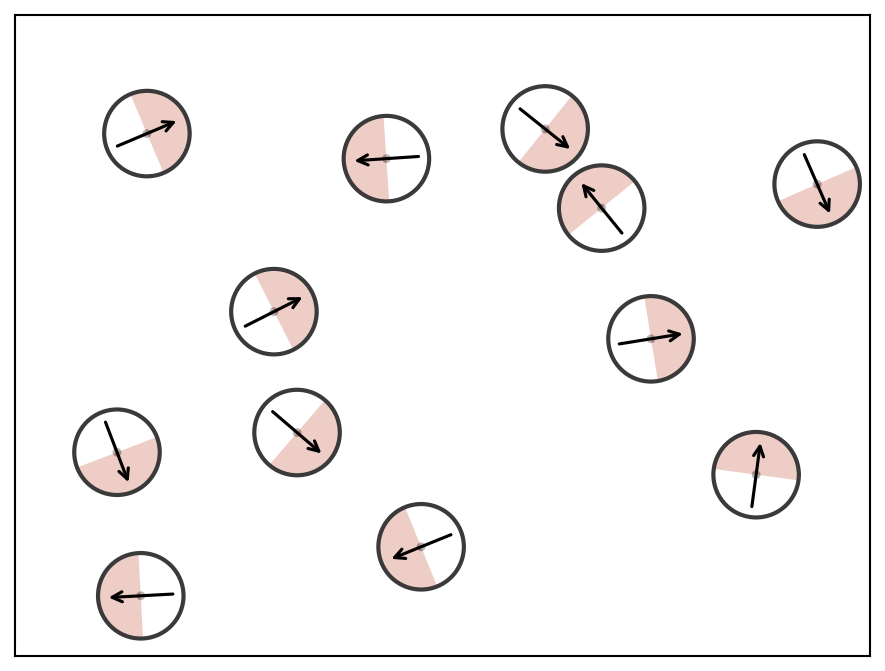}
    \end{subfigure}
    \begin{subfigure}[b]{\imagewidth}
        \centering
        \includegraphics[width=1.0\columnwidth]{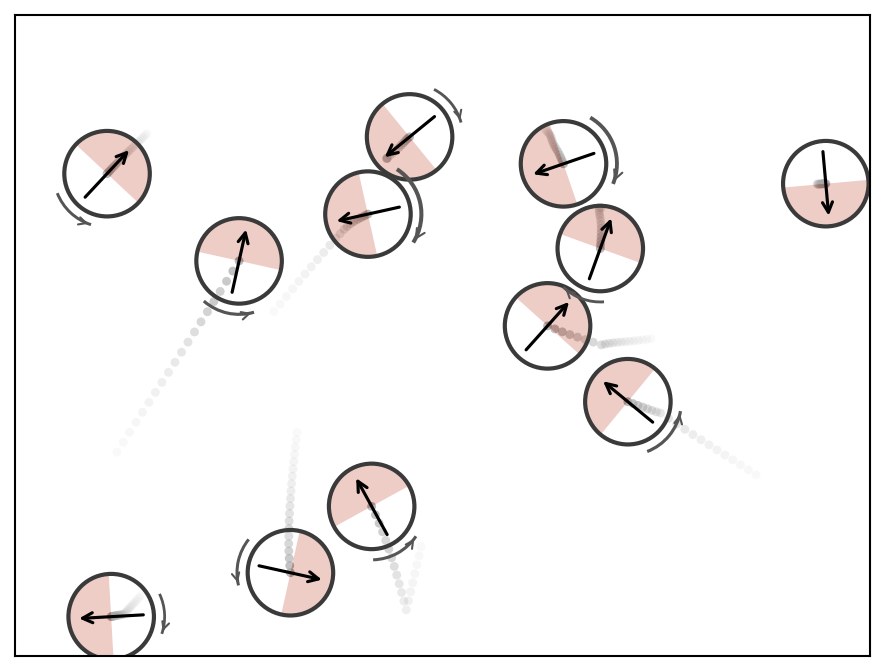}
    \end{subfigure}
    \begin{subfigure}[b]{\imagewidth}
        \centering
        \includegraphics[width=1.0\columnwidth]{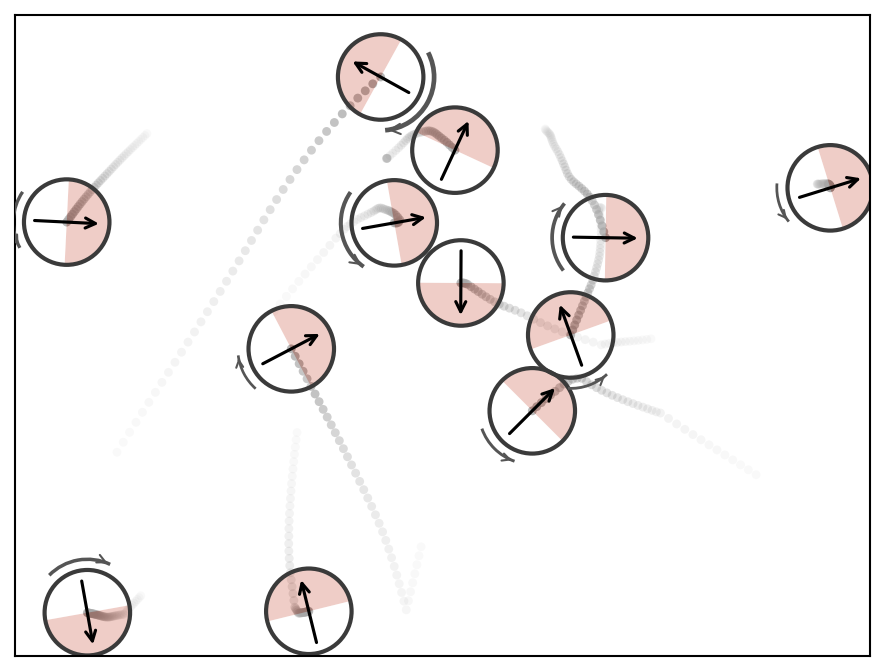}
    \end{subfigure}
    \vspace{-16pt}
    
    \begin{tabular}{@{}p{\labelwidth}@{}}
      \centering\scriptsize\textbf{CPM\\(Ours)} \vspace{5em}
    \end{tabular}
    \hspace{1em}
    \begin{subfigure}[b]{\imagewidth}
        \centering
        \includegraphics[width=1.0\columnwidth]{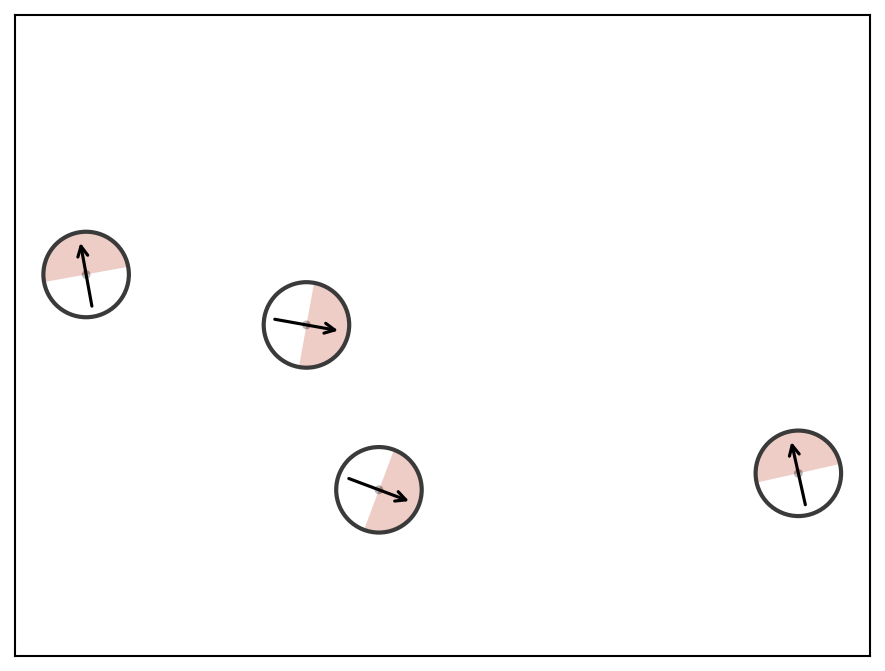}
    \end{subfigure}
    \begin{subfigure}[b]{\imagewidth}
        \centering
        \includegraphics[width=1.0\columnwidth]{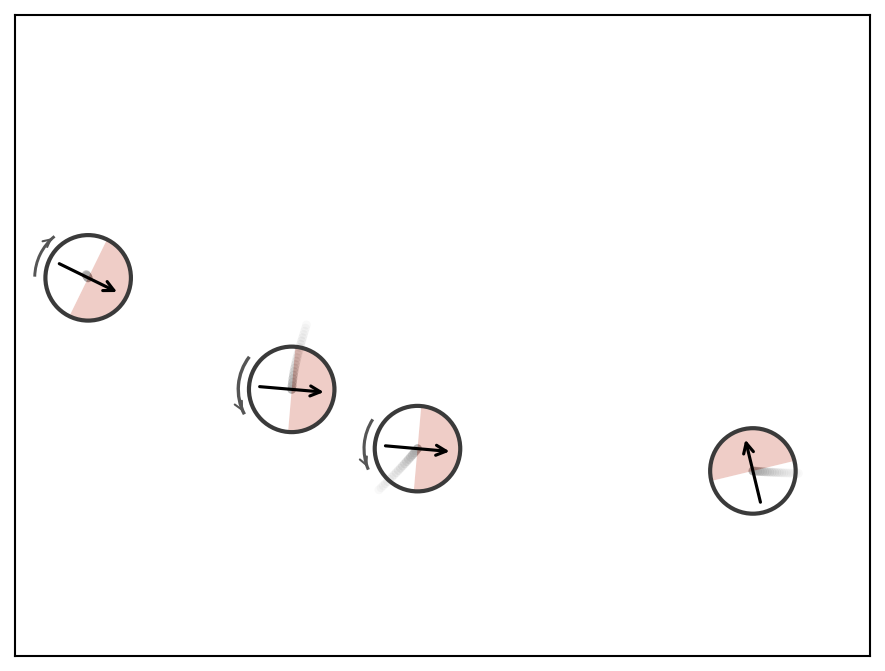}
    \end{subfigure}
    \begin{subfigure}[b]{\imagewidth}
        \centering
        \includegraphics[width=1.0\columnwidth]{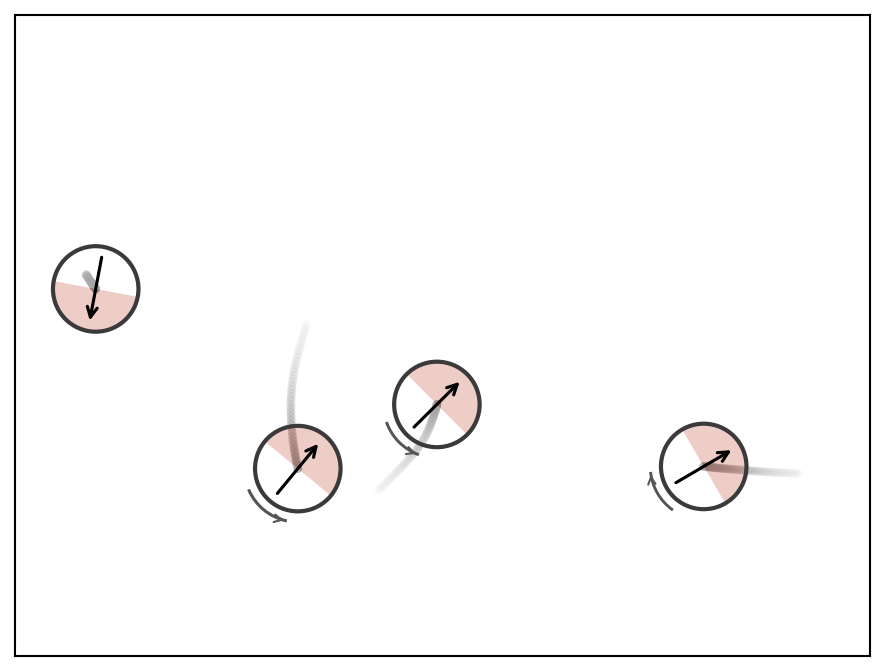}
    \end{subfigure}
    \hspace{1em}    
    \begin{subfigure}[b]{\imagewidth}
        \centering
        \includegraphics[width=1.0\columnwidth]{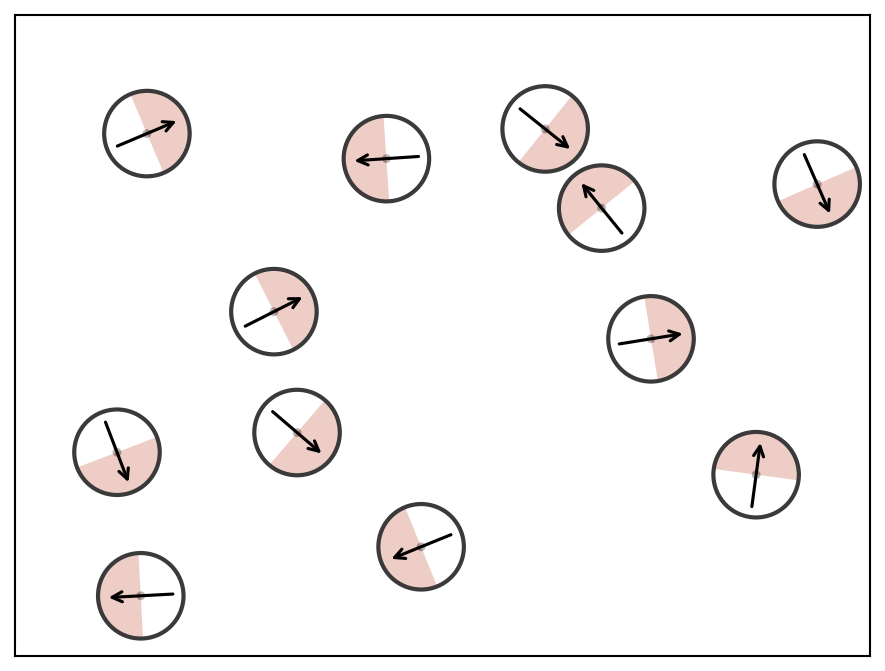}
    \end{subfigure}
    \begin{subfigure}[b]{\imagewidth}
        \centering
        \includegraphics[width=1.0\columnwidth]{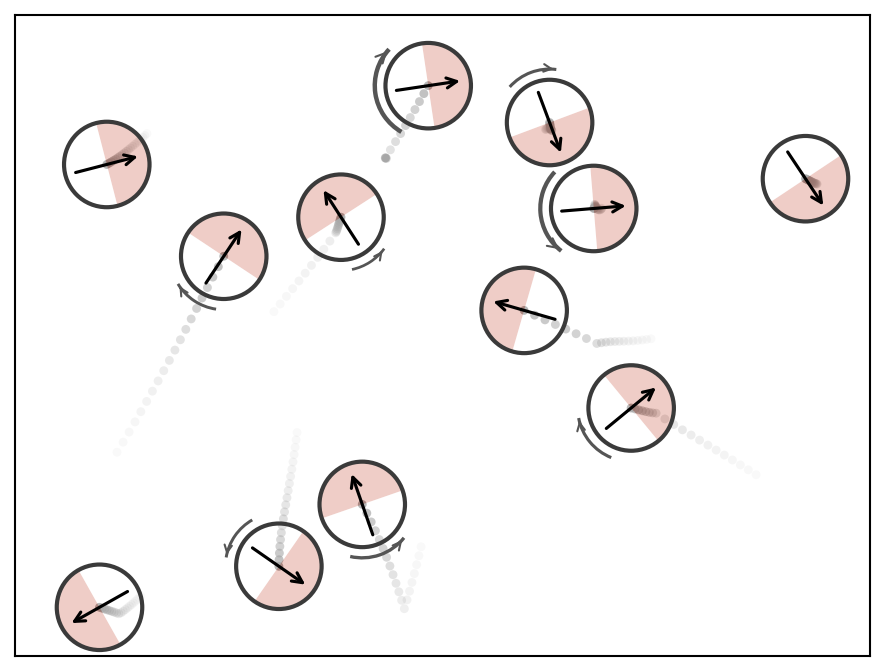}
    \end{subfigure}
    \begin{subfigure}[b]{\imagewidth}
        \centering
        \includegraphics[width=1.0\columnwidth]{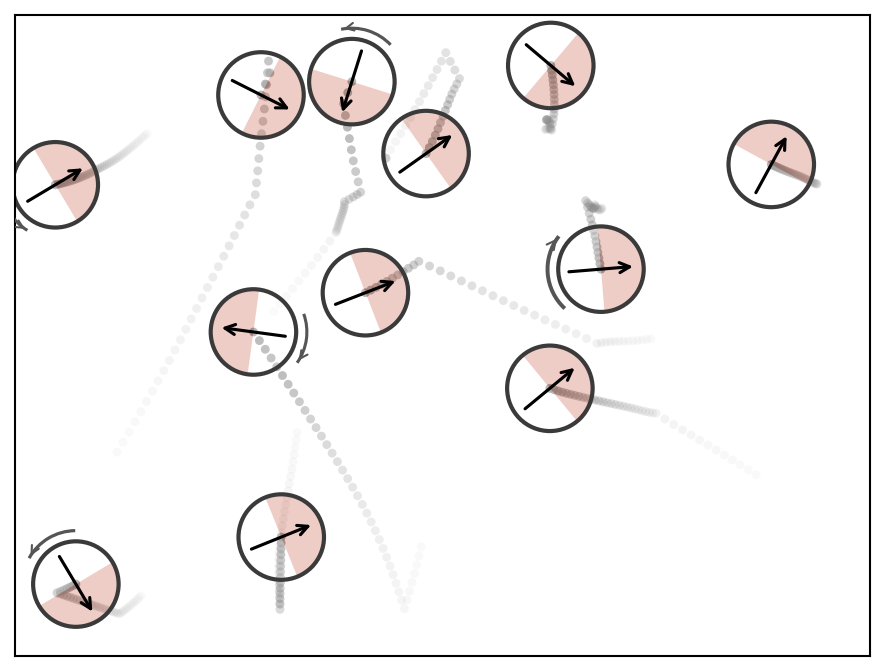}
    \end{subfigure}
    \vspace{-16pt}
    \caption{
        \textbf{Qualitative Results of 2D Anisotropic Simulation.} 
        We compare our method with the selected baselines in both in-distribution 
        and out-of-distribution settings at rollout timesteps 
        $\tau{=}0$, $\tau{=}20$, and $\tau{=}40$.
        In this Figure, red and white colors represent the magnetic polarization of the particles.
        CPM produces the most accurate predictions in both in-distribution and out-of-distribution settings.
    }
    \label{fig:qualitative_comparison_2d_sim_anisotropic}
  \end{figure*}

\begin{table*}[p]
  \scriptsize
  \centering
  \begin{tabular}{l@{\hspace{0.5em}}ccc}
  \toprule
   & \multicolumn{1}{c}{\textbf{Similar Distribution}} 
   & \multicolumn{2}{c}{\textbf{Larger Distribution}} \\
  \cmidrule[0.2pt](lr){2-2} \cmidrule[0.2pt](lr){3-4}
  \textbf{Steps}
  & 960 Particles
  & 1500 Particles
  & 2160 Particles \\
  \midrule
  $S=1$         & 0.0113 $\pm$ 0.0087 & 0.0144 $\pm$ 0.0107  & 0.0134 $\pm$ 0.0117 \\
  $S=5$         & 0.0117 $\pm$ 0.0109 
            & \textbf{0.0100 $\pm$ 0.0088} 
            & \textbf{0.0103 $\pm$ 0.0078} \\
  $S=10$  & \textbf{0.0098 $\pm$ 0.0076} 
              & 0.0149 $\pm$ 0.0107 
              & 0.0148 $\pm$ 0.0130 \\
  \bottomrule
  \end{tabular}
  \caption{
    \textbf{Gradient Descent Steps Ablation.} Ablation study on the number of gradient descent steps performed per timestep in the BoxBath setting. 
    We report mean$\,\pm\,$std position MSE averaged over 150 simulation timesteps for different particle counts. 
    Increasing the number of steps generally improves performance. In the in-distribution settings, 
    the best results are achieved at $S{=}10$. In the out-of-distribution settings, 
    performance converges at $S{=}5$.
  }
  \label{tab:ablation_particle_sim}
\end{table*}
\clearpage

\subsection{2D Simulation with Anisotropic Interactions}
\label{appendix:anisotropic_results}

\paragraph{Quantitative Results.}
Table~\ref{tab:quantitative_2d_anisotropic} reports the mean squared error 
(MSE) between predicted and ground-truth positions, velocities, orientations, 
and angular velocities. Results are averaged over 100 simulations with 60-timestep rollouts, 
in both in-distribution and out-of-distribution settings.
CPM has the lowest position MSE in both settings: 0.2730 in-distribution 
(vs. 0.3949 for GNS and 0.4619 for NPE) and 0.7633 out-of-distribution 
(vs. 1.1424 for GNS and 1.4786 for NPE). For orientation, GNS performs 
slightly better in-distribution (3.0168 vs. 3.1505 for CPM), 
whereas CPM performs better out-of-distribution (5.1208 vs. 5.4670 for GNS). 
For angular velocity, CPM again gives the lowest MSE in both settings: 1.9371 
in-distribution (vs. 2.2466 for GNS and 2.5269 for NPE) and 9.4770 out-of-distribution 
(vs. 10.5536 for GNS and 12.1953 for NPE).

\paragraph{Qualitative Results.}
Figure~\ref{fig:qualitative_comparison_2d_sim_anisotropic} compares rollouts under anisotropic interactions
in both in-distribution and out-of-distribution settings.
Anisotropic simulations are challenging to produce due to 
high sensitivity to accumulated errors in the simulation.
Smaller changes in the predicted next state can lead to significant 
deviations in the simulation trajectory. In the evaluated settings,
CPM is able to produce the most accurate predictions in both in-distribution and out-of-distribution settings.
Both NPE and GNS fail to correctly model anisotropic interactions
and tend to collapse particles into clusters.

\subsection{Particle Simulation} \label{appendix:particle_results}

\paragraph{Ablation Studies.} In Table \ref{tab:ablation_particle_sim} we
evaluate the effect of the number of gradient descent steps performed per timestep.
Generally, increasing the number of gradient descent steps
 helps to refine the accuracy of the predictions.
In-distribution, increasing $S$ consistently improves performance,  reducing position MSE from 0.0113 at $S{=}1$ to 0.0098 at $S{=}10$.
In the larger distribution case, the best results are obtained at $S{=}5$, with diminishing returns beyond that point.

\ifarxiv
\else
\clearpage
\newpage
\input{checklist.tex}
\fi

\end{document}